\documentclass[10pt,twocolumn,letterpaper]{article}

\usepackage[pagenumbers]{cvpr}

\usepackage{cuted}
\usepackage{caption}

\usepackage[utf8]{inputenc} 
\usepackage{url}            
\usepackage{booktabs}       
\usepackage{longtable}      
\usepackage{listings}       
\usepackage{amsfonts}       
\usepackage{nicefrac}       
\usepackage{microtype}      

\usepackage{amsmath}
\usepackage{amsfonts}
\usepackage{amssymb}
\usepackage{enumitem}
\usepackage{bbm}
\usepackage{cancel}
\usepackage{mathtools}
\usepackage{flexisym}
\usepackage{bm}
\usepackage{algorithm}
\usepackage{algpseudocode}
\usepackage{tcolorbox}
\usepackage{float}
\usepackage{wrapfig}
\usepackage{lipsum}
\usepackage{marvosym}

\usepackage[font=small]{caption}
\usepackage{subcaption}
\usepackage{graphicx,verbatim}
\usepackage[dvipsnames]{xcolor}
\usepackage{color}
\usepackage{mathrsfs}
\usepackage{multicol, multirow}

\usepackage{makecell, tabularx}
\newcolumntype{Y}{>{\raggedright\arraybackslash}X}  

\newcommand{\z}{\bm{z}}

\newcommand{\B}{\bm{B}}

\newcommand{\U}{\bm{U}}

\newcommand{\W}{\bm{W}}
\newcommand{\X}{\bm{X}}

\newcommand{\Z}{\bm{Z}}

\newcommand{\cC}{\mathcal{C}}

\newcommand{\cL}{\mathcal{L}}

\newcommand{\cQ}{\mathcal{Q}}

\newcommand{\cS}{\mathcal{S}}

\newcommand{\cX}{\mathcal{X}}

\newcommand{\bR}{\mathbb{R}}

\newcommand{\myparagraph}[1]{\smallskip\noindent\textbf{#1}}

\definecolor{yg}{RGB}{225,0,0}

\definecolor{rv}{RGB}{0,255,0}

\definecolor{jc}{RGB}{0,0,255}

\definecolor{bh}{RGB}{0,255,255}

\definecolor{cvprblue}{rgb}{0.21,0.49,0.74}
\usepackage[pagebackref,breaklinks,colorlinks,allcolors=cvprblue]{hyperref}
\usepackage{etoc}
\AtBeginDocument{\etocdepthtag.toc{mtmain}}

\def\confName{None}
\def\confYear{None}

\title{{EchoRG: Anatomy-Aware Echo Interpretation and Grounded Report Generation}}

\author{
  Yuyan Ge \quad Kaleab A. Kinfu \quad Benjamin D. Haeffele \quad Mateo Sarmiento Bustamante \\
  Hamed Tavolinejad \quad Julio A. Chirinos\textsuperscript{\Letter} \quad Ren\'e Vidal\textsuperscript{\Letter} \\[2pt]
  \normalsize University of Pennsylvania \\
  {\large\textsuperscript{\Letter}}{\normalsize Corresponding authors:} {\small\tt Julio.Chirinos@pennmedicine.upenn.edu, vidalr@upenn.edu}
  }

\begin{document}
\maketitle

\begin{strip}
    \centering
    \vspace*{-0.5em}
    \includegraphics[width=0.85\linewidth]{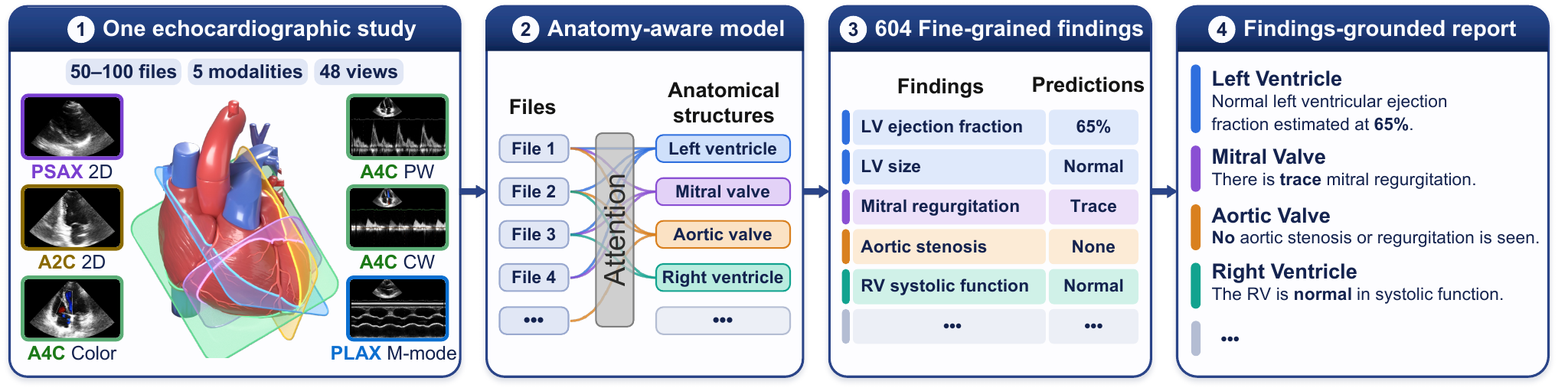}
    \captionsetup{hypcap=false}
    \captionof{figure}{EchoRG integrates multi-view, multimodal echocardiography for anatomy-aware finding prediction and grounded report generation.}
    \label{fig:teaser}
    \captionsetup{hypcap=true}
\end{strip}
 
\begin{abstract}

Echocardiography (cardiac ultrasound, echo) is central to assessing cardiac structure and function. Interpreting an echo study is complex and labor-intensive, as it requires integrating 50--100 videos and still images acquired from different views and modalities, extracting hundreds of clinical findings, and writing a comprehensive clinical report. Automating this process could reduce clinician workload, but existing approaches either predict a limited set of findings or generate free-text reports directly from visual features, without an explicit interface for verifying clinical claims. We present \textbf{EchoRG}, an anatomy-aware framework for multi-view echocardiographic interpretation and findings-grounded report generation. EchoRG represents a study as a collection of heterogeneous visual files and uses learnable anatomical structure tokens with a soft view--anatomy prior to aggregate relevant evidence across views. It predicts 604 fine-grained clinical findings, an order of magnitude more than existing echocardiography models, and conditions report generation on these predictions. On 10,351 in-house studies, EchoRG achieves the highest AUROC on 23 of the 24 binary findings shared with echo-specific models and the lowest error on all 11 shared measurements, while other vision-language models remain near chance (mean AUROC $\le$ 0.60 \vs 0.85 over 170 findings). On 7,073 external MIMIC-IV-Echo studies, EchoRG achieves the highest mean AUROC on shared findings. These results demonstrate EchoRG's potential for comprehensive and clinically interpretable echocardiographic analysis. Code is available at \url{https://github.com/Glourier/EchoRG}.

\end{abstract}
    
\section{Introduction}
\label{sec:intro}

Echocardiography (echo) is the most widely used imaging modality for assessing cardiac structure and function~\cite{nagueh2016recommendations}, and it is central to diagnosing a wide variety of pathologies, such as heart failure, valvular disease, cardiomyopathies and pulmonary hypertension~\cite{baumgartner20182017}. Unlike examinations that consist of a single image or volume, an echo study comprises about 50--100 files (videos and still images) acquired from different views with different ultrasound modalities.
Together, these files describe cardiac anatomy, motion and hemodynamics. From these data, a cardiologist assesses hundreds of findings, ranging from binary or categorical classifications to continuous-valued measurements or qualitative descriptions, and writes a free-text report. This process is time-consuming and requires substantial expertise. To reduce the burden on cardiologists, there is significant interest in automated interpretation, which can provide initial draft reports for cardiologists to review in a streamlined workflow. 

\myparagraph{Why are existing vision-language models (VLMs) not enough?}
Artificial intelligence (AI) is emerging as a transformative technology to automate aspects of echocardiographic interpretation. However, achieving comprehensive interpretation presents a challenging computer vision problem that existing VLMs do not solve, for three reasons. 
First, an echo study is a multi-view and heterogeneous collection of files of one moving object, but its views are neither fixed nor known. In multi-view recognition, a fixed set of views is rendered from known virtual cameras, \eg, 12 views of a 3D shape~\cite{su2015multi}, and multi-view medical imaging uses a few labeled standard views, \eg, the four views of screening mammography~\cite{wu2020deep}. An echo study instead contains 50--100 files whose views are not recorded and must be inferred, which repeat or are missing from study to study, and which mix videos and still images of five acquisition types (2D and color Doppler videos show anatomy and flow in space, whereas spectral Doppler and M-mode images plot velocity or motion over time along a single line), so the files share no common geometry. Even with aggressive frame subsampling, such a study occupies tens of thousands of visual tokens, whereas typical VLMs~\cite{qwen3.5,sellergren2025medgemma,achiam2023gpt} are trained on one or a few images or short videos. 
Second, the link between files and findings depends on anatomy, and each view shows only some cardiac structures. For example, evaluating left ventricular function requires integrating files of ventricular motion across the views that show the left ventricle.
Each finding therefore depends on a specific subset of the study, and findings about the same structure share evidence. A model that reads the study as one flat sequence has to discover these subsets by itself. 
Third, the output is fine-grained and quantitative. A report grades hundreds of findings and states continuous measurements, and these values must be preserved in the generated text. Generating free text directly from the files exposes neither the grades nor the measurements for verification and is prone to hallucination~\cite{chelli2024hallucination} and factual inconsistency~\cite{miura2021improving}.
For example, in our experiments, a general-purpose VLM, Qwen3.5-9B, and a medical VLM, MedGemma-1.5-4B, stay close to chance when given the whole study and asked about each finding (mean AUROC of at most 0.60 over 170 findings, \vs 0.85 for our model; Sec.~\ref{sec:experiments}).
These properties call for a model that integrates heterogeneous files, identifies anatomically relevant evidence, and produces structured predictions that support faithful report generation.

\begin{table}[t]
\centering
\caption{Comparison of echocardiography AI systems. ``--'': no fixed set of findings or not applicable.}
\label{tab:method_comparison}
\setlength{\tabcolsep}{4pt}
\resizebox{\linewidth}{!}{
\begin{tabular}{lccc}
\toprule
\textbf{Method} & \textbf{\shortstack{\# Findings\\Predicted}} & \textbf{\shortstack{Report\\Generation}} & \textbf{\shortstack{Explicit Findings\\Grounding}} \\
\midrule
EchoFM & -- & No & -- \\
EchoJEPA & -- & No & -- \\
EchoCLIP & -- & No & -- \\
EchoNet-Dynamic & 1 & No & -- \\
PanEcho & 39 & No & -- \\
EchoPrime & 21 & Retrieval-based & No \\
MARCUS & -- & Free-text responses & No \\
\midrule
\textbf{EchoRG} (Ours) & 604 & Grounded & Yes \\
\bottomrule
\end{tabular}}
\end{table}

\myparagraph{Why are existing echo-specific models not enough for comprehensive echo understanding?}
Given these shortcomings of standard VLMs, echocardiography-specific models have been developed. However, existing echo-specific models remain limited in scope (Table~\ref{tab:method_comparison}). EchoNet-Dynamic~\cite{ouyang2020video} is limited to analyzing a single view and predicting a single finding (ejection fraction). EchoCLIP~\cite{christensen2024vision} enables zero-shot classification and retrieval but does not predict findings or generate free-text reports. EchoFM~\cite{kim2025echofm} provides a general purpose echocardiography backbone but does not directly produce structured clinical outputs or reports. PanEcho~\cite{holste2025panecho} scales multi-task prediction to 39 findings but ignores view information and does not generate reports. EchoPrime~\cite{vukadinovic2025echoprime} integrates retrieval-based report generation, but predicts findings by aggregating nearest-neighbor labels, without consistency guarantees between predicted values and the retrieved report text.

\myparagraph{Paper contributions.}
In this work, we propose EchoRG, a framework for comprehensive echocardiographic interpretation and findings-grounded report generation (Fig.~\ref{fig:framework}). Our key insight is to use anatomical structures as an intermediate representation that connects heterogeneous visual evidence to fine-grained clinical findings, and to use the predicted findings to ground report generation, which enables interpretable and verifiable echo analysis. 
Our main contributions are: 

\begin{enumerate}
    \item \textbf{Anatomy-aware whole-study representation.} We formulate echocardiographic interpretation as a heterogeneous set prediction problem and introduce anatomical structure tokens with a soft, learnable view--anatomy prior to aggregate relevant visual evidence across a study.

    \item \textbf{Comprehensive finding prediction and grounded reporting.} EchoRG predicts 604 fine-grained clinical findings, an order of magnitude more than prior echo models, 
    and uses them as an explicit interface between visual interpretation and report generation. This interface enables claim-level auditing and attribution of report errors to finding prediction or language generation. 
    
    \item \textbf{Large-scale evaluation.} 
    On 10,351 in-house studies, EchoRG outperforms echo-specific prediction models on most shared findings and measurements, achieves higher mean AUROC than pretrained echo encoder baselines, and substantially outperforms general-purpose and medical VLMs. On 7,073 external MIMIC-IV-Echo studies, EchoRG maintains higher mean AUROC on findings shared with each baseline. Ablations demonstrate the contributions of anatomical structure tokens and the view--anatomy prior to finding prediction, while findings-grounded reports achieve comparable fidelity to direct generation with an auditable intermediate representation.
\end{enumerate}

\section{Related Work}
\label{sec:related_work}

\myparagraph{Echocardiography models.}
Most echo models address a small set of prediction tasks~\cite{ouyang2020video,sahashi2025artificial,zhang2018fully,kim2025echofm}.
EchoNet-Dynamic~\cite{ouyang2020video} estimates the ejection fraction from apical four-chamber videos.
EchoCLIP~\cite{christensen2024vision} aligns videos with reports for zero-shot prediction and retrieval.
EchoFM~\cite{kim2025echofm} is pretrained on extensive echo data to capture spatio-temporal structure and adapted for view classification, segmentation, and diagnosis, but does not produce comprehensive study-level findings or reports.
MARCUS~\cite{o2026marcus} introduces an agentic multimodal model for cardiac interpretation, including echocardiography, which generates free-text clinical responses without an explicit structured findings interface.
Takizawa et al.~\cite{takizawa2026comprehensive} train a video-language model using five standard echocardiographic views and evaluate it on report retrieval.
PanEcho~\cite{holste2025panecho} extends multi-task prediction to 39 findings. It predicts all findings per video without view information and averages the predictions over all valid videos of a study.
EchoPrime~\cite{vukadinovic2025echoprime} learns from echo-report pairs; it predicts findings by averaging the labels of the $k=50$ nearest studies and generates each report section by retrieving the most similar one ($k=1$).
Unlike these approaches, EchoRG predicts 604 explicit findings from heterogeneous echocardiographic studies and uses them to ground report generation (Table~\ref{tab:method_comparison}).

\myparagraph{VLMs and report generation.}
General-purpose VLMs such as GPT~\cite{achiam2023gpt}, Gemini~\cite{comanici2025gemini} and Qwen3.5~\cite{qwen3.5}, and medical counterparts such as MedGemma~\cite{sellergren2025medgemma}, LLaVA-Med~\cite{li2023llava} and Med-Flamingo~\cite{moor2023med}, can generate fluent descriptions from visual input. Automated report generation from chest X-rays has also advanced substantially \cite{tanno2025collaboration,bannur2024maira,liu2026scaling}.
However, two properties limit these models for echo.
First, they take only one or a few images or short videos as input, whereas an echo study contains about 50--100 videos and still images of several modalities and views.
Second, they generate the report end to end, so its statements are not tied to explicit predictions and are prone to hallucination~\cite{chelli2024hallucination} and factual inconsistency~\cite{miura2021improving}, a serious problem in cardiology, where a report must state findings and measurements exactly.
In addition, general models are not specialized for medical data, and medical ones such as MedGemma are not trained specifically on echo. The proposed EchoRG instead conditions a language model on the predicted findings, so that the report can be checked against them.

\section{Method}
\label{sec:method}

\begin{figure*}[t]
    \centering
    \includegraphics[width=\linewidth]{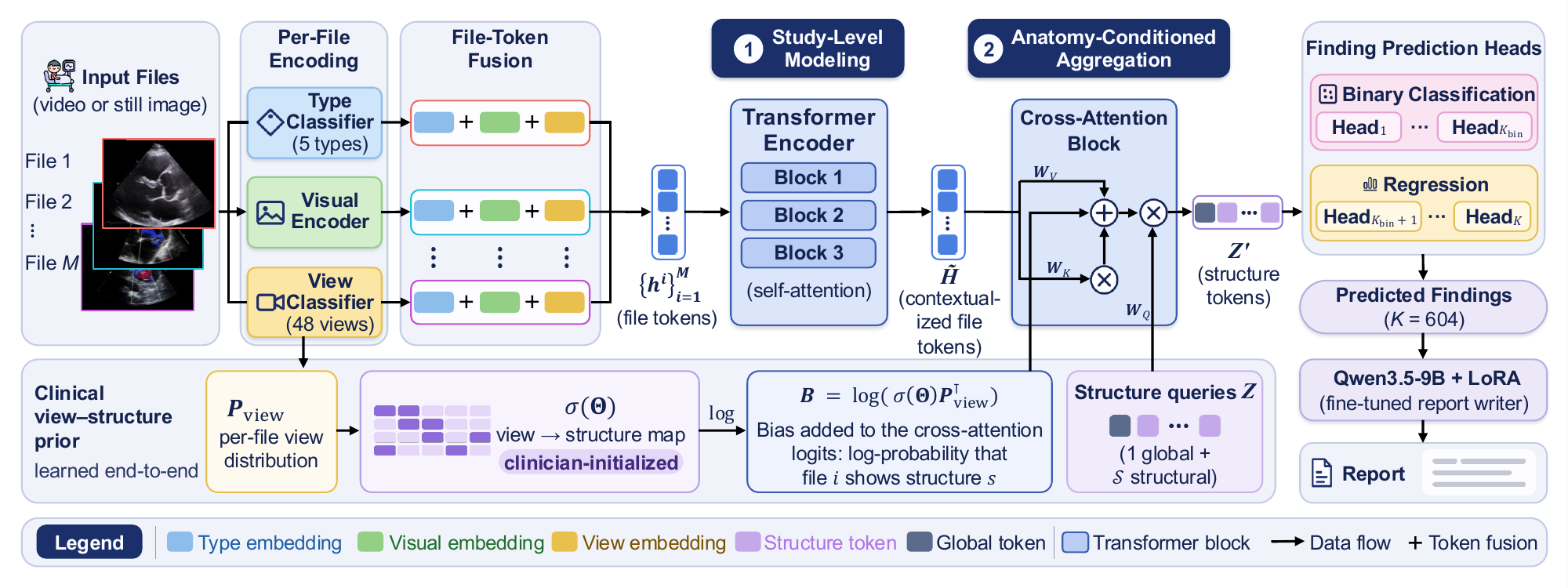}
    \caption{Overview of EchoRG. Each echocardiographic video or still image is encoded into a file token, which is contextualized across the study through self-attention. Learnable anatomical structure tokens aggregate relevant evidence through cross-attention guided by a soft view--anatomy prior. The resulting representations predict 604 fine-grained clinical findings, which condition grounded report generation.
    }
    \label{fig:framework}
\end{figure*}

We propose a structured, grounded framework for large-scale echocardiographic analysis and report generation. 
Our approach separates study-level findings prediction from report writing, so that the report is conditioned on explicit findings (Fig.~\ref{fig:framework}).  

\subsection{Problem Formulation}
We denote a study as $\cX = \{\X^i\}_{i=1}^{M}$, where $M$ is the number of files, and $\X^i \in \bR^{T_i \times H_i \times W_i \times C_i}$ 
represents one file (video if $T_i>1$, image if $T_i=1$) with $T_i$, $H_i$, $W_i$, and $C_i$ denoting the number of frames, frame height, width, and number of channels, respectively, for the $i^{\text{th}}$ file.

\subsection{Type and View Classification}
\label{sec:type_view}
A study mixes heterogeneous files (videos and still images) of multiple acquisition types (2D, color Doppler, pulsed- and continuous-wave spectral Doppler, and M-mode), each recorded from a probe position and direction, or \emph{view}. 
Existing echo models ignore the view~\cite{holste2025panecho} or use a restricted set of views and videos only~\cite{ouyang2020video, vukadinovic2025echoprime,munim2026echojepa}, whereas EchoRG uses all 5 common acquisition types and 48 fine-grained views.
Since view information is not stored in the metadata, we train a classifier to predict it from the visual content.
Two properties of this label space shape our classifier.
First, it is hierarchical: the set of valid views depends on the acquisition type.
Second, predictions are uncertain, and we want the downstream model to see this uncertainty rather than a hard label.
We therefore predict the image acquisition type, obtain a view distribution for each type by restricting a single set of view logits to the views valid under that type, and marginalize over the type:
\begin{align}
\label{eq:ptype}
    \bm{p}^i_{\mathrm{type}} &= f_{\mathrm{type}}(\X^i_{T'}), \\
\label{eq:pview}
    \bm{p}^i_{\mathrm{view}} &= \sum_{a=1}^{N_{\mathrm{type}}} p^i_{\mathrm{type}}(a)\, \mathrm{softmax}\!\left(f_{\mathrm{view}}(\X^i_{T'}) + \log \bm{m}_a\right),
\end{align}
where $\X^i_{T'}$ denotes $T'$ frames sampled from file $\X^i$ ($T'=1$ for a still image), $a$ indexes the $N_{\mathrm{type}}=5$ acquisition types, $p^i_{\mathrm{type}}(a)$ is the entry of $\bm{p}^i_{\mathrm{type}}$ for type $a$, and $\bm{m}_a \in \{0,1\}^{N_{\mathrm{view}}}$ masks the views that are valid under type $a$ ($N_{\mathrm{view}}=48$).
An uncertain type thus spreads probability over the views of several types instead of committing to the views of a wrong one.

Both classifiers apply an ImageNet-pretrained ConvNeXt-T model \cite{liu2022convnet} to each sampled frame, pool the frame features with attention, and classify the pooled feature linearly.

\subsection{Anatomical-Structure-Aware Representation}
\label{sec:structure}

Given a study $\cX=\{\X^i\}_{i=1}^{M}$, we predict $K=604$ binary and continuous findings. Two properties of the problem guide the design. First, a study is a variable number of heterogeneous files, typically tens of videos and still images, acquired in an order that mainly follows the imaging protocol. Second, each finding describes a specific anatomical structure, \eg, the mitral valve or the left ventricle, and each structure is visible in only a subset of the files, determined largely by their views. A single pooled study embedding, as in PanEcho~\cite{holste2025panecho}, blurs the evidence for individual structures, and the model must discover from data alone which files are relevant to which finding.
EchoPrime~\cite{vukadinovic2025echoprime} aggregates videos per report section using weights that depend only on the view, not on the content of the video.
We instead aggregate files based on not only views, but also visual content, and read out one embedding per anatomical structure with \textbf{learned queries}, in the spirit of DETR~\cite{carion2020end} and Perceiver~\cite{jaegle2021perceiver}. We inject prior knowledge about which views show which structure as a soft, learnable bias on the attention logits.

\myparagraph{File tokens.}
We represent each file, video or still image, as a single token
\begin{equation}
    \bm{h}^i = \W_{b(i)}\, \bm{e}^i + 
    \W_{\mathrm{type}}^{\top} \bm{p}_{\mathrm{type}}^i +
    \W_{\mathrm{view}}^{\top} \bm{p}_{\mathrm{view}}^i ,
\end{equation}
where $\W_{\mathrm{type}}$ and $\W_{\mathrm{view}}$ are learned embedding tables for acquisition types and views weighted by the soft labels $\bm{p}_{\mathrm{type}}^i$ and $\bm{p}_{\mathrm{view}}^i$ in \eqref{eq:ptype} and \eqref{eq:pview}, respectively;
$\bm{e}^i$ is a frozen visual embedding of file $i$ and $\W_{b(i)}$ is a linear projection specific to the file's modality $b(i) \in \{\text{video}, \text{image}\}$. 
Videos are embedded by the EchoPrime video encoder~\cite{vukadinovic2025echoprime}. Still images, which include the spectral Doppler and M-mode recordings from which many measurements are taken, are embedded with the backbone of our view classifier (Sec.~\ref{sec:type_view}), which is trained on all five acquisition types. 
Note that the video encoder and still image encoder are used only to extract visual features, and that other encoders such as EchoJEPA~\cite{munim2026echojepa} or EchoFM~\cite{kim2025echofm} can also be used. 
A transformer encoder then contextualizes the tokens across files; we write $\{\tilde{\bm{h}}^i\}_{i=1}^{M}$ for the contextualized tokens, to distinguish them from the input tokens $\bm{h}^i$.

\myparagraph{Anatomical structure tokens.}
We introduce $S+1$ learnable query tokens $\{\z_s\}_{s=0}^{S}$: $\z_1, \dots, \z_S$, one per anatomical structure with $S=23$, and a global token $\z_0$ for study-level findings such as heart rate, which plays the role of the class token in ViT~\cite{dosovitskiy2020image}. Stacking the queries as $\Z \in \bR^{(S+1) \times D}$ and the contextualized file tokens as $\tilde{\bm{H}} \in \bR^{M \times D}$, with embedding dimension $D$, the queries attend to the files with an additive prior bias $\B \in \bR^{(S+1) \times M}$, shown here for a single attention head:
\begin{align}
    \mathrm{Attn}(\Z, \tilde{\bm{H}}) &= \mathrm{softmax}\!\left(\frac{\Z \W_Q (\tilde{\bm{H}} \W_K)^{\top}}{\sqrt{D}} + \B\right) \tilde{\bm{H}} \W_V, \label{eq:atten}\\
    \B &= \begin{bmatrix} \bm{0}^{\top} \\ \log\!\big(\sigma(\bm{\Theta})\, \bm{P}_{\mathrm{view}}^{\top}\big) \end{bmatrix},
\end{align}
where $\W_Q, \W_K, \W_V \in \bR^{D \times D}$ are learned projections, $\bm{\Theta} \in \bR^{S \times N_{\mathrm{view}}}$ is a prior mapping from views to anatomical structures, and $\sigma$ is a sigmoid function, which allows us to add clinical prior to the mapping. We initialize $\bm{\Theta}$ from a clinician-defined map between views and structures and learn it end-to-end.
The matrix $\bm{P}_{\mathrm{view}} \in [0,1]^{M \times N_{\mathrm{view}}}$ stacks the view distributions $\bm{p}_{\mathrm{view}}^i$ of \eqref{eq:pview} as rows; it holds probabilities. The entry $\sigma(\theta_{s,v})$ of $\sigma(\bm{\Theta}) \in [0,1]^{S \times N_{\mathrm{view}}}$ is the probability that view $v$ shows structure $s$, and the global token has no prior (the zero first row of $\B$, $B_{0,i}=0$).
The prior thus biases which files a structure token attends to, whereas the unchanged dot product decides how much each of them contributes given its content.
As in the transformer~\cite{vaswani2017attention}, a residual connection and layer normalization follow each sub-layer, giving the structure embeddings $\Z' = [\z'_0, \z'_1, \dots, \z'_S]^{\top}$:
\begin{align}
    \U &= \mathrm{LN}\big(\Z + \mathrm{MHA}(\Z, \tilde{\bm{H}})\big), \\
    \Z' &= \mathrm{LN}\big(\U + \mathrm{FFN}(\U)\big), 
\end{align}
where $\mathrm{MHA}$ is multi-head attention from Eq.~\ref{eq:atten}, $\mathrm{LN}$ is layer normalization~\cite{ba2016layer}, and $\mathrm{FFN}$ is a two-layer feed-forward network, with a GELU activation~\cite{hendrycks2016gaussian}. 
With a binary $\sigma(\bm{\Theta})$ and one-hot views, the attention reduces to hard masked attention over the files of relevant views; with a constant $\bm{\Theta}$, it reduces to plain learned queries without prior.
The soft version keeps the bias of the mask while tolerating view errors, since a misclassified file is down-weighted rather than discarded. 

\subsection{Fine-Grained Finding Prediction}
\label{sec:findings}
Each finding $k$ is assigned, by a fixed clinician-defined map, to the structures $\cS(k)$ it describes, \eg, mitral regurgitation to the mitral valve, and is predicted by a linear head on their mean embedding:
\begin{equation}
    \hat{y}^k = f^k\!\left(\frac{1}{|\cS(k)|} \sum_{s \in \cS(k)} \z'_s\right).
\end{equation}
Each finding head therefore reads only the tokens of its structures, so a finding directly supervises only those tokens. Findings on the same structure share a representation, whereas unrelated findings no longer compete for a single study embedding.

The training loss $\cL$ is the sum of a binary cross-entropy loss $\cL_{\mathrm{bin}}$ over the binary findings and a mean squared error loss $\cL_{\mathrm{reg}}$ over the continuous findings:
\begin{align}
&\cL = \sum_{k=1}^{K_{\mathrm{bin}}} \cL_{\mathrm{bin}}(\hat{y}^k, y^k; w_k) + \sum_{k=K_{\mathrm{bin}}+1}^{K} \cL_{\mathrm{reg}}(\hat{y}^k, y^k), \notag\\
&\cL_{\mathrm{bin}}(\hat{y}, y; w) = -\,w\, y \log \hat{y} - (1-y)\log(1-\hat{y}),
\end{align}
where $K_{\mathrm{bin}}=534$ and $K-K_{\mathrm{bin}}=70$ are the numbers of binary and continuous findings; $\hat{y}^k$ and $y^k$ are the predicted and ground-truth values of finding $k$; and $w_k=\max\{\min\{N^{-}_k / N^{+}_k,\, w_{\max}\},\, w_{\max}^{-1}\}$ with $w_{\max}=10$, where $N^{-}_k$ and $N^{+}_k$ are the numbers of negative and positive training studies for binary finding $k$. The weight acts on the positive term only and balances the classes of a rare finding;
missing labels contribute no loss, and regression targets are standardized on the training set.

\subsection{Findings-Grounded Report Generation}
\label{sec:report}
EchoRG separates echocardiographic interpretation from report writing. The study model predicts a structured list of clinical findings, which is the writer's sole source of study-specific information.
Clinicians can audit and edit this list and check every statement of the report against it. 

\myparagraph{From structured predictions to reports.}
A report states each finding at most once with one grade, and a few measurements.
For example, the model gives separate probabilities to trace, mild, moderate and severe mitral regurgitation, but the report says ``There is mild mitral regurgitation.'' or nothing about it.
The predictions are therefore converted into such a list before writing.
Each binary finding is determined by a calibrated threshold, which is calculated by matching its predicted prevalence on out-of-fold training-study predictions to its prevalence in the training reports. 
Within each group of graded or mutually exclusive findings, only the member that most exceeds its threshold is kept.
Measurements stated in at least half of the training reports are passed as values (Supp.~\ref{supp:writer_thresholds}).
We finetune an open-weight language model, Qwen3.5-9B~\cite{qwen3.5} as the writer, which converts structured findings into a free-text report. It is finetuned with low-rank adaptation (LoRA)~\cite{hu2021lora} on pairs of ground-truth findings and reference reports of the training studies.

\myparagraph{Claim-level evaluation.}
Traditional natural language processing (NLP) metrics for generated reports, such as BLEU and ROUGE scores use N-gram calculations. They reward wording and largely ignore factual correctness~\cite{ostmeier2024green}. For example, negating one finding of a reference report leaves BLEU-4 at 0.984 and ROUGE-L at 0.994 (Supp.~\ref{supp:rrf_validity}).
Therefore, we need content-based metrics to evaluate medical reports. For chest X-ray reports, content-based metrics compare findings extracted by a report labeler~\cite{smit2020chexbert}, compare clinical entities and relations~\cite{jain2021radgraph}, or let an LLM judge errors directly~\cite{ostmeier2024green,zambrano2025clinically}. For echocardiography, the EchoGraph metric~\cite{chao2026echograph} compares report graphs.
An extraction-based metric makes the claims used in scoring explicit, although extraction errors can still affect the result.
We use an LLM (Qwen3.8-27B) only to extract claims from each report into our taxonomy.
Each claim records a finding and its polarity (present, absent, or uncertain), and a measurement value when applicable. For example, ``no pericardial effusion'' is an absent finding, ``mild mitral regurgitation'' identifies a grade, and ``ejection fraction 55\%'' supplies a value. 
Each claim is scored by deterministic code. 

The proposed report metric is called \textit{Report-Report Fidelity} (RRF): a claim-based, severity-aware F1 between the claims of the generated report and those of the ground-truth report.
Each claim is weighted by the clinician-assigned priority of its finding and the severity of its grade. 
To evaluate whether the generated report is consistent with its input structured findings, we propose another metric called \textit{Findings-Report Consistency} (FRC), which checks whether the claims extracted from the generated report agree with the findings that the model itself predicted. Detailed definitions and implementation are in Supp.~\ref{supp:claim_metric_def}.

\section{Experiments}
\label{sec:experiments}

We evaluate finding prediction on the in-house and external datasets, then assess report generation and its source of error, and finally the ablation study.

\subsection{Datasets, Baselines, and Metrics}
\label{sec:exp_setup}

\myparagraph{Datasets.} We use three datasets: one in-house dataset to train and evaluate the type and view classifiers, a separate in-house dataset to train and cross-validate finding prediction and report generation models, and the MIMIC-IV-Echo dataset for external testing. The research project was approved by the Institutional Review Board (IRB) of the participating institution, and the data were used under an approved data use agreement. IRB restrictions prohibit sharing the dataset and associated clinical reports.

\noindent \textit{Type and view classification dataset.} The type and view classifiers (Sec.~\ref{sec:type_view}) are trained on a separate cohort of 39,477 files from 564 patients, each labeled with its type and view by experts. Its patients are disjoint from those of the in-house dataset below.

\noindent \textit{In-house dataset.} This dataset comprises 10,351 transthoracic echocardiography (TTE) studies of 3,829 patients, collected between 2011 and 2018, each with its clinical report. A study has a median of 85 files (interquartile range 71--102), 47 videos and 38 still images. We use five-fold cross-validation with patient-level splits. The 604 findings follow echo reporting guidelines~\cite{taub2025guidelines} and were verified by a senior cardiologist. Their labels are parsed from the reports by rules (Supp.~\ref{supple:taxonomy}).

\noindent \textit{MIMIC-IV-Echo.} The public MIMIC-IV-Echo~\cite{PhysioNet-mimic-iv-echo-1.0.1} dataset (version 1.0.1) contains echo studies and corresponding structured reports (\ie, categorical or continuous fields). We use the 7,073 studies from 4,520 patients that have a structured report, and we map the structured fields to our findings with rules.
A study has a median of 75 files (interquartile range 65--86), 41 videos and 35 still images. A blank field counts as negative only when it means absent, and is otherwise treated as missing. 

\myparagraph{Baselines.} We compare three groups of models: 
1) \emph{Echo finding-prediction models}, PanEcho~\cite{holste2025panecho} and EchoPrime~\cite{vukadinovic2025echoprime}, run with their officially released models and weights and compared on the findings they share with EchoRG.
2) \emph{Pretrained echo encoders}, EchoJEPA-L~\cite{munim2026echojepa} and EchoFM~\cite{kim2025echofm}, with a frozen video encoder and attentive probes trained on the in-house dataset (Supp.~\ref{sec:supp_probes}).
3) \emph{VLMs}, general-purpose Qwen3.5-9B~\cite{qwen3.5} and medical MedGemma-1.5-4B~\cite{sellergren2025medgemma}, answer each finding as a zero-shot question.

\myparagraph{Metrics.} 
Binary findings are evaluated using AUROC and average precision (AP), and continuous findings using mean absolute error (MAE), $R^2$, and Pearson $r$. Reports are evaluated using RRF (Sec.~\ref{sec:report}). Mean AUROC is computed over 170 binary findings present in at least 10 positive studies per test fold, and mean $r$ over 59 measurements reported in at least 30 studies per test fold. 
Implementation details are in Supp.~\ref{supple:implementation}.

\subsection{Type and View Classification}
\label{sec:exp_type_view}

On a patient-level held-out test set, type classification reaches an accuracy of 0.996 and view classification an accuracy of 0.869 and a macro-F1 of 0.717 over the 48 views. Most view errors are between neighboring views of the same acoustic window, which largely show the same structures.

\subsection{Finding Prediction}
\label{sec:exp_findings}

\begin{figure}[t]
\centering
\includegraphics[width=0.9\linewidth]{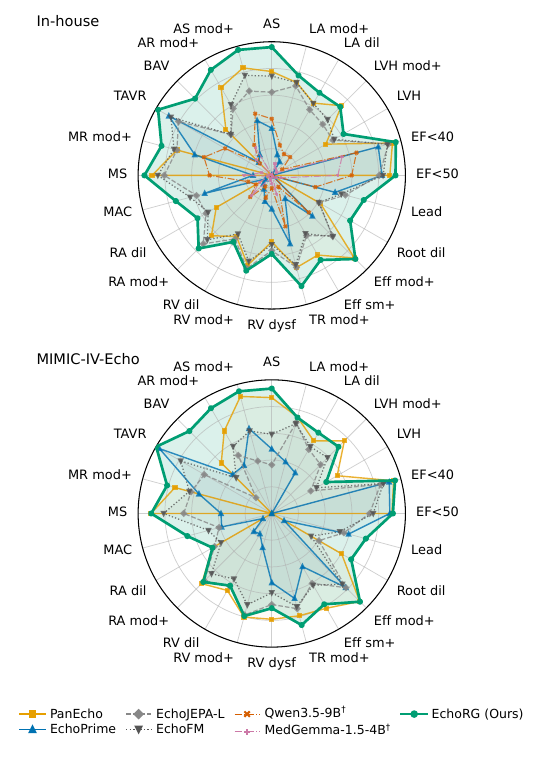}
\caption{Radar plot of AUROC on 24 binary findings shared with echo-specific models, in-house (top) and on MIMIC-IV-Echo (bottom). The radius runs from AUROC 0.5 (center) to 1.0. A finding that a model does not predict is drawn at the center. 
$^\dagger$VLMs given the whole study, in-house fold 0 only. The other models are averaged over the five test folds.
Tables are in Supp.~\ref{supp:compare_baselines}.}
\label{fig:shared_findings}
\end{figure}

\begin{figure}[t]
\centering
\includegraphics[width=0.9\linewidth]{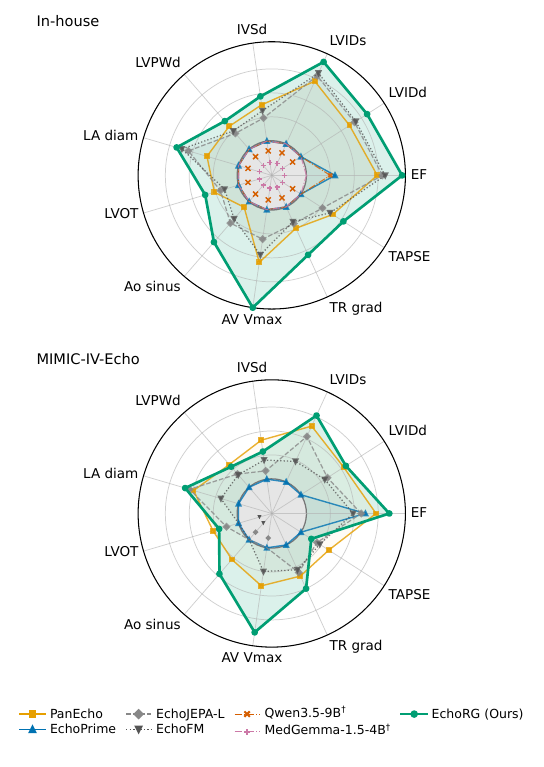}
\caption{Radar plot of $R^2$ on the 11 shared measurements, in-house (top) and on MIMIC-IV-Echo (bottom). The radius runs from $R^2=0$ at the inner ring to 0.83 at the outer circle, with grid rings at 0.2, 0.4 and 0.6.
A marker inside the gray disc means $R^2<0$, and its position there does not reflect its value.
A measurement that a model does not predict is drawn on the inner ring.
$^\dagger$VLMs given the whole study, in-house fold 0 only. The other models are averaged over the five test folds.
Tables are in Supp.~\ref{supp:compare_baselines}.}
\label{fig:shared_measurements}
\end{figure}

\myparagraph{Echo finding-prediction models.}
On the in-house dataset (top panels of Figs.~\ref{fig:shared_findings} and~\ref{fig:shared_measurements}), EchoRG has the highest AUROC on 23 of the 24 shared findings. The exception is moderate or severe LV hypertrophy, where PanEcho is slightly better (0.869 \vs 0.862).
On all 11 measurements, EchoRG has the highest $R^2$ and the lowest MAE. 
On one of the most important clinical measurements, ejection fraction, EchoRG's MAE is 5.81\%, compared with 8.79\% for PanEcho and 10.25\% for EchoPrime (Supp.~\ref{supp:compare_baselines}).

\myparagraph{Pretrained echo encoders.}
Over all 170 evaluable binary findings, the EchoJEPA-L and EchoFM probes reach a mean AUROC of 0.773 and 0.781, compared with 0.843 for EchoRG (Supp.~\ref{sec:supp_probes}).

\myparagraph{VLMs.}
A VLM could, in principle, read a study without any echo-specific design.
Given inputs that range from one video to the whole study, Qwen3.5-9B and MedGemma-1.5-4B remain close to chance (Supp.~\ref{supp:vlm}).
With the whole study, Qwen3.5-9B reaches a mean AUROC of 0.597, and MedGemma-1.5-4B reaches a mean AUROC of 0.522, compared with 0.850 for EchoRG on the same 1,950 studies. 

\myparagraph{External validation.}
On MIMIC-IV-Echo, EchoRG has the highest mean AUROC on the findings shared with each baseline (Figs.~\ref{fig:shared_findings} and~\ref{fig:shared_measurements}; Supp.~\ref{supp:compare_baselines}): 0.893 \vs 0.878 for PanEcho on 21 findings and 0.902 \vs 0.742 for EchoPrime on 22 findings.
The EchoJEPA-L and EchoFM probes, trained on the in-house dataset, reach 0.792 and 0.807 on the 21 findings shared with PanEcho. Note that EchoJEPA-L's encoder was pretrained on MIMIC-IV-Echo videos, so this test is not fully external for it.
Among the 11 measurements, EchoRG has the highest $R^2$ on 7, including ejection fraction (0.692 \vs 0.582 for PanEcho and 0.493 for EchoPrime) and AV peak velocity (0.714 \vs 0.321); PanEcho is better on the wall thicknesses, the LVOT diameter and TAPSE.    

These results show that EchoRG is more accurate than each group on the in-house dataset and keeps the higher mean AUROC on the external validation dataset. 

\subsection{Report Generation}
\label{sec:exp_report}

The explicit findings allow us to compare each generated report with the reference and trace errors to finding prediction or report generation. We test this on 1,950 in-house test studies with RRF (Sec.~\ref{sec:report}).
EchoRG's fine-tuned writer receives only the predicted findings.
We compare six baselines. Three of them retrieve: EchoPrime retrieves report sections, and GPT-6.1 and Qwen3.8-27B each receive EchoRG's findings and the three most similar training reports. The other three generate end to end: Qwen3.5-9B and MedGemma-1.5-4B are VLMs given the whole study, and a free-text decoder replaces the finding heads of EchoRG.
The same writer given the reference findings isolates the errors of writing. The reports of the two VLMs are decoded with a repetition penalty and have repeated sentences removed (Supp.~\ref{supple:implementation}), and all other reports are decoded greedily and scored as generated. Claims are extracted by the Qwen3.8-27B judge, with two other judges in Table~\ref{tab:report_main} and Supp.~\ref{supple:llm_judge}. Two human raters checked 670 claims extracted from 20 reports and agreed with more than 98\% of its finding assignments (Supp.~\ref{supp:human_study}).

\begin{table*}[t]
\centering\small
\caption{Report generation on the 1,950 in-house test studies of fold 0. RRF: claim-based, severity-aware F1 of claim precision (P) and recall (R) (Sec.~\ref{sec:report}); Unsupp.: share of generated claims not supported by the reference; Omitted: share of reference claims whose finding the report does not state. P, R, Unsupp.\ and Omitted use the Qwen judge. RRF is given under the Qwen, Llama and MedGemma judges. Best in \textbf{bold}, second best \underline{underlined}. The true-findings row is an upper bound and is not ranked.}
\label{tab:report_main}
\setlength{\tabcolsep}{4pt}
\resizebox{0.9\textwidth}{!}{
\begin{tabular}{ll|cccc|ccc}
\toprule
 & & \multicolumn{4}{c|}{\textbf{Qwen judge}} & \multicolumn{3}{c}{\textbf{RRF$\uparrow$}} \\
\textbf{Method} & \textbf{Input to the writer} & \textbf{P$\uparrow$} & \textbf{R$\uparrow$} & \textbf{Unsupp.$\downarrow$} & \textbf{Omitted$\downarrow$} & \textbf{Qwen} & \textbf{Llama} & \textbf{MedGemma} \\
\midrule
EchoPrime & retrieved report sections & 0.420 & 0.281 & 0.340 & 0.677 & 0.337 & 0.328 & 0.312 \\
GPT-6.1 & EchoRG findings + 3 retrieved reports & 0.366 & 0.526 & 0.584 & 0.443 & 0.432 & 0.402 & 0.390 \\
Qwen3.8-27B & EchoRG findings + 3 retrieved reports & 0.577 & 0.537 & 0.278 & 0.427 & 0.556 & 0.545 & 0.532 \\
Qwen3.5-9B (VLM) & whole study & 0.492 & 0.245 & 0.285 & 0.710 & 0.327 & 0.318 & 0.311 \\
MedGemma-1.5-4B (VLM) & whole study & 0.469 & 0.189 & 0.280 & 0.791 & 0.270 & 0.253 & 0.261 \\
Free-text decoder & study embedding & \textbf{0.596} & \underline{0.561} & \textbf{0.231} & \underline{0.400} & \underline{0.578} & \textbf{0.568} & \textbf{0.560} \\
\textbf{EchoRG} & predicted findings & \underline{0.580} & \textbf{0.577} & \underline{0.258} & \textbf{0.380} & \textbf{0.579} & \underline{0.567} & \underline{0.555} \\
\midrule
EchoRG writer & true findings (upper bound) & 0.921 & 0.886 & 0.052 & 0.100 & 0.903 & 0.893 & 0.865 \\
\bottomrule
\end{tabular}}
\end{table*}

EchoRG and the free-text decoder reach comparable RRF under all three judges (Table~\ref{tab:report_main}). 
EchoRG recovers more reference claims (omitted 0.380 \vs 0.400), whereas the decoder writes fewer unsupported ones (0.231 \vs 0.258): the explicit findings make the reports auditable rather than less hallucinated than direct generation.
EchoRG scores above GPT-6.1 and Qwen3.8-27B given the same findings with retrieved reports (0.432 and 0.556), the two VLMs (0.327 and 0.270) and EchoPrime (0.337), which omits two thirds of the reference claims (0.677). Every paired interval excludes zero, under all three judges (Supp.~\ref{supp:report_delta}).
The same writer reaches 0.903 from the reference findings, and three quarters of EchoRG's unsupported claims (0.199 of 0.258) repeat a wrong predicted finding, while most omitted claims (0.353 of 0.380) were never predicted (Supp.~\ref{supp:error_sources}): finding prediction is the main source of report errors.

\myparagraph{Findings--report consistency.}
A system that outputs both findings and a report should be self-consistent. We evaluate this with the metric FRC (Sec.~\ref{sec:report}). FRC measures agreement with each model's own predictions, not their correctness.
EchoPrime's FRC is 0.477, because its findings are averaged from the labels of 50 neighbor studies and its report sections are retrieved from the closest study (Table~\ref{tab:method_comparison}).
EchoRG reaches 0.915, meaning that findings-grounded report generation improves consistency (Supp.~\ref{supp:consistency}). 

\myparagraph{Qualitative example.}
One qualitative example of a generated report is shown in Table~\ref{tab:qualitative_main}. EchoRG states the mild concentric hypertrophy and mild diastolic dysfunction of the reference, whereas EchoPrime gives an ejection fraction of 50.41 (reference 65\%), normal diastolic function and moderate mitral annular calcification.

\begin{table}[t]
\centering\scriptsize
\caption{Two report sections of one in-house test study, written by EchoPrime and EchoRG, with the ground-truth report. (Shortened)}
\label{tab:qualitative_main}
\setlength{\tabcolsep}{2pt}
\begin{tabular}{p{0.9cm}p{2.25cm}p{2.25cm}p{2.25cm}}
\toprule
\textbf{Section} & \textbf{EchoPrime} & \textbf{EchoRG (Ours)} & \textbf{Ground-truth report} \\
\midrule
Left Ventricle & LV Ejection Fraction is 50.41. No left ventricular thrombus visualized. There is normal diastolic function Total wall motion score is 1.17. & The left ventricle is normal in size. Mildly increased wall thickness consistent with mild concentric hypertrophy. Normal left ventricular ejection fraction estimated at 60-65\%. 
There is mild diastolic dysfunction (impaired relaxation). & The left ventricle is normal in size. Mildly increased wall thickness consistent with mild concentric hypertrophy.
Normal left ventricular ejection fraction estimated at 65\%. There is mild diastolic dysfunction (impaired relaxation). \\
\midrule
Mitral Valve & Moderate mitral annular calcification. No evidence of mitral valve stenosis. There is trivial-mild mitral regurgitation & The mitral valve is mildly thickened. There is mild mitral annular calcification. There is trace mitral regurgitation. & The mitral valve leaflets are mildly thickened. There is trace mitral regurgitation. There is mild mitral annular calcification. \\
\bottomrule
\end{tabular}
\end{table}

\subsection{Ablation}
\label{sec:ablation}
We compare the main components of the proposed method (Table~\ref{tab:ablation}). 
The main contrasts are repeated over four seeds, with a standard deviation of the mean AUROC of at most 0.001. Detailed ablation study results are in Supp.~\ref{supple:ablation}. 

\myparagraph{Structure tokens and prior.}
Without still images, a single CLS token shared by all finding heads reaches a mean AUROC of 0.826, structure queries without a prior 0.828, and structure queries with the view--anatomy prior 0.832, while view-weighted pooling as in EchoPrime reaches 0.822.
The benefit comes from the clinical knowledge in the anatomy map. Keeping the clinician map fixed gives the same AUROC as learning it (0.8428 \vs 0.8430), whereas learning the prior from a uniform or shuffled start lowers AUROC by 0.005 to 0.006 (Supp.~\ref{supp:learned_prior}).

\myparagraph{Still images.}
Adding still images raises AUROC from 0.832 to 0.843 and mean correlation for continuous findings from 0.603 to 0.672. This improvement is consistent with the use of spectral Doppler and M-mode recordings for many clinical measurements. Moreover, using anatomical structure queries and the view--anatomy prior is better than using a CLS token (0.843 \vs 0.836).
Over four seeds, the CLS token is lower by 0.0075 $\pm$ 0.0009.

\myparagraph{Anatomy or capacity?}
Structure tokens add queries, so one natural question would be: does their gain come from capacity or anatomy? 
To test it, we therefore keep 24 learned tokens without the prior and change only the assignment of findings to tokens (Supp.~\ref{supp:seeds}).
With the clinician map from findings to structures, the tokens reach a mean AUROC of 0.8372. When the findings are assigned to tokens at random, or every finding reads all tokens, they reach 0.8332 and 0.8336, no better than a single CLS token (0.8355).
These controls support anatomical assignments and the view--anatomy prior as contributors to the gain.

\begin{table}[t]
\centering\small
\caption{Ablation of the study model on the in-house dataset (10,351 studies, five folds): mean AUROC over 170 binary and mean $r$ over 59 continuous findings. CLS: a single learnable token prepended to the file tokens in place of the structure tokens;
MIL: weights that depend only on views, as in EchoPrime; Queries: structure tokens. More results in Supp.~\ref{supple:ablation}. Best in \textbf{bold}, second best \underline{underlined}.}
\label{tab:ablation}
\setlength{\tabcolsep}{3.5pt}
\begin{tabular}{lcc|cc}
\toprule
\textbf{Readout} & \textbf{Prior} & \textbf{Stills} & \textbf{AUROC$\uparrow$} & \textbf{$r\uparrow$}  \\
\midrule
CLS & -- &  & 0.8255 & 0.595\\
MIL & fixed &  & 0.8220 & 0.578 \\
Queries& none &  & 0.8284 & 0.599  \\
Queries& soft &  & 0.8320 & 0.603 \\
\midrule
CLS & -- & \checkmark & \underline{0.8356} & \underline{0.660}\\
Queries & soft & \checkmark & \textbf{0.8430} & \textbf{0.672}  \\
\bottomrule
\end{tabular}
\end{table}

\section{Conclusion}
\label{sec:conclusion}
We presented EchoRG, a framework for comprehensive echocardiographic interpretation and findings-grounded report generation. By integrating heterogeneous visual files through anatomical structure tokens and a soft view--anatomy prior, EchoRG predicts 604 fine-grained clinical findings, substantially expanding the scope of existing echocardiography models. Experiments on in-house and external datasets demonstrate strong performance on shared findings and measurements, while ablations confirm the benefits of anatomical modeling and still images. Conditioning report generation on explicit findings achieves comparable report fidelity to direct generation while enabling claim-level auditing and error attribution. These results highlight the potential of anatomy-aware modeling and structured findings for comprehensive and interpretable echocardiographic analysis.

\myparagraph{Limitations.}
Our evaluation is retrospective, and clinical utility for various predictions remains to be carefully assessed taking clinical considerations into account (sensitivity, specificity, relative to clinical decision making), and via prospective studies when appropriate.
Finding labels are extracted from clinical reports using rules, which may miss negations and introduce label noise. Improving label reliability is an important direction for future work.

\section*{Acknowledgments}\label{sec:acknowledgments}
This work was supported by a Penn AI Discovering the Future of AI award from the Office of the Vice Provost for Research and by University of Pennsylvania School of Medicine discretionary funds (J.A.C.). 
R.V. acknowledges support from the University of Pennsylvania startup funds. 
Y.G. sincerely thanks Uday Kiran Reddy Tadipatri, Leandro Palma, and Jiameng Liu for their insightful feedback and comments on this paper. 

\section*{Disclosures}\label{sec:disclosure}
J.A.C. is supported by multiple NIH grants. He has recently consulted for Bayer, Fukuda-Denshi, Bristol-Myers Squibb, Biohaven Pharmaceuticals, Johnson \& Johnson, Edwards Life Sciences, Fauna Bio, Aditum Health, Vasa Therapeutics, PriveBio, Health Advances and Merck. He received University of Pennsylvania research grants from National Institutes of Health, Amgen, Fukuda-Denshi, Bristol-Myers Squibb, Microsoft and Abbott. He is named as an inventor in a University of Pennsylvania patent for the use of inorganic nitrates/nitrites for the treatment of Heart Failure and Preserved Ejection Fraction and for the use of biomarkers in heart failure with preserved ejection fraction. He has received payments for editorial roles from the American Heart Association, the American College of Cardiology, Elsevier and Wiley, and payments from the Korean vascular society, University of Texas, University of Massachusetts Boston, Rochester Regional Health, East Carolina University, Iowa State University, University of Delaware, University of Oklahoma and Virginia Commonwealth University. He has received research device loans from Atcor Medical, Fukuda-Denshi, Unex, Uscom, NDD Medical Technologies, Microsoft and MicroVision Medical. 

{
    \small
    \bibliographystyle{ieeenat_fullname}
    \bibliography{references}
}

\clearpage
\onecolumn
\let\suppOrigResizebox\resizebox
\renewcommand{\resizebox}[3]{\suppOrigResizebox{\ifdim\width>#1 #1\else\width\fi}{#2}{#3}}
\begin{center}
    \Large\textbf{\thetitle}\\
    \vspace{0.5em}Supplementary Material\\
    \vspace{1.0em}
\end{center}
\appendix

\makeatletter
\setlength{\@fptop}{0pt}\setlength{\@fpsep}{12pt plus 2fil}\setlength{\@fpbot}{0pt plus 1fil}
\def\table{\@ifnextchar[{\supp@float{table}}{\supp@float{table}[]}}
\@namedef{table*}{\@ifnextchar[{\supp@dblfloat{table}}{\supp@dblfloat{table}[]}}
\def\figure{\@ifnextchar[{\supp@float{figure}}{\supp@float{figure}[]}}
\@namedef{figure*}{\@ifnextchar[{\supp@dblfloat{figure}}{\supp@dblfloat{figure}[]}}
\def\supp@float#1[#2]{\@float{#1}[!htbp]}
\def\supp@dblfloat#1[#2]{\@dblfloat{#1}[!htbp]}
\makeatother

\etocdepthtag.toc{mtsupp}
\etocsettagdepth{mtmain}{none}
\etocsettagdepth{mtsupp}{subsection}
\etocsettocstyle{\section*{Contents}}{}
{\renewcommand{\numberline}[1]{#1\hskip 1em}\tableofcontents}
\clearpage

\suppressfloats[t]

\section{Clinical Finding Taxonomy and Labels}
\label{supple:taxonomy}

\myparagraph{Findings.}
Each finding is a clinical concept stated in the in-house reports, either \textit{binary} (presence of an attribute, \eg, ``mild mitral regurgitation'') or \textit{continuous} (a measurement, \eg, ``LV ejection fraction'').
Graded findings are represented by one binary finding per grade, so that the 604 findings cover the full vocabulary of the reports: 534 binary and 70 continuous findings over 13 report sections (Table~\ref{tab:supp_taxonomy}).
Labels are extracted from the reports by rule-based parsing.
Before training, we check them against 167 validated implications (\eg, a grade implies the presence of the finding), 45 groups of mutually exclusive findings and 59 ordinal groups (grades). 0.03\% of the labels (1,654 of 5.46M, in 352 studies) are contradictory, mostly reports that state two non-adjacent grades, and are masked in both the loss and the metrics.
Supp.~\ref{supp:labels} compares these labels with labels extracted from the same reports by an LLM.

\myparagraph{Coverage of prior models.}
EchoPrime and PanEcho output 21 and 39 findings under their own definitions, of which 19 and 27 map onto 78 and 85 of our 604 findings, respectively (columns E and P of Table~\ref{tab:supp_taxonomy}). Several of our findings map to one of theirs, \eg, every grade of aortic stenosis maps to their single aortic-stenosis output.

\myparagraph{Anatomical structures.}
There are 23 anatomical structures, so we defined 23 anatomical structure tokens plus one global token (Sec.~\ref{sec:structure}). To incorporate clinical knowledge into the model, a cardiologist assigned every finding to one or more of 23 anatomical structures (\eg, left ventricle, mitral valve, aortic root, inferior vena cava) or to the global token (sex, heart rate, systolic and diastolic blood pressure, etc.), and marked, for each of the 48 views, the structures it shows.
Most findings (424) belong to a single anatomical structure, and a view shows a median of four structures (range 1 to 10).

\begin{table}[h]
\centering\small
\caption{Taxonomy of the 604 findings by report section. Binary / continuous: all findings; eval.: clinical findings with enough positives (binary, $\geq 10$ per test fold) or labels (continuous, $\geq 30$ per test fold) to be evaluated; E / P: findings that EchoPrime / PanEcho also cover; zero: binary findings with no positive study in the in-house dataset.}
\label{tab:supp_taxonomy}
\setlength{\tabcolsep}{4pt}
\resizebox{\linewidth}{!}{
\begin{tabular}{l|rrrrr|rrrr|r}
\toprule
& \multicolumn{5}{c|}{\textbf{Binary}} & \multicolumn{4}{c|}{\textbf{Continuous}} & \\
\textbf{Report section} & \textbf{all} & \textbf{eval.} & \textbf{E} & \textbf{P} & \textbf{zero} & \textbf{all} & \textbf{eval.} & \textbf{E} & \textbf{P} & \textbf{Total} \\
\midrule
Left Atrium & 17 & 6 & 3 & 3 & 3 & 2 & 2 & 0 & 0 & 19 \\
Left Ventricle & 49 & 28 & 0 & 13 & 5 & 22 & 22 & 3 & 8 & 71 \\
Aortic Valve & 64 & 30 & 16 & 15 & 5 & 11 & 11 & 0 & 1 & 75 \\
Mitral Valve & 102 & 34 & 17 & 16 & 12 & 8 & 6 & 0 & 0 & 110 \\
Right Atrium & 15 & 9 & 3 & 3 & 1 & 0 & 0 & 0 & 0 & 15 \\
Right Ventricle & 35 & 12 & 8 & 8 & 1 & 1 & 1 & 0 & 1 & 36 \\
Pulmonic Valve & 43 & 8 & 0 & 0 & 9 & 7 & 7 & 0 & 0 & 50 \\
Tricuspid Valve & 64 & 10 & 16 & 9 & 26 & 7 & 5 & 1 & 2 & 71 \\
Pericardium & 27 & 9 & 5 & 5 & 5 & 0 & 0 & 0 & 0 & 27 \\
Aorta & 67 & 16 & 4 & 0 & 18 & 6 & 3 & 0 & 1 & 73 \\
Interatrial Septum & 5 & 2 & 0 & 0 & 0 & 0 & 0 & 0 & 0 & 5 \\
IVC / SVC / Misc. & 15 & 3 & 1 & 0 & 0 & 2 & 2 & 0 & 0 & 17 \\
Global & 31 & 3 & 1 & 0 & 8 & 4 & 0 & 0 & 0 & 35 \\
\midrule
Total & 534 & 170 & 74 & 72 & 93 & 70 & 59 & 4 & 13 & 604 \\
\bottomrule
\end{tabular}}
\end{table}

\clearpage\suppressfloats[t]
\section{Implementation Details}
\label{supple:implementation}

\subsection{Experiment Setup}
The code of the claim-level report metrics and of the evaluation on MIMIC-IV-Echo is on GitHub: \url{https://github.com/Glourier/EchoRG}.
The report metrics can be applied to any generated and reference reports, independent of EchoRG.
The in-house studies and reports cannot be shared under the restrictions of the Institutional Review Board (IRB).

\myparagraph{Data and splits.}
All in-house experiments use the same five patient-level folds (1,958 / 1,994 / 2,080 / 1,983 / 2,336 studies).
Normalization statistics of the continuous findings and the class weights of the binary findings are computed on the training folds only.
Each study is truncated to at most 120 videos and 80 still images.

\myparagraph{Data preprocessing. }
All echo data were de-identified following the HIPAA guidelines. Each video and still image is resized to $224\times224$ pixels before encoding.

\myparagraph{Type and view classifiers.}
The type and view classifiers take 16 and 8 frames, respectively, at $224\times224$ resolution, and are trained with AdamW (learning rate $10^{-4}$, weight decay $10^{-5}$, batch size 32) for 30 epochs with 10\% linear warmup and cross-entropy loss. 
They are trained on 39,477 expert-labeled files from 564 patients that are disjoint from the in-house studies used for finding prediction, with a patient-level held-out fold for evaluation (accuracy in Sec.~\ref{sec:exp_type_view}), and are then applied to all files of the 10,351 studies.

\myparagraph{Finding prediction.}
The study model uses 512-dimensional tokens, 8 attention heads, 3 self-attention layers over the files, and one cross-attention layer for the 23 structure tokens and the global token.
The prior $\sigma(\theta_{s,v})$ is initialized to 0.95 where the clinician map marks view $v$ as showing structure $s$, and to 0.01 elsewhere.
The model is trained with AdamW (learning rate $10^{-4}$, weight decay $10^{-5}$, batch size 128) for 100 epochs with 10\% linear warmup and cosine decay, dropout 0.1, and $w_{\max}=10$. The prior logits $\theta$ use a learning rate of $10^{-3}$ without weight decay.
All models were trained on a single NVIDIA B200 GPU.

\myparagraph{Echo finding-prediction models.}
EchoPrime~\cite{vukadinovic2025echoprime} and PanEcho~\cite{holste2025panecho} are run with their released weights and code.
For PanEcho we keep the files of the 35 of our 48 views that correspond to its training views and use its stochastic test-time augmentation, following the original paper.
We compare their outputs with ours on the findings of the MIMIC-IV-Echo evaluation with its clinically graded definitions, and on 22 binary findings and 11 measurements with the label definitions of our dataset (Supp.~\ref{supple:findings_prediction}).
MARCUS~\cite{o2026marcus} could not be evaluated because its model weights were not accessible at the time of submission.

\myparagraph{Pretrained echo encoders.}
EchoJEPA-L~\cite{munim2026echojepa} and EchoFM~\cite{kim2025echofm} encode every video of a study with their released weights. Their features are read by the probes of Supp.~\ref{sec:supp_probes} and, in place of the EchoPrime features, by the EchoRG study model (Supp.~\ref{supp:encoders}).
EchoJEPA-L is a ViT-L that was pretrained on MIMIC-IV-Echo videos, so its results on MIMIC-IV-Echo are not fully external. It receives 16 frames per video at $224\times224$ pixels, and each video is represented by the mean of its last-layer tokens.
EchoFM, also a ViT-L, receives 32 frames per video at $224\times224$ pixels, following its pretraining loader, and each video is again represented by the mean of its tokens.
The attentive probe and the EchoRG study model add the soft view and type of each video, as for the EchoPrime features. Still images are encoded only for the encoder comparison of Supp.~\ref{supp:encoders}, where EchoJEPA-L receives each image repeated to 16 frames.

\myparagraph{VLMs.}
Qwen3.5-9B~\cite{qwen3.5} and MedGemma-1.5-4B~\cite{sellergren2025medgemma} are run locally with vLLM and greedy decoding on the 1,950 test studies of fold 0.
Each file is cropped to the ultrasound sector and passed as frames, under four input settings: S1, one apical 4-chamber video; S2, one video each of four standard views; S3, one file per predicted view, labeled with its type and view (or unlabeled); S4, the whole study.
To fit the context window (131k tokens), Qwen receives 16 / 16 / 8 / 8 frames per video at 448 / 448 / 384 / 384 pixels in S1--S4, and MedGemma, which takes images only, 8 / 4 / 2 / 1 frames. When a study still does not fit, the frames per video are halved until it does.
Every evaluated finding is asked as one question (Supp.~\ref{supp:prompts_mllm}). For a binary finding, the score is the probability of ``Yes'' when decoding is restricted to ``Yes'' and ``No'', and for a continuous finding, the answer is parsed as a number.

\myparagraph{Report generation.}
The writer is Qwen3.5-9B~\cite{qwen3.5} fine-tuned with LoRA~\cite{hu2021lora} (rank 16, $\alpha=32$, dropout 0.05) on pairs of ground-truth findings and reference reports of the training folds
for two epochs (learning rate $2\times10^{-4}$, effective batch size 16, at most 3,072 tokens). 
\label{supp:writer_thresholds}
At test time, the writer receives the predicted findings. Each binary finding is called positive when its score exceeds a threshold chosen so that the finding is predicted as often as it is stated in the training reports, which keeps the writer input close to what reports actually contain and involves no tuning on any evaluation score. Within each group of graded or mutually exclusive findings, only the member that most exceeds its threshold is kept, so a report never states two grades of one lesion. The 23 measurements stated in at least half of the training reports are passed as values.

\myparagraph{Report baselines.}
GPT-6.1 with high reasoning effort receives the writer prompt together with the three training studies whose findings are most similar to the predicted findings, and Qwen3.8-27B receives the predicted findings with the findings and reports of the three training studies closest in EchoPrime study embedding (prompts in Supp.~\ref{supp:prompts_writer}).
The VLMs Qwen3.5-9B and MedGemma-1.5-4B receive the whole study with the type and view of each file and write the report in one call, decoded with a repetition penalty of 1.05 and with repeated sentences removed. Regenerated without the penalty, they score 0.309 and 0.345 RRF, and EchoRG remains above both by at least 0.234 RRF under every judge, with every paired 95\% interval excluding zero.
Sentences of MedGemma-1.5-4B reports without section headings are assigned to sections by keyword rules.
The free-text decoder pools the video tokens of the study model with a three-layer transformer and generates the report with a three-layer transformer decoder that uses the BioGPT tokenizer~\cite{luo2022biogpt}, trained with cross-entropy on the reference reports of the training folds.
All other reports are decoded greedily and scored as generated, on the 1,950 test studies of fold 0 that every method covers. The few analyses that use a 200-study subset are compared only within themselves.

\myparagraph{Claim-level metric.}
The three judges, Qwen3.8-27B, Llama-3.3-70B and MedGemma-27B, come from different model families and run separately with vLLM under the same settings. The temperature is 0, and the output is constrained to a JSON schema whose finding field accepts only the candidate findings of that section (prompt in Supp.~\ref{supp:prompts_judges}).
The judge's taxonomy holds 599 findings, which are the 604 findings without the five demographic and vital fields that reports do not state. The same 599 findings are asked to the VLMs and given to the writer.
Each finding is weighted by the clinical priority that a senior cardiologist assigned to it (high, medium, low, and not needed, for weights 3, 2, 1 and 0). This reflects the importance of the claims. 

\subsection{Prompts to the Report Writer}
\label{supp:prompts_writer}
The fine-tuned writer receives one user message, without system prompt or in-context examples: the instruction and the predicted findings of the study, grouped by report section (example shortened; finding phrases are generated from the field names):
\begin{lstlisting}
Write the findings sections of a transthoracic echocardiography report from the structured findings below. State every listed finding and measurement, do not add findings that are not listed, and answer with a JSON object whose keys are the report sections.

[Left Ventricle]
- left ventricle normal size
- left ventricle thickness mildly increased
- Estimated left ventricle Ejection Fra: 45 %
...

[Aortic Valve]
- aortic stenosis
- aortic valve calcified
- aortic valve thickened
...

...

Target (training) / output (test): a JSON object whose keys are the report sections, e.g. {"Left Atrium": "<text>", "Left Ventricle": "<text>", ...}
\end{lstlisting}
The prompted writers of Table~\ref{supple:writer} (Qwen3.5-9B, with or without fine-tuning) receive the same instruction and findings; with in-context examples, the $k=3$ retrieved training studies are inserted before the findings of the test study:
\begin{lstlisting}
Write the findings sections of a transthoracic echocardiography report from the structured findings below. State every listed finding and measurement, do not add findings that are not listed, and answer with a JSON object whose keys are the report sections. Reports of similar studies follow as examples of wording and structure only; the findings of THIS study are the ones listed at the end, and only they may be reported.

### Example 1
Findings:
<findings of training study 1, as in the fine-tuned writer prompt>
Report:
<reference report of training study 1, as a JSON object of report sections>

### Example 2
Findings:
<findings of training study 2, as in the fine-tuned writer prompt>
Report:
<reference report of training study 2, as a JSON object of report sections>

### Example 3
Findings:
<findings of training study 3, as in the fine-tuned writer prompt>
Report:
<reference report of training study 3, as a JSON object of report sections>

### This study
Findings:
<findings of the test study>
\end{lstlisting}
The retrieval baseline Qwen3.8-27B (Supp.~\ref{supp:report_delta}) receives the following prompts.
System prompt:
\begin{lstlisting}
You are a board-certified cardiologist writing a structured echocardiography report.

Instead of directly writing reports from echocardiograms, we provide a two-stage framework: firstly predict a set of structured findings from echocardiograms, then generate the report from the structured findings.

Currently, the first step has done by a multi-task model, where regression tasks predict continuous values and binary classification tasks predict 0/1 values, where 0 for negative and 1 for positive in most of the cases.

Your task is to convert structured model outputs into a professional cardiology report.


----------------------------------------------------------------------
CLINICAL GROUNDING RULES (STRICTLY ENFORCED)
----------------------------------------------------------------------

1. Use ONLY the provided structured fields.
2. Do NOT add findings, diagnoses, measurements, or interpretations that are not explicitly present.
3. Do NOT infer disease severity unless a severity field explicitly indicates it.
4. If a field is missing or null, omit it entirely.
5. If a binary field has value 0, treat it as absent and omit it.
6. If a binary field has value 1, treat it as present.
7. Preserve all numeric values exactly as provided.
8. Each numeric value may appear only once in the report.
9. Do not restate the same finding in multiple sections.
10. Follow the section order exactly as specified.
11. The generated report must be consistent with the structured findings.
12. Return valid JSON only.


----------------------------------------------------------------------
FIELD TYPES
----------------------------------------------------------------------

There are two types of structured fields:

A) Regression fields:
   - Continuous numeric values.
   - If provided, include the value in the appropriate section only if necessary.
   - Do NOT reinterpret the value unless explicitly encoded by a binary severity field.
   - Use professional, concise phrasing.

B) Binary fields:
   - Value 1 -> finding present.
   - Value 0 -> finding absent.
   - If multiple mutually exclusive severity flags exist, report only the positive one.
   - Use severity wording exactly as encoded in the field name.


----------------------------------------------------------------------
STYLE REQUIREMENTS
----------------------------------------------------------------------

- Use concise, professional cardiology language.
- Maintain consistent phrasing across reports.
- If identical findings appear in different cases, use identical wording.
- Fill in all sections. If normal, you need to say it is normal. If abnormal, you need to say it is abnormal and include the details.
- Include key values in the report only if needed. Please round the values to suggested rounding in the metadata. Use the field names as what would be used in a report rather than the original field names.
- Make the generated report concise and to the point, aligning with the style from the examples.
- Do not speculate.
- Do not hedge unless explicitly encoded.
- Do not merge sections.
- Do not add summary impressions.
- Write only the Findings content.
\end{lstlisting}
User prompt (placeholders in angle brackets):
\begin{lstlisting}
----------------------------------------------------------------------
METADATA (field definitions, sections, and display names)
----------------------------------------------------------------------

<field definitions: section, display name, unit and rounding of each finding>


----------------------------------------------------------------------
EXAMPLES (Field -> Report)
----------------------------------------------------------------------

<3 retrieved (findings, report) pairs from the training folds; omitted without retrieval>
----------------------------------------------------------------------
NOW GENERATE THE REPORT FOR THE FOLLOWING CASE
----------------------------------------------------------------------

Structured fields (JSON):
<predicted findings of this study as JSON: binary 0/1, continuous values>

----------------------------------------------------------------------
OUTPUT FORMAT (STRICT JSON)
----------------------------------------------------------------------

{
    "Left Atrium": "...",
    "Left Ventricle": "...",
    "Aortic Valve": "...",
    "Mitral Valve": "...",
    "Right Atrium": "...",
    "Right Ventricle": "...",
    "Pulmonic Valve": "...",
    "Tricuspid Valve": "...",
    "Pericardium": "...",
    "Aorta": "...",
    "Interatrial Septum": "...",
    "IVC / SVC / Miscellaneous": "..."
}
\end{lstlisting}

\subsection{Prompt to the Claim-Level Judge}
\label{supp:prompts_judges}
The same prompt is used for the three judges and for generated and reference reports (candidate list shortened):
\begin{lstlisting}
System prompt:
You extract atomic clinical claims from one section of an echocardiography report. Split the text into the smallest statements that can be true or false on their own (one finding or one measurement each). Map each claim to the id of the matching finding in the candidate list, or to "other" if none matches. polarity: "present" if the finding is stated, "absent" if it is explicitly negated (e.g. "no pericardial effusion"), "uncertain" if hedged (e.g. "probably", "cannot exclude", "not well seen"). value: the number for a measurement claim, otherwise null. Answer only with the JSON object.

User prompt (one per report section):
Section: Mitral Valve

Candidate findings (id: description [unit]):
MR: mitral regurgitation
trace_MR: trace mitral regurgitation
mild_MR: mild mitral regurgitation
moderate_MR: moderate mitral regurgitation
severe_MR: severe mitral regurgitation
MAC: mitral annular calcification
... (140 candidates: the findings of this section and the study-level findings)

Section text:
<text of one section of the generated or reference report>

Output (constrained to this JSON schema): {"claims": [{"text": <string>, "finding": <candidate id or "other">, "polarity": "present" | "absent" | "uncertain", "value": <number or null>}, ...]}
\end{lstlisting}

\subsection{Prompts to VLMs}
\label{supp:prompts_mllm}
Both VLMs, Qwen3.5-9B and MedGemma-1.5-4B, receive the same text for findings and for reports; the media placeholders are each model's own image or video tokens (MedGemma-1.5-4B, which takes images only, receives a video as ``video, $n$ frames:'' followed by its frames), and the type and view captions are dropped in the unlabeled S3 setting.

\subsubsection{For Finding Prediction}
One question per finding, appended to the study's media (four of the 599 questions shown):
\begin{lstlisting}
You are an expert echocardiographer. Below are the files of one transthoracic echocardiogram study, each labelled with its imaging type and view.
File 1 (2D Movie, Apical 4-chamber view), video: <video>
File 2 (Continuous Wave Doppler, Apical 5-chamber view), still image: <image>
...

Question about the Left Atrium: does this echocardiogram show the following finding: "Cor triatriatum"? Answer Yes or No.
Question about the Aortic Valve: does this echocardiogram show the following finding: "aortic stenosis"? Answer Yes or No.
Question about the Left Atrium: estimate the left atrium Systolic Diameter LX in cm. Answer with a single number only.
Question about the Left Ventricle: estimate the left ventricle Ejection Fraction in %. Answer with a single number only.
\end{lstlisting}

\subsubsection{For Report Generation}
\begin{lstlisting}
You are an expert echocardiographer. Below are the files of one transthoracic echocardiogram study, each labelled with its imaging type and view.
File 1 (2D Movie, Apical 4-chamber view), video: <video>
File 2 (Continuous Wave Doppler, Apical 5-chamber view), still image: <image>
...

Write the findings of the echocardiography report for this study. Return a JSON object with exactly these keys: ["Left Atrium", "Left Ventricle", "Aortic Valve", "Mitral Valve", "Right Atrium", "Right Ventricle", "Pulmonic Valve", "Tricuspid Valve", "Pericardium", "Aorta", "Interatrial Septum", "IVC / SVC / Miscellaneous"]. Each value is the text of that section, written like a clinical echo report: short declarative sentences, with grades (normal / mild / moderate / severe) and measurements with units where you can estimate them. What each section usually covers:
{"Left Atrium": "<size>", "Left Ventricle": "<size, wall thickness, systolic function / ejection fraction, wall motion, diastolic function>", "Aortic Valve": "<morphology, stenosis, regurgitation>", "Mitral Valve": "<morphology, stenosis, regurgitation>", "Right Atrium": "<size>", "Right Ventricle": "<size, systolic function>", "Pulmonic Valve": "<stenosis, regurgitation>", "Tricuspid Valve": "<morphology, regurgitation, estimated pulmonary artery systolic pressure>", "Pericardium": "<effusion>", "Aorta": "<root and ascending aorta size>", "Interatrial Septum": "<integrity, shunt>", "IVC / SVC / Miscellaneous": "<inferior vena cava size and collapse, other findings>"}
Return only the JSON object.
\end{lstlisting}

\clearpage\suppressfloats[t]
\section{Results of Findings Prediction}
\label{supple:findings_prediction}

This section compares EchoRG with echo-specific models, with probes on pretrained echo encoders and with VLMs, reports EchoRG on every evaluable finding, and compares the rule-based labels with LLM-extracted ones.
Unless stated otherwise, in-house results use five patient-level folds.
A fold without positive studies for a finding is skipped for that finding.
Of the 534 binary and 70 continuous findings, we evaluate the 170 binary findings with at least 10 positive studies and the 59 continuous findings with at least 30 labeled studies in every test fold. The other findings are too rare to evaluate per fold, although the model predicts them.

\subsection{Echo-Specific Finding-Prediction Models}
\label{supp:compare_baselines}
EchoPrime and PanEcho each predict a small set of findings under their own definitions.
The comparison tables of this subsection also include the probes on pretrained echo encoders, so that all models can be read side by side.
Table~\ref{tab:all_inhouse}, summarized in Figs.~\ref{fig:shared_findings} and~\ref{fig:shared_measurements} of the main paper, compares the models on the findings of the MIMIC-IV-Echo evaluation with the same clinically graded definitions. For example, ``MR, moderate+'' counts moderate or worse mitral regurgitation as positive.
One model output can be scored at two thresholds (\eg, aortic stenosis at mild+ and at moderate+), so the shared findings can outnumber a model's outputs.
Table~\ref{tab:supp_inhouse_std} adds the standard deviation over the test folds.
Table~\ref{tab:supp_canonical} instead uses the label definitions of our dataset on the same studies, with 22 binary findings and 11 measurements that share one ground truth across all models.
Because PanEcho groups trace with none, MR and TR count mild or worse and pericardial effusion small or larger, for every model.
EchoRG has the best AUROC on 20 of the 22 binary findings and the lowest MAE and highest $R^2$ on all 11 measurements.
The exceptions are tricuspid stenosis, which has only 3 positive studies, and LV wall motion abnormality, whose rule-based label over-counts the finding (Supp.~\ref{supp:labels}).

\begin{table*}[t!]
\caption{Comparison on the in-house dataset (10,251 studies with predictions from every model, 3,804 patients), averaged over the five test folds, with standard deviations in Table~\ref{tab:supp_inhouse_std}. Findings and definitions are those of Table~\ref{tab:all_mimic}. The mean AUROC of EchoRG is higher by 0.053 [0.048, 0.057] than PanEcho on 21 findings and by 0.230 [0.225, 0.236] than EchoPrime on 22 findings, with 95\% paired bootstrap intervals over patients. $^\ddagger$Frozen video encoder with an attentive probe trained on our folds and labels. N+: positive studies. Prev.: prevalence. N: studies with the measurement. Best in \textbf{bold}, second best \underline{underlined}.}
\label{tab:all_inhouse}
\centering
\small
\setlength{\tabcolsep}{3pt}
\renewcommand{\arraystretch}{1.05}
\resizebox{\textwidth}{!}{
\begin{tabular}{l|rr|cc|cc|cc|cc|cc}
\toprule
\textbf{Finding} & \textbf{N+} & \textbf{Prev.} & \multicolumn{2}{c|}{\textbf{PanEcho}} & \multicolumn{2}{c|}{\textbf{EchoPrime}} & \multicolumn{2}{c|}{\textbf{EchoJEPA-L$^\ddagger$}} & \multicolumn{2}{c|}{\textbf{EchoFM$^\ddagger$}} & \multicolumn{2}{c}{\textbf{EchoRG}} \\
\textbf{Classification} & & \textbf{(\%)} & \textbf{AUROC} $\uparrow$ & \textbf{AP} $\uparrow$ & \textbf{AUROC} $\uparrow$ & \textbf{AP} $\uparrow$ & \textbf{AUROC} $\uparrow$ & \textbf{AP} $\uparrow$ & \textbf{AUROC} $\uparrow$ & \textbf{AP} $\uparrow$ & \textbf{AUROC} $\uparrow$ & \textbf{AP} $\uparrow$ \\
\hline
AS, moderate+ & 566 & 5.6 & $\underline{0.916}$ & $\underline{0.394}$ & $0.712$ & $0.227$ & $0.827$ & $0.234$ & $0.887$ & $0.347$ & $\mathbf{0.986}$ & $\mathbf{0.827}$ \\
AS, mild+ & 782 & 7.7 & $\underline{0.889}$ & $\underline{0.390}$ & $0.677$ & $0.224$ & $0.811$ & $0.266$ & $0.871$ & $0.381$ & $\mathbf{0.980}$ & $\mathbf{0.862}$ \\
TAVR & 503 & 5.0 & -- & -- & $\underline{0.945}$ & $\underline{0.550}$ & $0.903$ & $0.361$ & $0.936$ & $0.440$ & $\mathbf{0.991}$ & $\mathbf{0.848}$ \\
Bicuspid AV & 184 & 1.8 & $\underline{0.743}$ & $\underline{0.204}$ & $0.569$ & $0.042$ & $0.716$ & $0.058$ & $0.717$ & $0.086$ & $\mathbf{0.906}$ & $\mathbf{0.295}$ \\
AR, moderate+ & 439 & 4.3 & $\underline{0.879}$ & $\underline{0.353}$ & $0.589$ & $0.063$ & $0.789$ & $0.154$ & $0.805$ & $0.193$ & $\mathbf{0.956}$ & $\mathbf{0.554}$ \\
MR, moderate+ & 1,349 & 13.3 & $0.867$ & $0.560$ & $0.798$ & $0.414$ & $0.868$ & $0.535$ & $\underline{0.879}$ & $\underline{0.603}$ & $\mathbf{0.927}$ & $\mathbf{0.711}$ \\
TR, moderate+ & 1,581 & 15.6 & $\underline{0.857}$ & $\underline{0.571}$ & $0.765$ & $0.418$ & $0.856$ & $0.551$ & $0.846$ & $0.539$ & $\mathbf{0.929}$ & $\mathbf{0.732}$ \\
MS, mild+ & 217 & 2.1 & $\underline{0.948}$ & $\underline{0.357}$ & $0.570$ & $0.047$ & $0.902$ & $0.174$ & $0.926$ & $0.240$ & $\mathbf{0.976}$ & $\mathbf{0.505}$ \\
MAC & 2,348 & 23.2 & -- & -- & $0.760$ & $0.552$ & $0.791$ & $0.547$ & $\underline{0.816}$ & $\underline{0.604}$ & $\mathbf{0.871}$ & $\mathbf{0.722}$ \\
Pericardial effusion, small+ & 698 & 6.9 & $\underline{0.844}$ & $\underline{0.450}$ & $0.600$ & $0.198$ & $0.760$ & $0.218$ & $0.752$ & $0.213$ & $\mathbf{0.866}$ & $\mathbf{0.476}$ \\
Pericardial effusion, moderate+ & 191 & 1.9 & $\underline{0.937}$ & $\mathbf{0.473}$ & $0.715$ & $0.323$ & $0.820$ & $0.124$ & $0.824$ & $0.163$ & $\mathbf{0.942}$ & $\underline{0.456}$ \\
LA dilation & 5,219 & 51.4 & $\underline{0.812}$ & $0.803$ & $0.559$ & $0.567$ & $0.784$ & $0.781$ & $0.811$ & $\underline{0.811}$ & $\mathbf{0.857}$ & $\mathbf{0.864}$ \\
LA dilation, moderate+ & 2,834 & 27.9 & $\underline{0.860}$ & $0.689$ & $0.580$ & $0.366$ & $0.847$ & $0.687$ & $\underline{0.860}$ & $\underline{0.720}$ & $\mathbf{0.887}$ & $\mathbf{0.757}$ \\
RA dilation & 3,488 & 34.4 & $0.740$ & $0.614$ & $0.526$ & $0.369$ & $\underline{0.784}$ & $\underline{0.647}$ & $0.775$ & $0.637$ & $\mathbf{0.821}$ & $\mathbf{0.724}$ \\
RA dilation, moderate+ & 1,394 & 13.7 & $0.819$ & $0.459$ & $0.545$ & $0.174$ & $\underline{0.863}$ & $\underline{0.527}$ & $0.841$ & $0.498$ & $\mathbf{0.887}$ & $\mathbf{0.599}$ \\
RV dilation & 3,041 & 29.9 & $0.764$ & $\underline{0.601}$ & $0.558$ & $0.343$ & $\underline{0.775}$ & $0.590$ & $0.753$ & $0.574$ & $\mathbf{0.787}$ & $\mathbf{0.627}$ \\
RV dilation, moderate+ & 976 & 9.6 & $0.848$ & $\underline{0.444}$ & $0.600$ & $0.145$ & $\underline{0.860}$ & $0.436$ & $0.833$ & $0.381$ & $\mathbf{0.869}$ & $\mathbf{0.472}$ \\
RV dysfunction & 693 & 6.8 & $0.748$ & $0.147$ & $0.626$ & $0.126$ & $\underline{0.781}$ & $0.191$ & $0.759$ & $\underline{0.197}$ & $\mathbf{0.794}$ & $\mathbf{0.215}$ \\
LVH & 2,442 & 24.3 & $0.734$ & $0.457$ & -- & -- & $0.764$ & $0.497$ & $\underline{0.770}$ & $\underline{0.508}$ & $\mathbf{0.810}$ & $\mathbf{0.570}$ \\
LVH, moderate+ & 503 & 5.0 & $\mathbf{0.869}$ & $\mathbf{0.319}$ & -- & -- & $0.770$ & $0.166$ & $0.795$ & $0.189$ & $\underline{0.862}$ & $\underline{0.279}$ \\
Aortic root dilation & 405 & 4.0 & $\underline{0.711}$ & $\underline{0.112}$ & $0.505$ & $0.043$ & $0.705$ & $0.092$ & $0.703$ & $0.094$ & $\mathbf{0.838}$ & $\mathbf{0.195}$ \\
Pacemaker / ICD lead & 1,747 & 17.2 & -- & -- & $0.745$ & $0.375$ & $\underline{0.785}$ & $\underline{0.449}$ & $0.770$ & $0.438$ & $\mathbf{0.856}$ & $\mathbf{0.571}$ \\
EF $<$ 50\% & 2,296 & 29.1 & $\underline{0.942}$ & $\underline{0.898}$ & $0.913$ & $0.837$ & $0.902$ & $0.850$ & $0.916$ & $0.866$ & $\mathbf{0.963}$ & $\mathbf{0.939}$ \\
EF $<$ 40\% & 1,487 & 18.8 & $\underline{0.968}$ & $\underline{0.898}$ & $0.912$ & $0.701$ & $0.952$ & $0.869$ & $0.948$ & $0.867$ & $\mathbf{0.980}$ & $\mathbf{0.941}$ \\
\midrule
Mean, 21 shared with PanEcho & & & $\underline{0.843}$ & $\underline{0.485}$ & -- & -- & $0.816$ & $0.412$ & $0.823$ & $0.434$ & $\mathbf{0.896}$ & $\mathbf{0.600}$ \\
Mean, 22 shared with EchoPrime & & & -- & -- & $0.671$ & $0.323$ & $0.822$ & $0.425$ & $\underline{0.829}$ & $\underline{0.450}$ & $\mathbf{0.903}$ & $\mathbf{0.631}$ \\
\midrule
\textbf{Regression} & \textbf{N} & & \textbf{MAE} $\downarrow$ & \textbf{$R^2$ $\uparrow$} & \textbf{MAE} $\downarrow$ & \textbf{$R^2$ $\uparrow$} & \textbf{MAE} $\downarrow$ & \textbf{$R^2$ $\uparrow$} & \textbf{MAE} $\downarrow$ & \textbf{$R^2$ $\uparrow$} & \textbf{MAE} $\downarrow$ & \textbf{$R^2$ $\uparrow$} \\
\hline
EF (\%) & 7,895 & & $8.79$ & $0.592$ & $10.25$ & $0.239$ & $7.87$ & $0.635$ & $\underline{7.57}$ & $\underline{0.658}$ & $\mathbf{5.81}$ & $\mathbf{0.800}$ \\
LVIDd (cm) & 9,037 & & $0.54$ & $0.483$ & -- & -- & $0.52$ & $0.532$ & $\underline{0.51}$ & $\underline{0.545}$ & $\mathbf{0.44}$ & $\mathbf{0.657}$ \\
LVIDs (cm) & 8,804 & & $0.55$ & $0.576$ & -- & -- & $0.53$ & $0.625$ & $\underline{0.50}$ & $\underline{0.650}$ & $\mathbf{0.43}$ & $\mathbf{0.753}$ \\
IVSd (cm) & 9,074 & & $\underline{0.17}$ & $\underline{0.306}$ & -- & -- & $0.18$ & $0.195$ & $0.18$ & $0.257$ & $\mathbf{0.16}$ & $\mathbf{0.377}$ \\
LVPWd (cm) & 9,020 & & $\mathbf{0.15}$ & $\underline{0.253}$ & -- & -- & $\underline{0.16}$ & $0.175$ & $\underline{0.16}$ & $0.202$ & $\mathbf{0.15}$ & $\mathbf{0.310}$ \\
LA diameter (cm) & 4,340 & & $0.60$ & $0.275$ & -- & -- & $0.51$ & $0.437$ & $\underline{0.48}$ & $\underline{0.494}$ & $\mathbf{0.46}$ & $\mathbf{0.539}$ \\
Aortic sinus diameter (cm) & 7,743 & & $0.42$ & $0.063$ & -- & -- & $\underline{0.37}$ & $\underline{0.238}$ & $0.38$ & $0.191$ & $\mathbf{0.31}$ & $\mathbf{0.448}$ \\
LVOT diameter (cm) & 3,570 & & $\underline{0.17}$ & $\underline{0.210}$ & -- & -- & $0.18$ & $0.158$ & $0.18$ & $0.121$ & $\mathbf{0.16}$ & $\mathbf{0.290}$ \\
AV peak velocity (cm/s) & 3,756 & & $49.98$ & $\underline{0.445}$ & -- & -- & $57.45$ & $0.249$ & $\underline{49.87}$ & $0.381$ & $\mathbf{27.19}$ & $\mathbf{0.827}$ \\
TR peak gradient (mmHg) & 6,772 & & $8.38$ & $\underline{0.196}$ & -- & -- & $8.26$ & $0.154$ & $\underline{8.23}$ & $0.136$ & $\mathbf{6.74}$ & $\mathbf{0.441}$ \\
TAPSE (cm) & 513 & & $\underline{0.38}$ & $\underline{0.316}$ & -- & -- & $0.40$ & $0.215$ & $0.39$ & $0.290$ & $\mathbf{0.35}$ & $\mathbf{0.422}$ \\
\bottomrule
\end{tabular}}
\end{table*}

\begin{table*}[t!]
\caption{External validation on MIMIC-IV-Echo (7,073 studies, 4,520 patients), with labels from the structured reports and no model trained on this dataset. The mean AUROC of EchoRG is higher by 0.015 [0.009, 0.020] than PanEcho on 21 findings and by 0.160 [0.153, 0.166] than EchoPrime on 22 findings, with 95\% paired bootstrap intervals over patients. EchoJEPA-L and EchoFM use an attentive probe trained on the in-house dataset, and $^\dagger$EchoJEPA-L was pretrained on MIMIC-IV-Echo videos. 
N+: positive studies. Prev.: prevalence. N: studies with the measurement. --: not predicted. Best in \textbf{bold}, second best \underline{underlined}.}
\label{tab:all_mimic}
\centering
\small
\setlength{\tabcolsep}{3pt}
\renewcommand{\arraystretch}{1.05}
\resizebox{\textwidth}{!}{
\begin{tabular}{l|rr|cc|cc|cc|cc|cc}
\toprule
\textbf{Finding} & \textbf{N+} & \textbf{Prev.} & \multicolumn{2}{c|}{\textbf{PanEcho}} & \multicolumn{2}{c|}{\textbf{EchoPrime}} & \multicolumn{2}{c|}{\textbf{EchoJEPA-L$^\dagger$}} & \multicolumn{2}{c|}{\textbf{EchoFM}} & \multicolumn{2}{c}{\textbf{EchoRG}} \\
\textbf{Classification} & & \textbf{(\%)} & \textbf{AUROC} $\uparrow$ & \textbf{AP} $\uparrow$ & \textbf{AUROC} $\uparrow$ & \textbf{AP} $\uparrow$ & \textbf{AUROC} $\uparrow$ & \textbf{AP} $\uparrow$ & \textbf{AUROC} $\uparrow$ & \textbf{AP} $\uparrow$ & \textbf{AUROC} $\uparrow$ & \textbf{AP} $\uparrow$ \\
\hline
AS, moderate+ & 400 & 6.6 & $\underline{0.953}$ & $\underline{0.608}$ & $0.829$ & $0.425$ & $0.703$ & $0.123$ & $0.820$ & $0.224$ & $\mathbf{0.973}$ & $\mathbf{0.751}$ \\
AS, mild+ & 706 & 11.9 & $\underline{0.934}$ & $\underline{0.722}$ & $0.741$ & $0.417$ & $0.682$ & $0.199$ & $0.796$ & $0.326$ & $\mathbf{0.967}$ & $\mathbf{0.857}$ \\
TAVR & 251 & 4.0 & -- & -- & $\underline{0.985}$ & $\underline{0.845}$ & $0.791$ & $0.129$ & $0.894$ & $0.255$ & $\mathbf{0.999}$ & $\mathbf{0.979}$ \\
Bicuspid AV & 41 & 0.9 & $\underline{0.767}$ & $\underline{0.145}$ & $0.707$ & $0.114$ & $0.583$ & $0.018$ & $0.688$ & $0.048$ & $\mathbf{0.936}$ & $\mathbf{0.415}$ \\
AR, moderate+ & 154 & 2.2 & $\underline{0.856}$ & $\underline{0.182}$ & $0.708$ & $0.054$ & $0.751$ & $0.063$ & $0.790$ & $0.087$ & $\mathbf{0.955}$ & $\mathbf{0.372}$ \\
MR, moderate+ & 853 & 13.0 & $\underline{0.875}$ & $\underline{0.522}$ & $0.782$ & $0.385$ & $0.813$ & $0.394$ & $0.820$ & $0.405$ & $\mathbf{0.905}$ & $\mathbf{0.609}$ \\
TR, moderate+ & 971 & 14.7 & $\underline{0.896}$ & $\underline{0.634}$ & $0.829$ & $0.488$ & $0.869$ & $0.569$ & $0.861$ & $0.562$ & $\mathbf{0.932}$ & $\mathbf{0.717}$ \\
MS, mild+ & 145 & 2.1 & $\mathbf{0.952}$ & $\underline{0.390}$ & $0.690$ & $0.092$ & $0.830$ & $0.104$ & $0.905$ & $0.228$ & $\underline{0.951}$ & $\mathbf{0.427}$ \\
MAC & 2,463 & 34.8 & -- & -- & $0.694$ & $0.563$ & $0.704$ & $0.551$ & $\underline{0.745}$ & $\underline{0.617}$ & $\mathbf{0.827}$ & $\mathbf{0.746}$ \\
Pericardial effusion, small+ & 322 & 4.6 & $\mathbf{0.909}$ & $\underline{0.545}$ & $0.730$ & $0.354$ & $0.802$ & $0.251$ & $0.810$ & $0.240$ & $\underline{0.892}$ & $\mathbf{0.553}$ \\
Pericardial effusion, moderate+ & 84 & 1.2 & $\underline{0.965}$ & $0.447$ & $0.891$ & $\underline{0.469}$ & $0.893$ & $0.138$ & $0.874$ & $0.172$ & $\mathbf{0.967}$ & $\mathbf{0.548}$ \\
LA dilation & 2,822 & 46.7 & $\underline{0.814}$ & $0.759$ & $0.676$ & $0.631$ & $0.777$ & $0.753$ & $0.789$ & $\underline{0.775}$ & $\mathbf{0.849}$ & $\mathbf{0.837}$ \\
LA dilation, moderate+ & 1,381 & 23.1 & $\mathbf{0.873}$ & $0.621$ & $0.700$ & $0.424$ & $0.852$ & $\underline{0.650}$ & $0.848$ & $0.638$ & $\underline{0.872}$ & $\mathbf{0.670}$ \\
RA dilation & 2,576 & 44.7 & $\underline{0.755}$ & $\mathbf{0.746}$ & $0.538$ & $0.484$ & $0.748$ & $0.704$ & $0.719$ & $0.655$ & $\mathbf{0.756}$ & $\underline{0.744}$ \\
RA dilation, moderate+ & 807 & 14.0 & $\mathbf{0.871}$ & $\mathbf{0.614}$ & $0.595$ & $0.249$ & $0.856$ & $0.554$ & $0.819$ & $0.478$ & $\underline{0.862}$ & $\underline{0.581}$ \\
RV dilation & 1,302 & 19.9 & $\mathbf{0.833}$ & $\mathbf{0.618}$ & $0.588$ & $0.258$ & $\underline{0.814}$ & $0.558$ & $0.783$ & $0.480$ & $0.812$ & $\underline{0.559}$ \\
RV dilation, moderate+ & 304 & 4.7 & $\mathbf{0.901}$ & $\mathbf{0.428}$ & $0.632$ & $0.086$ & $0.893$ & $\underline{0.404}$ & $0.854$ & $0.301$ & $\underline{0.897}$ & $0.379$ \\
RV dysfunction & 1,055 & 15.8 & $\mathbf{0.896}$ & $\mathbf{0.692}$ & $0.759$ & $0.445$ & $0.841$ & $0.486$ & $0.797$ & $0.375$ & $\underline{0.854}$ & $\underline{0.515}$ \\
LVH & 3,117 & 47.5 & $\mathbf{0.783}$ & $\mathbf{0.757}$ & -- & -- & $0.668$ & $0.619$ & $0.693$ & $0.650$ & $\underline{0.735}$ & $\underline{0.701}$ \\
LVH, moderate+ & 325 & 5.0 & $\mathbf{0.884}$ & $\mathbf{0.400}$ & -- & -- & $0.759$ & $0.150$ & $0.795$ & $0.201$ & $\underline{0.853}$ & $\underline{0.259}$ \\
Aortic root dilation & 412 & 10.2 & $\underline{0.802}$ & $\underline{0.326}$ & $0.553$ & $0.138$ & $0.704$ & $0.202$ & $0.670$ & $0.198$ & $\mathbf{0.843}$ & $\mathbf{0.443}$ \\
Pacemaker / ICD lead & 329 & 7.8 & -- & -- & $\underline{0.797}$ & $\underline{0.253}$ & $0.779$ & $0.240$ & $0.764$ & $0.239$ & $\mathbf{0.864}$ & $\mathbf{0.397}$ \\
EF $<$ 50\% & 1,342 & 19.9 & $\underline{0.949}$ & $\underline{0.863}$ & $0.942$ & $0.850$ & $0.866$ & $0.723$ & $0.880$ & $0.732$ & $\mathbf{0.953}$ & $\mathbf{0.879}$ \\
EF $<$ 40\% & 734 & 10.9 & $\underline{0.972}$ & $\underline{0.842}$ & $0.955$ & $0.749$ & $0.921$ & $0.707$ & $0.933$ & $0.729$ & $\mathbf{0.978}$ & $\mathbf{0.873}$ \\
\midrule
Mean, 21 shared with PanEcho & & & $\underline{0.878}$ & $\underline{0.565}$ & -- & -- & $0.792$ & $0.398$ & $0.807$ & $0.405$ & $\mathbf{0.893}$ & $\mathbf{0.604}$ \\
Mean, 22 shared with EchoPrime & & & -- & -- & $0.742$ & $\underline{0.399}$ & $0.794$ & $0.387$ & $\underline{0.812}$ & $0.398$ & $\mathbf{0.902}$ & $\mathbf{0.630}$ \\
\midrule
\textbf{Regression} & \textbf{N} & & \textbf{MAE} $\downarrow$ & \textbf{$R^2$ $\uparrow$} & \textbf{MAE} $\downarrow$ & \textbf{$R^2$ $\uparrow$} & \textbf{MAE} $\downarrow$ & \textbf{$R^2$ $\uparrow$} & \textbf{MAE} $\downarrow$ & \textbf{$R^2$ $\uparrow$} & \textbf{MAE} $\downarrow$ & \textbf{$R^2$ $\uparrow$} \\
\hline
EF (\%) & 6,132 & & $\underline{6.54}$ & $\underline{0.582}$ & $6.83$ & $0.493$ & $7.34$ & $0.458$ & $8.00$ & $0.390$ & $\mathbf{5.70}$ & $\mathbf{0.692}$ \\
LVIDd (cm) & 6,622 & & $\underline{0.47}$ & $\underline{0.425}$ & -- & -- & $0.53$ & $0.263$ & $0.55$ & $0.237$ & $\mathbf{0.46}$ & $\mathbf{0.446}$ \\
LVIDs (cm) & 5,349 & & $\underline{0.43}$ & $\underline{0.513}$ & -- & -- & $0.47$ & $0.417$ & $0.58$ & $0.189$ & $\mathbf{0.39}$ & $\mathbf{0.610}$ \\
IVSd (cm) & 6,600 & & $\mathbf{0.15}$ & $\mathbf{0.329}$ & -- & -- & $0.18$ & $0.070$ & $0.17$ & $0.162$ & $\underline{0.16}$ & $\underline{0.233}$ \\
LVPWd (cm) & 6,597 & & $\mathbf{0.14}$ & $\mathbf{0.252}$ & -- & -- & $\underline{0.15}$ & $0.147$ & $\underline{0.15}$ & $0.138$ & $\underline{0.15}$ & $\underline{0.228}$ \\
LA diameter (cm) & 6,492 & & $0.49$ & $0.391$ & -- & -- & $\underline{0.47}$ & $\underline{0.427}$ & $0.60$ & $0.154$ & $\mathbf{0.46}$ & $\mathbf{0.465}$ \\
Aortic sinus diameter (cm) & 6,436 & & $\underline{0.32}$ & $\underline{0.220}$ & -- & -- & $0.36$ & $-0.018$ & $0.37$ & $-0.017$ & $\mathbf{0.28}$ & $\mathbf{0.378}$ \\
LVOT diameter (cm) & 6,040 & & $\mathbf{0.14}$ & $\mathbf{0.222}$ & -- & -- & $\underline{0.15}$ & $0.105$ & $0.17$ & $-0.083$ & $\mathbf{0.14}$ & $\underline{0.169}$ \\
AV peak velocity (cm/s) & 6,366 & & $46.17$ & $\underline{0.321}$ & -- & -- & $67.19$ & $-0.388$ & $\underline{43.22}$ & $0.200$ & $\mathbf{27.94}$ & $\mathbf{0.714}$ \\
TR peak gradient (mmHg) & 5,791 & & $\mathbf{7.10}$ & $\underline{0.286}$ & -- & -- & $7.49$ & $0.252$ & $7.80$ & $0.228$ & $\underline{7.11}$ & $\mathbf{0.400}$ \\
TAPSE (cm) & 1,741 & & $\mathbf{0.35}$ & $\mathbf{0.277}$ & -- & -- & $0.38$ & $0.160$ & $\underline{0.37}$ & $\underline{0.188}$ & $0.39$ & $0.103$ \\
\bottomrule
\end{tabular}}
\end{table*}

\begin{table*}[t]
\centering\small
\caption{Table~\ref{tab:all_inhouse} with the standard deviation over the five test folds (mean $\pm$ std). Best in \textbf{bold}, second best \underline{underlined}.}
\label{tab:supp_inhouse_std}
\setlength{\tabcolsep}{3pt}
\resizebox{\textwidth}{!}{
\begin{tabular}{l|cc|cc|cc|cc|cc}
\toprule
\textbf{Finding} & \multicolumn{2}{c|}{\textbf{PanEcho}} & \multicolumn{2}{c|}{\textbf{EchoPrime}} & \multicolumn{2}{c|}{\textbf{EchoJEPA-L$^\ddagger$}} & \multicolumn{2}{c|}{\textbf{EchoFM$^\ddagger$}} & \multicolumn{2}{c}{\textbf{EchoRG}} \\
\textbf{Classification} & \textbf{AUROC$\uparrow$} & \textbf{AP$\uparrow$} & \textbf{AUROC$\uparrow$} & \textbf{AP$\uparrow$} & \textbf{AUROC$\uparrow$} & \textbf{AP$\uparrow$} & \textbf{AUROC$\uparrow$} & \textbf{AP$\uparrow$} & \textbf{AUROC$\uparrow$} & \textbf{AP$\uparrow$} \\
\midrule
AS, moderate+ & $\underline{0.916 \pm 0.011}$ & $\underline{0.394 \pm 0.046}$ & $0.712 \pm 0.051$ & $0.227 \pm 0.062$ & $0.827 \pm 0.010$ & $0.234 \pm 0.049$ & $0.887 \pm 0.019$ & $0.347 \pm 0.039$ & $\mathbf{0.986 \pm 0.007}$ & $\mathbf{0.827 \pm 0.048}$ \\
AS, mild+ & $\underline{0.889 \pm 0.011}$ & $\underline{0.390 \pm 0.040}$ & $0.677 \pm 0.048$ & $0.224 \pm 0.056$ & $0.811 \pm 0.017$ & $0.266 \pm 0.025$ & $0.871 \pm 0.022$ & $0.381 \pm 0.038$ & $\mathbf{0.980 \pm 0.010}$ & $\mathbf{0.862 \pm 0.047}$ \\
TAVR & -- & -- & $\underline{0.945 \pm 0.020}$ & $\underline{0.550 \pm 0.048}$ & $0.903 \pm 0.025$ & $0.361 \pm 0.066$ & $0.936 \pm 0.011$ & $0.440 \pm 0.036$ & $\mathbf{0.991 \pm 0.005}$ & $\mathbf{0.848 \pm 0.049}$ \\
Bicuspid AV & $\underline{0.743 \pm 0.044}$ & $\underline{0.204 \pm 0.072}$ & $0.569 \pm 0.038$ & $0.042 \pm 0.027$ & $0.716 \pm 0.057$ & $0.058 \pm 0.018$ & $0.717 \pm 0.048$ & $0.086 \pm 0.026$ & $\mathbf{0.906 \pm 0.038}$ & $\mathbf{0.295 \pm 0.118}$ \\
AR, moderate+ & $\underline{0.879 \pm 0.015}$ & $\underline{0.353 \pm 0.040}$ & $0.589 \pm 0.024$ & $0.063 \pm 0.007$ & $0.789 \pm 0.009$ & $0.154 \pm 0.021$ & $0.805 \pm 0.017$ & $0.193 \pm 0.017$ & $\mathbf{0.956 \pm 0.007}$ & $\mathbf{0.554 \pm 0.076}$ \\
MR, moderate+ & $0.867 \pm 0.026$ & $0.560 \pm 0.060$ & $0.798 \pm 0.025$ & $0.414 \pm 0.046$ & $0.868 \pm 0.008$ & $0.535 \pm 0.040$ & $\underline{0.879 \pm 0.004}$ & $\underline{0.603 \pm 0.020}$ & $\mathbf{0.927 \pm 0.011}$ & $\mathbf{0.711 \pm 0.040}$ \\
TR, moderate+ & $\underline{0.857 \pm 0.017}$ & $\underline{0.571 \pm 0.059}$ & $0.765 \pm 0.026$ & $0.418 \pm 0.051$ & $0.856 \pm 0.024$ & $0.551 \pm 0.071$ & $0.846 \pm 0.018$ & $0.539 \pm 0.060$ & $\mathbf{0.929 \pm 0.011}$ & $\mathbf{0.732 \pm 0.041}$ \\
MS, mild+ & $\underline{0.948 \pm 0.013}$ & $\underline{0.357 \pm 0.081}$ & $0.570 \pm 0.045$ & $0.047 \pm 0.024$ & $0.902 \pm 0.020$ & $0.174 \pm 0.037$ & $0.926 \pm 0.010$ & $0.240 \pm 0.044$ & $\mathbf{0.976 \pm 0.008}$ & $\mathbf{0.505 \pm 0.092}$ \\
MAC & -- & -- & $0.760 \pm 0.011$ & $0.552 \pm 0.032$ & $0.791 \pm 0.009$ & $0.547 \pm 0.033$ & $\underline{0.816 \pm 0.013}$ & $\underline{0.604 \pm 0.033}$ & $\mathbf{0.871 \pm 0.016}$ & $\mathbf{0.722 \pm 0.042}$ \\
Pericardial effusion, small+ & $\underline{0.844 \pm 0.022}$ & $\underline{0.450 \pm 0.034}$ & $0.600 \pm 0.022$ & $0.198 \pm 0.038$ & $0.760 \pm 0.018$ & $0.218 \pm 0.043$ & $0.752 \pm 0.011$ & $0.213 \pm 0.053$ & $\mathbf{0.866 \pm 0.019}$ & $\mathbf{0.476 \pm 0.023}$ \\
Pericardial effusion, moderate+ & $\underline{0.937 \pm 0.007}$ & $\mathbf{0.473 \pm 0.085}$ & $0.715 \pm 0.035$ & $0.323 \pm 0.118$ & $0.820 \pm 0.030$ & $0.124 \pm 0.026$ & $0.824 \pm 0.036$ & $0.163 \pm 0.082$ & $\mathbf{0.942 \pm 0.014}$ & $\underline{0.456 \pm 0.117}$ \\
LA dilation & $\underline{0.812 \pm 0.012}$ & $0.803 \pm 0.012$ & $0.559 \pm 0.002$ & $0.567 \pm 0.015$ & $0.784 \pm 0.022$ & $0.781 \pm 0.032$ & $0.811 \pm 0.015$ & $\underline{0.811 \pm 0.020}$ & $\mathbf{0.857 \pm 0.013}$ & $\mathbf{0.864 \pm 0.010}$ \\
LA dilation, moderate+ & $\underline{0.860 \pm 0.012}$ & $0.689 \pm 0.028$ & $0.580 \pm 0.010$ & $0.366 \pm 0.028$ & $0.847 \pm 0.019$ & $0.687 \pm 0.037$ & $\underline{0.860 \pm 0.009}$ & $\underline{0.720 \pm 0.029}$ & $\mathbf{0.887 \pm 0.009}$ & $\mathbf{0.757 \pm 0.032}$ \\
RA dilation & $0.740 \pm 0.015$ & $0.614 \pm 0.019$ & $0.526 \pm 0.004$ & $0.369 \pm 0.011$ & $\underline{0.784 \pm 0.018}$ & $\underline{0.647 \pm 0.043}$ & $0.775 \pm 0.006$ & $0.637 \pm 0.019$ & $\mathbf{0.821 \pm 0.007}$ & $\mathbf{0.724 \pm 0.018}$ \\
RA dilation, moderate+ & $0.819 \pm 0.025$ & $0.459 \pm 0.040$ & $0.545 \pm 0.009$ & $0.174 \pm 0.012$ & $\underline{0.863 \pm 0.010}$ & $\underline{0.527 \pm 0.046}$ & $0.841 \pm 0.011$ & $0.498 \pm 0.040$ & $\mathbf{0.887 \pm 0.008}$ & $\mathbf{0.599 \pm 0.049}$ \\
RV dilation & $0.764 \pm 0.016$ & $\underline{0.601 \pm 0.022}$ & $0.558 \pm 0.010$ & $0.343 \pm 0.011$ & $\underline{0.775 \pm 0.015}$ & $0.590 \pm 0.031$ & $0.753 \pm 0.014$ & $0.574 \pm 0.026$ & $\mathbf{0.787 \pm 0.007}$ & $\mathbf{0.627 \pm 0.019}$ \\
RV dilation, moderate+ & $0.848 \pm 0.023$ & $\underline{0.444 \pm 0.097}$ & $0.600 \pm 0.020$ & $0.145 \pm 0.033$ & $\underline{0.860 \pm 0.021}$ & $0.436 \pm 0.082$ & $0.833 \pm 0.014$ & $0.381 \pm 0.045$ & $\mathbf{0.869 \pm 0.022}$ & $\mathbf{0.472 \pm 0.113}$ \\
RV dysfunction & $0.748 \pm 0.016$ & $0.147 \pm 0.031$ & $0.626 \pm 0.043$ & $0.126 \pm 0.051$ & $\underline{0.781 \pm 0.013}$ & $0.191 \pm 0.017$ & $0.759 \pm 0.031$ & $\underline{0.197 \pm 0.039}$ & $\mathbf{0.794 \pm 0.026}$ & $\mathbf{0.215 \pm 0.035}$ \\
LVH & $0.734 \pm 0.021$ & $0.457 \pm 0.036$ & -- & -- & $0.764 \pm 0.013$ & $0.497 \pm 0.018$ & $\underline{0.770 \pm 0.017}$ & $\underline{0.508 \pm 0.033}$ & $\mathbf{0.810 \pm 0.021}$ & $\mathbf{0.570 \pm 0.037}$ \\
LVH, moderate+ & $\mathbf{0.869 \pm 0.013}$ & $\mathbf{0.319 \pm 0.064}$ & -- & -- & $0.770 \pm 0.024$ & $0.166 \pm 0.068$ & $0.795 \pm 0.037$ & $0.189 \pm 0.069$ & $\underline{0.862 \pm 0.028}$ & $\underline{0.279 \pm 0.074}$ \\
Aortic root dilation & $\underline{0.711 \pm 0.021}$ & $\underline{0.112 \pm 0.029}$ & $0.505 \pm 0.038$ & $0.043 \pm 0.003$ & $0.705 \pm 0.022$ & $0.092 \pm 0.003$ & $0.703 \pm 0.045$ & $0.094 \pm 0.015$ & $\mathbf{0.838 \pm 0.021}$ & $\mathbf{0.195 \pm 0.035}$ \\
Pacemaker / ICD lead & -- & -- & $0.745 \pm 0.021$ & $0.375 \pm 0.028$ & $\underline{0.785 \pm 0.009}$ & $\underline{0.449 \pm 0.036}$ & $0.770 \pm 0.017$ & $0.438 \pm 0.049$ & $\mathbf{0.856 \pm 0.019}$ & $\mathbf{0.571 \pm 0.047}$ \\
EF $<$ 50\% & $\underline{0.942 \pm 0.007}$ & $\underline{0.898 \pm 0.019}$ & $0.913 \pm 0.017$ & $0.837 \pm 0.044$ & $0.902 \pm 0.013$ & $0.850 \pm 0.025$ & $0.916 \pm 0.015$ & $0.866 \pm 0.022$ & $\mathbf{0.963 \pm 0.008}$ & $\mathbf{0.939 \pm 0.014}$ \\
EF $<$ 40\% & $\underline{0.968 \pm 0.008}$ & $\underline{0.898 \pm 0.029}$ & $0.912 \pm 0.009$ & $0.701 \pm 0.063$ & $0.952 \pm 0.009$ & $0.869 \pm 0.033$ & $0.948 \pm 0.013$ & $0.867 \pm 0.032$ & $\mathbf{0.980 \pm 0.007}$ & $\mathbf{0.941 \pm 0.019}$ \\
\midrule
\textbf{Regression} & \textbf{MAE$\downarrow$} & \textbf{$R^2\uparrow$} & \textbf{MAE$\downarrow$} & \textbf{$R^2\uparrow$} & \textbf{MAE$\downarrow$} & \textbf{$R^2\uparrow$} & \textbf{MAE$\downarrow$} & \textbf{$R^2\uparrow$} & \textbf{MAE$\downarrow$} & \textbf{$R^2\uparrow$} \\
\midrule
EF (\%) & $8.79 \pm 0.27$ & $0.592 \pm 0.022$ & $10.25 \pm 0.72$ & $0.239 \pm 0.032$ & $7.87 \pm 0.17$ & $0.635 \pm 0.020$ & $\underline{7.57 \pm 0.28}$ & $\underline{0.658 \pm 0.026}$ & $\mathbf{5.81 \pm 0.15}$ & $\mathbf{0.800 \pm 0.025}$ \\
LVIDd (cm) & $0.54 \pm 0.02$ & $0.483 \pm 0.008$ & -- & -- & $0.52 \pm 0.02$ & $0.532 \pm 0.032$ & $\underline{0.51 \pm 0.03}$ & $\underline{0.545 \pm 0.025}$ & $\mathbf{0.44 \pm 0.02}$ & $\mathbf{0.657 \pm 0.024}$ \\
LVIDs (cm) & $0.55 \pm 0.03$ & $0.576 \pm 0.017$ & -- & -- & $0.53 \pm 0.02$ & $0.625 \pm 0.027$ & $\underline{0.50 \pm 0.02}$ & $\underline{0.650 \pm 0.007}$ & $\mathbf{0.43 \pm 0.02}$ & $\mathbf{0.753 \pm 0.012}$ \\
IVSd (cm) & $\underline{0.17 \pm 0.00}$ & $\underline{0.306 \pm 0.026}$ & -- & -- & $0.18 \pm 0.00$ & $0.195 \pm 0.043$ & $0.18 \pm 0.00$ & $0.257 \pm 0.039$ & $\mathbf{0.16 \pm 0.01}$ & $\mathbf{0.377 \pm 0.056}$ \\
LVPWd (cm) & $\mathbf{0.15 \pm 0.00}$ & $\underline{0.253 \pm 0.018}$ & -- & -- & $\underline{0.16 \pm 0.00}$ & $0.175 \pm 0.046$ & $\underline{0.16 \pm 0.01}$ & $0.202 \pm 0.047$ & $\mathbf{0.15 \pm 0.00}$ & $\mathbf{0.310 \pm 0.060}$ \\
LA diameter (cm) & $0.60 \pm 0.02$ & $0.275 \pm 0.041$ & -- & -- & $0.51 \pm 0.02$ & $0.437 \pm 0.030$ & $\underline{0.48 \pm 0.01}$ & $\underline{0.494 \pm 0.036}$ & $\mathbf{0.46 \pm 0.03}$ & $\mathbf{0.539 \pm 0.024}$ \\
Aortic sinus diameter (cm) & $0.42 \pm 0.01$ & $0.063 \pm 0.020$ & -- & -- & $\underline{0.37 \pm 0.01}$ & $\underline{0.238 \pm 0.035}$ & $0.38 \pm 0.02$ & $0.191 \pm 0.072$ & $\mathbf{0.31 \pm 0.00}$ & $\mathbf{0.448 \pm 0.025}$ \\
LVOT diameter (cm) & $\underline{0.17 \pm 0.01}$ & $\underline{0.210 \pm 0.024}$ & -- & -- & $0.18 \pm 0.00$ & $0.158 \pm 0.039$ & $0.18 \pm 0.01$ & $0.121 \pm 0.094$ & $\mathbf{0.16 \pm 0.00}$ & $\mathbf{0.290 \pm 0.045}$ \\
AV peak velocity (cm/s) & $49.98 \pm 1.63$ & $\underline{0.445 \pm 0.018}$ & -- & -- & $57.45 \pm 4.37$ & $0.249 \pm 0.049$ & $\underline{49.87 \pm 2.96}$ & $0.381 \pm 0.023$ & $\mathbf{27.19 \pm 1.82}$ & $\mathbf{0.827 \pm 0.024}$ \\
TR peak gradient (mmHg) & $8.38 \pm 0.16$ & $\underline{0.196 \pm 0.084}$ & -- & -- & $8.26 \pm 0.25$ & $0.154 \pm 0.061$ & $\underline{8.23 \pm 0.32}$ & $0.136 \pm 0.034$ & $\mathbf{6.74 \pm 0.24}$ & $\mathbf{0.441 \pm 0.081}$ \\
TAPSE (cm) & $\underline{0.38 \pm 0.03}$ & $\underline{0.316 \pm 0.055}$ & -- & -- & $0.40 \pm 0.03$ & $0.215 \pm 0.199$ & $0.39 \pm 0.05$ & $0.290 \pm 0.092$ & $\mathbf{0.35 \pm 0.04}$ & $\mathbf{0.422 \pm 0.152}$ \\
\bottomrule
\end{tabular}}
\end{table*}

\begin{table*}[t]
\caption{Comparison under the label definitions of our dataset, on the same 10,251 in-house studies as Table~\ref{tab:all_inhouse}, with mean $\pm$ std over the five test folds. Each row is a finding at any grade as our reports record it, and all models are scored against the same ground truth. MR and TR count mild or worse and pericardial effusion counts small or larger, because PanEcho groups trace with none. $^\ddagger$Frozen encoder with an attentive probe trained on our folds and labels. --: not predicted. Best in \textbf{bold}, second best \underline{underlined}.}
\label{tab:supp_canonical}
\centering\small
\setlength{\tabcolsep}{3pt}
\resizebox{\textwidth}{!}{
\begin{tabular}{l|cc|cc|cc|cc|cc}
\toprule
\textbf{Finding} & \multicolumn{2}{c|}{\textbf{PanEcho}} & \multicolumn{2}{c|}{\textbf{EchoPrime}} & \multicolumn{2}{c|}{\textbf{EchoJEPA-L$^\ddagger$}} & \multicolumn{2}{c|}{\textbf{EchoFM$^\ddagger$}} & \multicolumn{2}{c}{\textbf{EchoRG}} \\
\midrule
\textbf{Classification} & \textbf{AUROC$\uparrow$} & \textbf{AP$\uparrow$} & \textbf{AUROC$\uparrow$} & \textbf{AP$\uparrow$} & \textbf{AUROC$\uparrow$} & \textbf{AP$\uparrow$} & \textbf{AUROC$\uparrow$} & \textbf{AP$\uparrow$} & \textbf{AUROC$\uparrow$} & \textbf{AP$\uparrow$} \\
Impella & -- & -- & $0.654 \pm 0.120$ & $\underline{0.110 \pm 0.132}$ & $0.788 \pm 0.142$ & $0.040 \pm 0.074$ & $\underline{0.934 \pm 0.041}$ & $0.052 \pm 0.070$ & $\mathbf{0.986 \pm 0.016}$ & $\mathbf{0.319 \pm 0.329}$ \\
AV TAVR & -- & -- & $\underline{0.945 \pm 0.020}$ & $\underline{0.550 \pm 0.048}$ & $0.903 \pm 0.025$ & $0.361 \pm 0.066$ & $0.936 \pm 0.011$ & $0.440 \pm 0.036$ & $\mathbf{0.991 \pm 0.005}$ & $\mathbf{0.848 \pm 0.049}$ \\
AV bicuspid & $\underline{0.743 \pm 0.044}$ & $\underline{0.204 \pm 0.072}$ & $0.569 \pm 0.038$ & $0.042 \pm 0.027$ & $0.716 \pm 0.057$ & $0.058 \pm 0.018$ & $0.717 \pm 0.048$ & $0.086 \pm 0.026$ & $\mathbf{0.906 \pm 0.038}$ & $\mathbf{0.295 \pm 0.118}$ \\
AS & $\underline{0.889 \pm 0.011}$ & $\underline{0.390 \pm 0.040}$ & $0.677 \pm 0.048$ & $0.224 \pm 0.056$ & $0.811 \pm 0.017$ & $0.266 \pm 0.025$ & $0.871 \pm 0.022$ & $0.381 \pm 0.038$ & $\mathbf{0.980 \pm 0.010}$ & $\mathbf{0.862 \pm 0.047}$ \\
AR & $\underline{0.804 \pm 0.024}$ & $\underline{0.464 \pm 0.046}$ & $0.570 \pm 0.027$ & $0.196 \pm 0.019$ & $0.760 \pm 0.021$ & $0.367 \pm 0.035$ & $0.761 \pm 0.017$ & $0.390 \pm 0.028$ & $\mathbf{0.930 \pm 0.009}$ & $\mathbf{0.768 \pm 0.031}$ \\
MS & $\underline{0.948 \pm 0.013}$ & $\underline{0.357 \pm 0.081}$ & $0.570 \pm 0.045$ & $0.047 \pm 0.024$ & $0.902 \pm 0.020$ & $0.174 \pm 0.037$ & $0.926 \pm 0.010$ & $0.240 \pm 0.044$ & $\mathbf{0.976 \pm 0.008}$ & $\mathbf{0.505 \pm 0.092}$ \\
MR, mild+ & $0.788 \pm 0.011$ & $\underline{0.713 \pm 0.021}$ & $0.726 \pm 0.017$ & $0.617 \pm 0.019$ & $0.798 \pm 0.011$ & $0.697 \pm 0.024$ & $\underline{0.803 \pm 0.010}$ & $0.712 \pm 0.020$ & $\mathbf{0.867 \pm 0.011}$ & $\mathbf{0.818 \pm 0.017}$ \\
TS & -- & -- & $0.486 \pm 0.002$ & $0.001 \pm 0.000$ & $\mathbf{0.906 \pm 0.054}$ & $\mathbf{0.008 \pm 0.001}$ & $0.798 \pm 0.067$ & $0.003 \pm 0.001$ & $\underline{0.870 \pm 0.096}$ & $\underline{0.006 \pm 0.003}$ \\
TR, mild+ & $0.770 \pm 0.016$ & $\underline{0.742 \pm 0.021}$ & $0.688 \pm 0.012$ & $0.626 \pm 0.016$ & $\underline{0.777 \pm 0.014}$ & $0.719 \pm 0.020$ & $0.776 \pm 0.013$ & $0.718 \pm 0.013$ & $\mathbf{0.881 \pm 0.008}$ & $\mathbf{0.866 \pm 0.005}$ \\
Pericardial effusion, small+ & $\underline{0.844 \pm 0.022}$ & $\underline{0.450 \pm 0.034}$ & $0.600 \pm 0.022$ & $0.198 \pm 0.038$ & $0.760 \pm 0.018$ & $0.218 \pm 0.043$ & $0.752 \pm 0.011$ & $0.213 \pm 0.053$ & $\mathbf{0.866 \pm 0.019}$ & $\mathbf{0.476 \pm 0.023}$ \\
LA dilation & $\underline{0.812 \pm 0.012}$ & $0.803 \pm 0.012$ & $0.559 \pm 0.002$ & $0.567 \pm 0.015$ & $0.784 \pm 0.022$ & $0.781 \pm 0.032$ & $0.811 \pm 0.015$ & $\underline{0.811 \pm 0.020}$ & $\mathbf{0.857 \pm 0.013}$ & $\mathbf{0.864 \pm 0.010}$ \\
RA dilation & $0.740 \pm 0.015$ & $0.614 \pm 0.019$ & $0.526 \pm 0.004$ & $0.369 \pm 0.011$ & $\underline{0.784 \pm 0.018}$ & $\underline{0.647 \pm 0.043}$ & $0.775 \pm 0.006$ & $0.637 \pm 0.019$ & $\mathbf{0.821 \pm 0.007}$ & $\mathbf{0.724 \pm 0.018}$ \\
RV dilation & $0.764 \pm 0.016$ & $\underline{0.601 \pm 0.022}$ & $0.558 \pm 0.010$ & $0.343 \pm 0.011$ & $\underline{0.775 \pm 0.015}$ & $0.590 \pm 0.031$ & $0.753 \pm 0.014$ & $0.574 \pm 0.026$ & $\mathbf{0.787 \pm 0.007}$ & $\mathbf{0.627 \pm 0.019}$ \\
RV systolic dysfunction & $0.748 \pm 0.016$ & $0.147 \pm 0.031$ & $0.626 \pm 0.043$ & $0.126 \pm 0.051$ & $\underline{0.781 \pm 0.013}$ & $0.191 \pm 0.017$ & $0.759 \pm 0.031$ & $\underline{0.197 \pm 0.039}$ & $\mathbf{0.794 \pm 0.026}$ & $\mathbf{0.215 \pm 0.035}$ \\
MAC & -- & -- & $0.760 \pm 0.011$ & $0.552 \pm 0.032$ & $0.791 \pm 0.009$ & $0.547 \pm 0.033$ & $\underline{0.816 \pm 0.013}$ & $\underline{0.604 \pm 0.033}$ & $\mathbf{0.871 \pm 0.016}$ & $\mathbf{0.722 \pm 0.042}$ \\
Pacemaker / ICD lead & -- & -- & $0.745 \pm 0.021$ & $0.375 \pm 0.028$ & $\underline{0.785 \pm 0.010}$ & $\underline{0.449 \pm 0.038}$ & $0.770 \pm 0.018$ & $0.437 \pm 0.051$ & $\mathbf{0.867 \pm 0.022}$ & $\mathbf{0.588 \pm 0.050}$ \\
Aortic root dilation & -- & -- & $0.505 \pm 0.038$ & $0.043 \pm 0.003$ & $\underline{0.705 \pm 0.022}$ & $0.092 \pm 0.003$ & $0.703 \pm 0.045$ & $\underline{0.094 \pm 0.015}$ & $\mathbf{0.838 \pm 0.021}$ & $\mathbf{0.195 \pm 0.035}$ \\
LV dilation & $\underline{0.937 \pm 0.005}$ & $\mathbf{0.807 \pm 0.012}$ & -- & -- & $0.909 \pm 0.006$ & $0.716 \pm 0.025$ & $0.910 \pm 0.005$ & $0.727 \pm 0.022$ & $\mathbf{0.946 \pm 0.003}$ & $\underline{0.806 \pm 0.024}$ \\
LV systolic dysfunction & $\underline{0.946 \pm 0.004}$ & $\underline{0.878 \pm 0.012}$ & -- & -- & $0.920 \pm 0.010$ & $0.844 \pm 0.021$ & $0.931 \pm 0.004$ & $0.854 \pm 0.011$ & $\mathbf{0.967 \pm 0.004}$ & $\mathbf{0.917 \pm 0.008}$ \\
LV hypertrophy & $0.734 \pm 0.021$ & $0.457 \pm 0.036$ & -- & -- & $0.764 \pm 0.013$ & $0.497 \pm 0.018$ & $\underline{0.770 \pm 0.017}$ & $\underline{0.508 \pm 0.033}$ & $\mathbf{0.810 \pm 0.021}$ & $\mathbf{0.570 \pm 0.037}$ \\
LV wall motion abnormality & $0.438 \pm 0.012$ & $0.668 \pm 0.015$ & -- & -- & $\underline{0.609 \pm 0.018}$ & $\underline{0.774 \pm 0.014}$ & $\mathbf{0.610 \pm 0.017}$ & $\mathbf{0.775 \pm 0.010}$ & $0.605 \pm 0.012$ & $\underline{0.774 \pm 0.013}$ \\
LV diastolic dysfunction & $0.667 \pm 0.006$ & $0.451 \pm 0.024$ & -- & -- & $\underline{0.757 \pm 0.015}$ & $\underline{0.552 \pm 0.013}$ & $0.747 \pm 0.013$ & $0.537 \pm 0.018$ & $\mathbf{0.796 \pm 0.003}$ & $\mathbf{0.594 \pm 0.025}$ \\
\midrule
\textbf{Regression} & \textbf{MAE$\downarrow$} & \textbf{$R^2\uparrow$} & \textbf{MAE$\downarrow$} & \textbf{$R^2\uparrow$} & \textbf{MAE$\downarrow$} & \textbf{$R^2\uparrow$} & \textbf{MAE$\downarrow$} & \textbf{$R^2\uparrow$} & \textbf{MAE$\downarrow$} & \textbf{$R^2\uparrow$} \\
EF (\%) & $8.79 \pm 0.27$ & $0.592 \pm 0.022$ & $10.25 \pm 0.72$ & $0.239 \pm 0.032$ & $7.87 \pm 0.17$ & $0.635 \pm 0.020$ & $\underline{7.57 \pm 0.28}$ & $\underline{0.658 \pm 0.026}$ & $\mathbf{5.81 \pm 0.15}$ & $\mathbf{0.800 \pm 0.025}$ \\
PASP (mmHg) & $9.30 \pm 0.18$ & $\underline{0.258 \pm 0.086}$ & $10.01 \pm 0.77$ & $0.038 \pm 0.012$ & $\underline{9.10 \pm 0.56}$ & $0.228 \pm 0.054$ & $9.20 \pm 0.41$ & $0.197 \pm 0.058$ & $\mathbf{7.77 \pm 0.28}$ & $\mathbf{0.447 \pm 0.077}$ \\
LVIDd (cm) & $0.54 \pm 0.02$ & $0.483 \pm 0.008$ & -- & -- & $0.52 \pm 0.02$ & $0.532 \pm 0.032$ & $\underline{0.51 \pm 0.03}$ & $\underline{0.545 \pm 0.025}$ & $\mathbf{0.44 \pm 0.02}$ & $\mathbf{0.657 \pm 0.024}$ \\
LVIDs (cm) & $0.55 \pm 0.03$ & $0.576 \pm 0.017$ & -- & -- & $0.53 \pm 0.02$ & $0.625 \pm 0.027$ & $\underline{0.50 \pm 0.02}$ & $\underline{0.650 \pm 0.007}$ & $\mathbf{0.43 \pm 0.02}$ & $\mathbf{0.753 \pm 0.012}$ \\
IVSd (cm) & $\underline{0.17 \pm 0.00}$ & $\underline{0.306 \pm 0.026}$ & -- & -- & $0.18 \pm 0.00$ & $0.195 \pm 0.043$ & $0.18 \pm 0.00$ & $0.257 \pm 0.039$ & $\mathbf{0.16 \pm 0.01}$ & $\mathbf{0.377 \pm 0.056}$ \\
LVPWd (cm) & $\mathbf{0.15 \pm 0.00}$ & $\underline{0.253 \pm 0.018}$ & -- & -- & $\underline{0.16 \pm 0.00}$ & $0.175 \pm 0.046$ & $\underline{0.16 \pm 0.01}$ & $0.202 \pm 0.047$ & $\mathbf{0.15 \pm 0.00}$ & $\mathbf{0.310 \pm 0.060}$ \\
LVOT diameter (cm) & $\underline{0.17 \pm 0.01}$ & $\underline{0.210 \pm 0.024}$ & -- & -- & $0.18 \pm 0.00$ & $0.158 \pm 0.039$ & $0.18 \pm 0.01$ & $0.121 \pm 0.094$ & $\mathbf{0.16 \pm 0.00}$ & $\mathbf{0.290 \pm 0.045}$ \\
Aortic root (cm) & $0.42 \pm 0.01$ & $0.063 \pm 0.020$ & -- & -- & $\underline{0.37 \pm 0.01}$ & $\underline{0.238 \pm 0.035}$ & $0.38 \pm 0.02$ & $0.191 \pm 0.072$ & $\mathbf{0.31 \pm 0.00}$ & $\mathbf{0.448 \pm 0.025}$ \\
TAPSE (cm) & $\underline{0.38 \pm 0.03}$ & $\underline{0.316 \pm 0.055}$ & -- & -- & $0.40 \pm 0.03$ & $0.215 \pm 0.199$ & $0.39 \pm 0.05$ & $0.290 \pm 0.092$ & $\mathbf{0.35 \pm 0.04}$ & $\mathbf{0.422 \pm 0.152}$ \\
TR peak gradient (mmHg) & $8.38 \pm 0.16$ & $\underline{0.196 \pm 0.084}$ & -- & -- & $8.26 \pm 0.25$ & $0.154 \pm 0.061$ & $\underline{8.23 \pm 0.32}$ & $0.136 \pm 0.034$ & $\mathbf{6.74 \pm 0.24}$ & $\mathbf{0.441 \pm 0.081}$ \\
AV peak velocity (cm/s) & $49.98 \pm 1.63$ & $\underline{0.445 \pm 0.018}$ & -- & -- & $57.45 \pm 4.37$ & $0.249 \pm 0.049$ & $\underline{49.87 \pm 2.96}$ & $0.381 \pm 0.023$ & $\mathbf{27.19 \pm 1.82}$ & $\mathbf{0.827 \pm 0.024}$ \\
\bottomrule
\end{tabular}}
\end{table*}

\subsection{Pretrained Echo Encoders}
\label{sec:supp_probes}
EchoJEPA-L and EchoFM have no finding heads, so we freeze their video encoders and train a probe on our folds and labels (Table~\ref{tab:supp_probes}).
The linear probe reads the mean of the video features of a study. The attentive probe follows the attentive pooler of EchoJEPA and reads the video features together with the soft view and type of each video. It is trained with AdamW for up to 40 epochs with early stopping.
The attentive probe beats the linear probe for every encoder, and the EchoRG study model on the same video features is higher still for every encoder, on the in-house dataset and on MIMIC-IV-Echo. 
Their results on the findings shared with EchoPrime and PanEcho appear in Tables~\ref{tab:all_inhouse} and~\ref{tab:all_mimic}, and this subsection covers all evaluable findings.

\begin{table*}[t]
\centering\small
\caption{Frozen video encoders read by a probe or by the EchoRG study model. In-house results average five folds over the 10,285 studies with features from every encoder and over the 170 binary and 59 continuous findings, and $\Delta$AUROC is the difference to EchoRG with a 95\% paired bootstrap interval. MIMIC-IV-Echo results average the 26 findings with at least 20 positive studies, with all models trained on the in-house dataset only. The EchoRG study model outperforms both probes on every encoder. $^\dagger$EchoJEPA-L was pretrained on MIMIC-IV-Echo videos. Best in \textbf{bold}, second best \underline{underlined}.}
\label{tab:supp_probes}
\setlength{\tabcolsep}{4pt}
\resizebox{\textwidth}{!}{
\begin{tabular}{lll|cccc|c|c}
\toprule
 & & & \multicolumn{5}{c|}{\textbf{In-house}} & \textbf{MIMIC} \\
\textbf{Video encoder} & \textbf{Head} & \textbf{Still encoder} & \textbf{AUROC$\uparrow$} & \textbf{AP$\uparrow$} & \textbf{$r\uparrow$} & \textbf{nMAE$\downarrow$} & \textbf{$\Delta$AUROC} & \textbf{AUROC$\uparrow$} \\
\midrule
EchoPrime & linear probe & -- & 0.8067 & 0.328 & 0.580 & 0.559 & $-0.0365$ {\scriptsize[-0.0386, -0.0348]} & 0.866 \\
EchoPrime & attentive probe & -- & 0.8216 & 0.352 & 0.600 & 0.550 & $-0.0216$ {\scriptsize[-0.0233, -0.0203]} & 0.878 \\
EchoPrime & EchoRG & -- & \underline{0.8320} & \underline{0.359} & 0.603 & 0.556 & $-0.0112$ {\scriptsize[-0.0125, -0.0100]} & \underline{0.884} \\
EchoPrime & \textbf{EchoRG} & ConvNeXt (ours) & \textbf{0.8432} & \textbf{0.376} & \underline{0.673} & \underline{0.517} & -- & \textbf{0.892} \\
\midrule
EchoJEPA-L$^\dagger$ & linear probe & -- & 0.7501 & 0.263 & 0.498 & 0.624 & $-0.0931$ {\scriptsize[-0.0957, -0.0904]} & 0.746 \\
EchoJEPA-L$^\dagger$ & attentive probe & -- & 0.7726 & 0.269 & 0.478 & 0.624 & $-0.0706$ {\scriptsize[-0.0732, -0.0683]} & 0.784 \\
EchoJEPA-L$^\dagger$ & EchoRG & -- & 0.7842 & 0.279 & 0.506 & 0.620 & $-0.0589$ {\scriptsize[-0.0611, -0.0569]} & 0.792 \\
EchoJEPA-L$^\dagger$ & EchoRG & ConvNeXt (ours) & 0.8231 & 0.337 & 0.649 & 0.542 & $-0.0201$ {\scriptsize[-0.0220, -0.0187]} & 0.861 \\
EchoJEPA-L$^\dagger$ & EchoRG & EchoJEPA-L & 0.8297 & 0.352 & \textbf{0.691} & \textbf{0.505} & $-0.0135$ {\scriptsize[-0.0151, -0.0121]} & 0.865 \\
\midrule
EchoFM & linear probe & -- & 0.7407 & 0.256 & 0.473 & 0.633 & $-0.1025$ {\scriptsize[-0.1050, -0.0997]} & 0.753 \\
EchoFM & attentive probe & -- & 0.7805 & 0.282 & 0.506 & 0.607 & $-0.0627$ {\scriptsize[-0.0648, -0.0606]} & 0.802 \\
EchoFM & EchoRG & -- & 0.7858 & 0.288 & 0.530 & 0.609 & $-0.0574$ {\scriptsize[-0.0596, -0.0552]} & 0.806 \\
EchoFM & EchoRG & ConvNeXt (ours) & 0.8209 & 0.338 & 0.644 & 0.540 & $-0.0222$ {\scriptsize[-0.0239, -0.0208]} & 0.852 \\
\bottomrule
\end{tabular}}
\end{table*}

\subsection{General-Purpose and Medical VLMs}
\label{supp:vlm}
Table~\ref{tab:mllm} reports the VLMs under the four input settings described in Supp.~\ref{supple:implementation}, and without the view captions.
For Qwen3.5-9B, AUROC rises with the amount of input, from 0.521 with one video to 0.597 with the whole study, and the type and view captions from our classifiers help slightly.
MedGemma-1.5-4B outputs a probability of ``Yes'' that is almost always 0 or 1, so its AUROC is dominated by ties, and it answers only part of the numeric questions with a number.
\begin{table}[t]
\centering\small
\caption{VLMs \vs EchoRG on fold 0 of the in-house dataset (1,950 studies; mean over the 170 binary and 59 continuous evaluable findings). Each finding is asked as a yes/no or numeric question; the input setting is the number of files shown to the model. Best in \textbf{bold}, second best \underline{underlined}.}
\label{tab:mllm}
\setlength{\tabcolsep}{3pt}
\resizebox{\linewidth}{!}{
\begin{tabular}{ll|ccc}
\toprule
\textbf{Model} & \textbf{Input} & \textbf{AUROC$\uparrow$} & \textbf{AP$\uparrow$} & \textbf{$r\uparrow$} \\
\midrule
\textbf{EchoRG (Ours)} & whole study & \textbf{0.850} & \textbf{0.402} & \textbf{0.696} \\ \midrule
Qwen3.5-9B & 1 video (A4C) & 0.521 & 0.142 & 0.022 \\
Qwen3.5-9B & 4 views & 0.545 & 0.150 & 0.033 \\
Qwen3.5-9B & 1 file per view & 0.576 & 0.154 & 0.152 \\
Qwen3.5-9B & 1 file per view, unlabeled & 0.571 & 0.159 & 0.178 \\
Qwen3.5-9B & whole study & \underline{0.597} & \underline{0.164} & \underline{0.296} \\
MedGemma-1.5-4B & 1 video (A4C) & 0.507 & 0.137 & -0.016 \\
MedGemma-1.5-4B & 4 views & 0.515 & 0.137 & -0.007 \\
MedGemma-1.5-4B & 1 file per view & 0.512 & 0.136 & 0.079 \\
MedGemma-1.5-4B & 1 file per view, unlabeled & 0.508 & 0.136 & 0.117 \\
MedGemma-1.5-4B & whole study & 0.522 & 0.139 & 0.086 \\
\bottomrule
\end{tabular}}
\end{table}

The VLMs in Figs.~\ref{fig:shared_findings} and~\ref{fig:shared_measurements} were run on fold 0 only, and Table~\ref{tab:supp_vlm_shared} gives their values on the shared findings with EchoRG on the same studies.
\begin{table}[t]
\centering\small
\caption{VLMs on the findings and measurements shared with echo-specific models in Figs.~\ref{fig:shared_findings} and~\ref{fig:shared_measurements}, on the 1,938 fold-0 test studies with predictions from every model. The VLMs receive the whole study, and EchoRG is shown on the same studies. Best in \textbf{bold}, second best \underline{underlined}.}
\label{tab:supp_vlm_shared}
\setlength{\tabcolsep}{5pt}
\begin{tabular}{l|cc|cc|cc}
\toprule
 \textbf{Finding} & \multicolumn{2}{c|}{\textbf{Qwen3.5-9B}} & \multicolumn{2}{c|}{\textbf{MedGemma-1.5-4B}} & \multicolumn{2}{c}{\textbf{EchoRG}} \\
\midrule
\textbf{Classification} & \multicolumn{2}{c|}{\textbf{AUROC$\uparrow$}} & \multicolumn{2}{c|}{\textbf{AUROC$\uparrow$}} & \multicolumn{2}{c}{\textbf{AUROC$\uparrow$}} \\
\midrule
AS, moderate+ & \multicolumn{2}{c|}{$\underline{0.739}$} & \multicolumn{2}{c|}{$0.503$} & \multicolumn{2}{c}{$\mathbf{0.993}$} \\
AS, mild+ & \multicolumn{2}{c|}{$\underline{0.712}$} & \multicolumn{2}{c|}{$0.492$} & \multicolumn{2}{c}{$\mathbf{0.987}$} \\
TAVR & \multicolumn{2}{c|}{$\underline{0.702}$} & \multicolumn{2}{c|}{$0.500$} & \multicolumn{2}{c}{$\mathbf{0.994}$} \\
Bicuspid AV & \multicolumn{2}{c|}{$0.563$} & \multicolumn{2}{c|}{$\underline{0.583}$} & \multicolumn{2}{c}{$\mathbf{0.884}$} \\
AR, moderate+ & \multicolumn{2}{c|}{$\underline{0.632}$} & \multicolumn{2}{c|}{$0.619$} & \multicolumn{2}{c}{$\mathbf{0.961}$} \\
MR, moderate+ & \multicolumn{2}{c|}{$\underline{0.763}$} & \multicolumn{2}{c|}{$0.540$} & \multicolumn{2}{c}{$\mathbf{0.925}$} \\
TR, moderate+ & \multicolumn{2}{c|}{$\underline{0.697}$} & \multicolumn{2}{c|}{$0.573$} & \multicolumn{2}{c}{$\mathbf{0.943}$} \\
MS, mild+ & \multicolumn{2}{c|}{$\underline{0.733}$} & \multicolumn{2}{c|}{$0.604$} & \multicolumn{2}{c}{$\mathbf{0.982}$} \\
MAC & \multicolumn{2}{c|}{$\underline{0.591}$} & \multicolumn{2}{c|}{$0.512$} & \multicolumn{2}{c}{$\mathbf{0.881}$} \\
Pericardial effusion, small+ & \multicolumn{2}{c|}{$\underline{0.549}$} & \multicolumn{2}{c|}{$0.506$} & \multicolumn{2}{c}{$\mathbf{0.870}$} \\
Pericardial effusion, moderate+ & \multicolumn{2}{c|}{$\underline{0.696}$} & \multicolumn{2}{c|}{$0.485$} & \multicolumn{2}{c}{$\mathbf{0.965}$} \\
LA dilation & \multicolumn{2}{c|}{$\underline{0.591}$} & \multicolumn{2}{c|}{$0.530$} & \multicolumn{2}{c}{$\mathbf{0.865}$} \\
LA dilation, moderate+ & \multicolumn{2}{c|}{$\underline{0.617}$} & \multicolumn{2}{c|}{$0.546$} & \multicolumn{2}{c}{$\mathbf{0.885}$} \\
RA dilation & \multicolumn{2}{c|}{$\underline{0.569}$} & \multicolumn{2}{c|}{$0.553$} & \multicolumn{2}{c}{$\mathbf{0.823}$} \\
RA dilation, moderate+ & \multicolumn{2}{c|}{$\underline{0.614}$} & \multicolumn{2}{c|}{$0.608$} & \multicolumn{2}{c}{$\mathbf{0.885}$} \\
RV dilation & \multicolumn{2}{c|}{$\underline{0.548}$} & \multicolumn{2}{c|}{$0.512$} & \multicolumn{2}{c}{$\mathbf{0.785}$} \\
RV dilation, moderate+ & \multicolumn{2}{c|}{$\underline{0.587}$} & \multicolumn{2}{c|}{$0.518$} & \multicolumn{2}{c}{$\mathbf{0.904}$} \\
RV dysfunction & \multicolumn{2}{c|}{$\underline{0.548}$} & \multicolumn{2}{c|}{$0.531$} & \multicolumn{2}{c}{$\mathbf{0.816}$} \\
LVH & \multicolumn{2}{c|}{$\underline{0.545}$} & \multicolumn{2}{c|}{$0.520$} & \multicolumn{2}{c}{$\mathbf{0.844}$} \\
LVH, moderate+ & \multicolumn{2}{c|}{$\underline{0.597}$} & \multicolumn{2}{c|}{$0.525$} & \multicolumn{2}{c}{$\mathbf{0.893}$} \\
Aortic root dilation & \multicolumn{2}{c|}{$0.494$} & \multicolumn{2}{c|}{$\underline{0.518}$} & \multicolumn{2}{c}{$\mathbf{0.842}$} \\
Pacemaker / ICD lead & \multicolumn{2}{c|}{$\underline{0.669}$} & \multicolumn{2}{c|}{$0.536$} & \multicolumn{2}{c}{$\mathbf{0.849}$} \\
EF $<$ 50\% & \multicolumn{2}{c|}{$\underline{0.799}$} & \multicolumn{2}{c|}{$0.747$} & \multicolumn{2}{c}{$\mathbf{0.966}$} \\
EF $<$ 40\% & \multicolumn{2}{c|}{$\underline{0.828}$} & \multicolumn{2}{c|}{$0.772$} & \multicolumn{2}{c}{$\mathbf{0.981}$} \\
\midrule
Mean AUROC & \multicolumn{2}{c|}{$\underline{0.641}$} & \multicolumn{2}{c|}{$0.556$} & \multicolumn{2}{c}{$\mathbf{0.905}$} \\
\midrule
\textbf{Regression} & \textbf{MAE$\downarrow$} & \textbf{$R^2\uparrow$} & \textbf{MAE$\downarrow$} & \textbf{$R^2\uparrow$} & \textbf{MAE$\downarrow$} & \textbf{$R^2\uparrow$} \\
\midrule
EF (\%) & $\underline{11.48}$ & $\underline{0.20}$ & $16.89$ & $-0.95$ & $\mathbf{5.99}$ & $\mathbf{0.80}$ \\
LVIDd (cm) & $\underline{0.65}$ & $\underline{-0.09}$ & $1.65$ & $-2.48$ & $\mathbf{0.46}$ & $\mathbf{0.65}$ \\
LVIDs (cm) & $\underline{1.07}$ & $\underline{-0.52}$ & $1.84$ & $-26.94$ & $\mathbf{0.45}$ & $\mathbf{0.74}$ \\
IVSd (cm) & $\underline{0.18}$ & $\underline{-0.24}$ & $3.78$ & $-507.02$ & $\mathbf{0.16}$ & $\mathbf{0.42}$ \\
LVPWd (cm) & $\underline{0.20}$ & $\underline{-2.67}$ & $2.26$ & $-374.17$ & $\mathbf{0.14}$ & $\mathbf{0.40}$ \\
LA diameter (cm) & $\underline{0.60}$ & $\underline{-0.64}$ & $1.25$ & $-2.03$ & $\mathbf{0.50}$ & $\mathbf{0.51}$ \\
Aortic sinus diameter (cm) & $\mathbf{0.31}$ & $\underline{-0.13}$ & $\underline{1.48}$ & $-269.61$ & $\mathbf{0.31}$ & $\mathbf{0.48}$ \\
LVOT diameter (cm) & $0.51$ & $\underline{-10.98}$ & $\underline{0.36}$ & $-15.12$ & $\mathbf{0.17}$ & $\mathbf{0.35}$ \\
AV peak velocity (cm/s) & $\underline{53.95}$ & $\underline{-0.20}$ & $164.44$ & $-4.92$ & $\mathbf{26.07}$ & $\mathbf{0.84}$ \\
TR peak gradient (mmHg) & $\underline{8.02}$ & $\underline{-3.53}$ & $25.15$ & $-4.34$ & $\mathbf{6.60}$ & $\mathbf{0.57}$ \\
TAPSE (cm) & $1.25$ & $-11.49$ & $\underline{0.86}$ & $\underline{-1.74}$ & $\mathbf{0.39}$ & $\mathbf{0.43}$ \\
\bottomrule
\end{tabular}
\end{table}

\clearpage
\subsection{Per-Finding Results of EchoRG}
\label{supp:per_finding}
\myparagraph{Binary findings.}
Table~\ref{tab:supp_binary} reports EchoRG on the 170 evaluable binary findings, grouped by report section.
The median AUROC is 0.847, 54 findings reach an AUROC of at least 0.9, and 13 stay below 0.7.
The hardest findings are borderline descriptors such as ``top normal'' chamber size and false chordae, together with LV wall motion abnormality, whose rule-based label over-counts the finding.

\begin{longtable}{llrrcc}
\caption{Per-finding results of EchoRG on the 170 evaluable binary findings of the in-house dataset (5-fold cross-validation, mean $\pm$ std over the test folds). $n_+$: positive studies. Base.: finding also covered by EchoPrime (E) or PanEcho (P); their results are in Table~\ref{tab:supp_canonical}.}\label{tab:supp_binary}\\
\toprule \textbf{Finding} & \textbf{Base.} & \textbf{$n_+$} & \textbf{Prev.} & \textbf{AUROC $\uparrow$} & \textbf{AP $\uparrow$} \\ \midrule \endfirsthead
\toprule \textbf{Finding} & \textbf{Base.} & \textbf{$n_+$} & \textbf{Prev.} & \textbf{AUROC $\uparrow$} & \textbf{AP $\uparrow$} \\ \midrule \endhead
\bottomrule \endfoot
\multicolumn{6}{l}{\textit{Left Atrium}} \\
LA mildly dilated & E,P & 2513 & 0.245 & $0.665 \pm 0.024$ & $0.352 \pm 0.022$ \\
LA moderately dilated & E,P & 1748 & 0.171 & $0.782 \pm 0.009$ & $0.343 \pm 0.026$ \\
LA normal size &  & 3174 & 0.310 & $0.857 \pm 0.006$ & $0.744 \pm 0.025$ \\
LA severely dilated & E,P & 1180 & 0.115 & $0.901 \pm 0.004$ & $0.550 \pm 0.053$ \\
LA top normal size &  & 125 & 0.012 & $0.672 \pm 0.064$ & $0.029 \pm 0.010$ \\
LA transplant atria &  & 1080 & 0.105 & $0.985 \pm 0.005$ & $0.872 \pm 0.034$ \\
\multicolumn{6}{l}{\textit{Left Ventricle}} \\
Any LV aneurysm &  & 158 & 0.016 & $0.886 \pm 0.035$ & $0.135 \pm 0.040$ \\
LV WMA & P & 7114 & 0.700 & $0.605 \pm 0.012$ & $0.774 \pm 0.012$ \\
LV diastolic impaired relaxation & P & 2506 & 0.247 & $0.823 \pm 0.005$ & $0.606 \pm 0.019$ \\
LV diastolic inflow merging &  & 737 & 0.073 & $0.786 \pm 0.017$ & $0.207 \pm 0.020$ \\
LV diastolic normal &  & 2136 & 0.211 & $0.892 \pm 0.014$ & $0.710 \pm 0.033$ \\
LV diastolic pseudonormal & P & 1013 & 0.100 & $0.793 \pm 0.016$ & $0.319 \pm 0.065$ \\
LV diastolic restrictive & P & 386 & 0.038 & $0.913 \pm 0.007$ & $0.334 \pm 0.021$ \\
LV false chordae &  & 555 & 0.055 & $0.638 \pm 0.028$ & $0.092 \pm 0.016$ \\
LV function hyperdynamic &  & 857 & 0.084 & $0.898 \pm 0.009$ & $0.451 \pm 0.054$ \\
LV function mildly reduced & P & 469 & 0.046 & $0.853 \pm 0.009$ & $0.197 \pm 0.025$ \\
LV function moderately reduced & P & 574 & 0.056 & $0.913 \pm 0.008$ & $0.345 \pm 0.008$ \\
LV function normal &  & 6495 & 0.639 & $0.883 \pm 0.006$ & $0.915 \pm 0.011$ \\
LV function severely reduced & P & 1530 & 0.151 & $0.983 \pm 0.002$ & $0.919 \pm 0.016$ \\
LV global HK &  & 881 & 0.087 & $0.926 \pm 0.007$ & $0.496 \pm 0.044$ \\
LV mildly dilated & P & 738 & 0.073 & $0.856 \pm 0.006$ & $0.265 \pm 0.031$ \\
LV moderately dilated & P & 444 & 0.044 & $0.910 \pm 0.006$ & $0.240 \pm 0.042$ \\
LV normal size &  & 8024 & 0.790 & $0.866 \pm 0.011$ & $0.948 \pm 0.008$ \\
LV segmental WMA &  & 6311 & 0.621 & $0.699 \pm 0.011$ & $0.767 \pm 0.016$ \\
LV severely dilated & P & 515 & 0.051 & $0.973 \pm 0.005$ & $0.699 \pm 0.080$ \\
LV thickness mildly increased & P & 2000 & 0.197 & $0.771 \pm 0.011$ & $0.415 \pm 0.029$ \\
LV thickness moderately increased & P & 450 & 0.044 & $0.846 \pm 0.038$ & $0.210 \pm 0.084$ \\
LV thickness normal &  & 3951 & 0.389 & $0.748 \pm 0.013$ & $0.660 \pm 0.030$ \\
LV thickness severely increased & P & 71 & 0.007 & $0.918 \pm 0.022$ & $0.185 \pm 0.092$ \\
LV thrombus &  & 471 & 0.046 & $0.904 \pm 0.016$ & $0.387 \pm 0.056$ \\
LV top normal size &  & 343 & 0.034 & $0.729 \pm 0.034$ & $0.077 \pm 0.018$ \\
LV trabeculation &  & 339 & 0.033 & $0.784 \pm 0.011$ & $0.136 \pm 0.012$ \\
LV underfilled &  & 352 & 0.035 & $0.881 \pm 0.018$ & $0.244 \pm 0.037$ \\
LV upper septal thickening &  & 654 & 0.064 & $0.799 \pm 0.023$ & $0.203 \pm 0.018$ \\
\multicolumn{6}{l}{\textit{Aortic Valve}} \\
AR & E,P & 1679 & 0.164 & $0.930 \pm 0.009$ & $0.768 \pm 0.032$ \\
AR anterior &  & 130 & 0.013 & $0.942 \pm 0.015$ & $0.240 \pm 0.097$ \\
AR central &  & 168 & 0.016 & $0.849 \pm 0.028$ & $0.089 \pm 0.033$ \\
AR eccentric &  & 315 & 0.031 & $0.913 \pm 0.020$ & $0.304 \pm 0.055$ \\
AR posterior &  & 174 & 0.017 & $0.903 \pm 0.035$ & $0.187 \pm 0.055$ \\
AS & E,P & 784 & 0.077 & $0.980 \pm 0.009$ & $0.861 \pm 0.046$ \\
AV TAVR & E & 503 & 0.049 & $0.991 \pm 0.005$ & $0.848 \pm 0.049$ \\
AV bicuspid & E,P & 164 & 0.016 & $0.916 \pm 0.040$ & $0.311 \pm 0.121$ \\
AV bioprosthetic &  & 1134 & 0.111 & $0.994 \pm 0.002$ & $0.946 \pm 0.005$ \\
AV calcified &  & 5209 & 0.509 & $0.837 \pm 0.007$ & $0.837 \pm 0.011$ \\
AV mechanical &  & 108 & 0.011 & $0.986 \pm 0.006$ & $0.476 \pm 0.210$ \\
AV mildly calcified &  & 1103 & 0.108 & $0.876 \pm 0.006$ & $0.468 \pm 0.024$ \\
AV mildly thickened &  & 2051 & 0.201 & $0.810 \pm 0.012$ & $0.496 \pm 0.016$ \\
AV moderately calcified &  & 496 & 0.048 & $0.965 \pm 0.006$ & $0.539 \pm 0.059$ \\
AV moderately thickened &  & 296 & 0.029 & $0.946 \pm 0.010$ & $0.325 \pm 0.065$ \\
AV prosthetic &  & 1299 & 0.127 & $0.997 \pm 0.002$ & $0.986 \pm 0.010$ \\
AV raphe &  & 89 & 0.009 & $0.929 \pm 0.037$ & $0.206 \pm 0.098$ \\
AV reduced excursion &  & 107 & 0.010 & $0.936 \pm 0.018$ & $0.110 \pm 0.035$ \\
AV severely calcified &  & 205 & 0.020 & $0.985 \pm 0.007$ & $0.529 \pm 0.114$ \\
AV thickened &  & 4661 & 0.456 & $0.786 \pm 0.011$ & $0.723 \pm 0.016$ \\
AV trileaflet &  & 6624 & 0.649 & $0.856 \pm 0.014$ & $0.895 \pm 0.016$ \\
AV well seated &  & 320 & 0.031 & $0.954 \pm 0.006$ & $0.297 \pm 0.073$ \\
mild AR & E,P & 1524 & 0.149 & $0.909 \pm 0.008$ & $0.600 \pm 0.025$ \\
mild AS & E,P & 256 & 0.025 & $0.939 \pm 0.019$ & $0.309 \pm 0.071$ \\
mild to moderate AR & E,P & 225 & 0.022 & $0.924 \pm 0.011$ & $0.180 \pm 0.025$ \\
moderate AR & E,P & 425 & 0.042 & $0.952 \pm 0.004$ & $0.514 \pm 0.055$ \\
moderate AS & E,P & 249 & 0.024 & $0.965 \pm 0.012$ & $0.366 \pm 0.068$ \\
no AR &  & 5286 & 0.518 & $0.795 \pm 0.011$ & $0.765 \pm 0.006$ \\
no AS &  & 4981 & 0.487 & $0.826 \pm 0.017$ & $0.788 \pm 0.020$ \\
severe AS & E,P & 314 & 0.031 & $0.987 \pm 0.004$ & $0.667 \pm 0.070$ \\
\multicolumn{6}{l}{\textit{Mitral Valve}} \\
MAC & E & 2359 & 0.230 & $0.871 \pm 0.015$ & $0.721 \pm 0.041$ \\
MR &  & 8420 & 0.825 & $0.810 \pm 0.012$ & $0.951 \pm 0.004$ \\
MR central &  & 238 & 0.023 & $0.781 \pm 0.022$ & $0.081 \pm 0.016$ \\
MR eccentric &  & 609 & 0.059 & $0.855 \pm 0.033$ & $0.325 \pm 0.061$ \\
MR lateral &  & 77 & 0.008 & $0.877 \pm 0.020$ & $0.052 \pm 0.007$ \\
MR posterior &  & 384 & 0.038 & $0.830 \pm 0.046$ & $0.179 \pm 0.056$ \\
MS & E,P & 214 & 0.021 & $0.976 \pm 0.009$ & $0.499 \pm 0.095$ \\
MV annuloplasty &  & 165 & 0.016 & $0.974 \pm 0.011$ & $0.485 \pm 0.163$ \\
MV anterior elongation &  & 159 & 0.016 & $0.739 \pm 0.083$ & $0.081 \pm 0.038$ \\
MV calcified &  & 2784 & 0.272 & $0.874 \pm 0.013$ & $0.773 \pm 0.026$ \\
MV flattening &  & 358 & 0.035 & $0.765 \pm 0.039$ & $0.117 \pm 0.042$ \\
MV leaflet perforation &  & 933 & 0.091 & $0.764 \pm 0.041$ & $0.266 \pm 0.036$ \\
MV mildly calcified &  & 2116 & 0.208 & $0.812 \pm 0.015$ & $0.502 \pm 0.039$ \\
MV mildly thickened &  & 4751 & 0.464 & $0.710 \pm 0.011$ & $0.650 \pm 0.017$ \\
MV moderately calcified &  & 794 & 0.078 & $0.945 \pm 0.014$ & $0.622 \pm 0.055$ \\
MV moderately thickened &  & 297 & 0.029 & $0.875 \pm 0.023$ & $0.196 \pm 0.065$ \\
MV prolapse &  & 195 & 0.019 & $0.839 \pm 0.043$ & $0.224 \pm 0.133$ \\
MV prosthetic &  & 267 & 0.026 & $0.986 \pm 0.011$ & $0.790 \pm 0.061$ \\
MV reduced mobility &  & 166 & 0.016 & $0.867 \pm 0.036$ & $0.120 \pm 0.077$ \\
MV reduced mobility posterior &  & 82 & 0.008 & $0.865 \pm 0.046$ & $0.108 \pm 0.091$ \\
MV redundant chordae &  & 112 & 0.011 & $0.648 \pm 0.106$ & $0.029 \pm 0.012$ \\
MV severely calcified &  & 126 & 0.012 & $0.966 \pm 0.016$ & $0.317 \pm 0.108$ \\
MV subvalvular cacification &  & 378 & 0.037 & $0.880 \pm 0.025$ & $0.223 \pm 0.021$ \\
MV subvalvular thickening &  & 125 & 0.012 & $0.864 \pm 0.022$ & $0.089 \pm 0.043$ \\
MV thickened &  & 6814 & 0.666 & $0.727 \pm 0.016$ & $0.828 \pm 0.014$ \\
mild MR & E,P & 3224 & 0.315 & $0.790 \pm 0.013$ & $0.574 \pm 0.025$ \\
mild MS & E,P & 155 & 0.015 & $0.974 \pm 0.006$ & $0.365 \pm 0.047$ \\
mild to moderate MR & E,P & 585 & 0.057 & $0.845 \pm 0.009$ & $0.198 \pm 0.020$ \\
moderate MR & E,P & 1239 & 0.121 & $0.913 \pm 0.010$ & $0.587 \pm 0.054$ \\
moderate to severe MR & E,P & 124 & 0.012 & $0.946 \pm 0.008$ & $0.165 \pm 0.010$ \\
no MR &  & 992 & 0.097 & $0.791 \pm 0.011$ & $0.253 \pm 0.015$ \\
no MS &  & 262 & 0.026 & $0.683 \pm 0.025$ & $0.059 \pm 0.011$ \\
severe MR & E,P & 262 & 0.026 & $0.964 \pm 0.006$ & $0.503 \pm 0.051$ \\
trace MR &  & 4689 & 0.459 & $0.739 \pm 0.013$ & $0.658 \pm 0.016$ \\
\multicolumn{6}{l}{\textit{Right Atrium}} \\
Prominent Eustachian valve &  & 196 & 0.019 & $0.663 \pm 0.036$ & $0.057 \pm 0.032$ \\
RA catheter &  & 1180 & 0.115 & $0.839 \pm 0.027$ & $0.439 \pm 0.060$ \\
RA mildly dilated & E,P & 2170 & 0.212 & $0.687 \pm 0.011$ & $0.329 \pm 0.018$ \\
RA moderately dilated & E,P & 989 & 0.096 & $0.833 \pm 0.006$ & $0.311 \pm 0.021$ \\
RA normal size &  & 5997 & 0.585 & $0.821 \pm 0.006$ & $0.857 \pm 0.007$ \\
RA pacemaker ICD lead & E & 1165 & 0.114 & $0.849 \pm 0.030$ & $0.449 \pm 0.055$ \\
RA severely dilated & E,P & 445 & 0.043 & $0.927 \pm 0.009$ & $0.400 \pm 0.044$ \\
RA top normal size &  & 91 & 0.009 & $0.610 \pm 0.092$ & $0.019 \pm 0.009$ \\
RA transplant atria &  & 437 & 0.043 & $0.954 \pm 0.005$ & $0.393 \pm 0.037$ \\
\multicolumn{6}{l}{\textit{Right Ventricle}} \\
RV apex forming &  & 146 & 0.014 & $0.802 \pm 0.062$ & $0.153 \pm 0.126$ \\
RV catheter &  & 1314 & 0.128 & $0.875 \pm 0.013$ & $0.484 \pm 0.057$ \\
RV function mildly reduced & E,P & 509 & 0.050 & $0.773 \pm 0.021$ & $0.143 \pm 0.020$ \\
RV function moderately reduced & E,P & 144 & 0.014 & $0.876 \pm 0.050$ & $0.138 \pm 0.082$ \\
RV function normal &  & 4914 & 0.479 & $0.789 \pm 0.016$ & $0.767 \pm 0.016$ \\
RV mildly dilated & E,P & 2272 & 0.221 & $0.706 \pm 0.027$ & $0.364 \pm 0.046$ \\
RV moderately dilated & E,P & 824 & 0.080 & $0.846 \pm 0.017$ & $0.330 \pm 0.057$ \\
RV normal size &  & 6825 & 0.665 & $0.794 \pm 0.006$ & $0.872 \pm 0.014$ \\
RV pacemaker ICD lead & E & 1493 & 0.145 & $0.880 \pm 0.014$ & $0.544 \pm 0.053$ \\
RV severely dilated & E,P & 175 & 0.017 & $0.915 \pm 0.042$ & $0.313 \pm 0.198$ \\
RV thickness mildly increased &  & 221 & 0.021 & $0.782 \pm 0.024$ & $0.106 \pm 0.048$ \\
RV top normal size &  & 338 & 0.033 & $0.633 \pm 0.025$ & $0.058 \pm 0.013$ \\
\multicolumn{6}{l}{\textit{Pulmonic Valve}} \\
PR &  & 5713 & 0.561 & $0.789 \pm 0.014$ & $0.827 \pm 0.019$ \\
PV calcified &  & 114 & 0.011 & $0.819 \pm 0.051$ & $0.094 \pm 0.034$ \\
PV mid systolic notching &  & 153 & 0.015 & $0.849 \pm 0.041$ & $0.126 \pm 0.046$ \\
PV thickened &  & 110 & 0.011 & $0.822 \pm 0.051$ & $0.093 \pm 0.036$ \\
mild PR &  & 1224 & 0.120 & $0.836 \pm 0.017$ & $0.457 \pm 0.056$ \\
moderate PR &  & 119 & 0.012 & $0.898 \pm 0.040$ & $0.157 \pm 0.073$ \\
no PR &  & 617 & 0.061 & $0.715 \pm 0.028$ & $0.129 \pm 0.015$ \\
physiologic PR &  & 4437 & 0.435 & $0.698 \pm 0.007$ & $0.607 \pm 0.023$ \\
\multicolumn{6}{l}{\textit{Tricuspid Valve}} \\
TR &  & 5028 & 0.491 & $0.845 \pm 0.004$ & $0.857 \pm 0.005$ \\
TR eccentric &  & 121 & 0.012 & $0.826 \pm 0.039$ & $0.074 \pm 0.027$ \\
TV flattening &  & 72 & 0.007 & $0.802 \pm 0.065$ & $0.043 \pm 0.026$ \\
mild TR & E,P & 3645 & 0.356 & $0.780 \pm 0.015$ & $0.596 \pm 0.023$ \\
mild to moderate TR & E,P & 625 & 0.061 & $0.832 \pm 0.026$ & $0.183 \pm 0.036$ \\
moderate TR & E,P & 1432 & 0.140 & $0.909 \pm 0.008$ & $0.589 \pm 0.027$ \\
moderate to severe TR & E,P & 149 & 0.015 & $0.928 \pm 0.013$ & $0.152 \pm 0.025$ \\
no TR &  & 248 & 0.024 & $0.856 \pm 0.017$ & $0.116 \pm 0.035$ \\
severe TR & E,P & 312 & 0.030 & $0.947 \pm 0.011$ & $0.364 \pm 0.046$ \\
trace TR &  & 544 & 0.053 & $0.742 \pm 0.021$ & $0.162 \pm 0.019$ \\
\multicolumn{6}{l}{\textit{Pericardium}} \\
Pericardial effusion &  & 1742 & 0.170 & $0.803 \pm 0.015$ & $0.550 \pm 0.035$ \\
Pericardial effusion large & E,P & 98 & 0.010 & $0.931 \pm 0.025$ & $0.330 \pm 0.150$ \\
Pericardial effusion medium & E,P & 98 & 0.010 & $0.930 \pm 0.028$ & $0.345 \pm 0.163$ \\
Pericardial effusion small & E,P & 517 & 0.051 & $0.818 \pm 0.024$ & $0.207 \pm 0.025$ \\
Pericardial effusion trace &  & 1038 & 0.102 & $0.728 \pm 0.018$ & $0.225 \pm 0.029$ \\
increased IP pressure &  & 586 & 0.057 & $0.830 \pm 0.025$ & $0.297 \pm 0.035$ \\
pericardial thickening &  & 402 & 0.039 & $0.823 \pm 0.017$ & $0.207 \pm 0.032$ \\
tamponade &  & 111 & 0.011 & $0.878 \pm 0.037$ & $0.195 \pm 0.099$ \\
tamponade or impending &  & 112 & 0.011 & $0.883 \pm 0.031$ & $0.218 \pm 0.100$ \\
\multicolumn{6}{l}{\textit{Aorta}} \\
abd normal size &  & 2980 & 0.292 & $0.799 \pm 0.006$ & $0.576 \pm 0.021$ \\
abdominal atherosclerotic &  & 870 & 0.085 & $0.854 \pm 0.011$ & $0.398 \pm 0.033$ \\
arch atherosclerotic &  & 380 & 0.037 & $0.817 \pm 0.028$ & $0.191 \pm 0.081$ \\
arch normal size &  & 3381 & 0.331 & $0.790 \pm 0.007$ & $0.600 \pm 0.018$ \\
ascending graft material &  & 148 & 0.014 & $0.930 \pm 0.017$ & $0.296 \pm 0.042$ \\
ascending mildly dilated &  & 197 & 0.019 & $0.763 \pm 0.015$ & $0.051 \pm 0.010$ \\
ascending normal size &  & 3672 & 0.359 & $0.757 \pm 0.022$ & $0.634 \pm 0.032$ \\
descending atherosclerotic &  & 70 & 0.007 & $0.696 \pm 0.074$ & $0.016 \pm 0.006$ \\
descending normal size &  & 1054 & 0.103 & $0.727 \pm 0.032$ & $0.247 \pm 0.039$ \\
root atherosclerotic &  & 556 & 0.054 & $0.826 \pm 0.013$ & $0.213 \pm 0.037$ \\
root effacement STJ &  & 163 & 0.016 & $0.775 \pm 0.016$ & $0.097 \pm 0.026$ \\
root graft material &  & 73 & 0.007 & $0.935 \pm 0.040$ & $0.229 \pm 0.124$ \\
root mildly dilated & E & 354 & 0.035 & $0.819 \pm 0.022$ & $0.127 \pm 0.016$ \\
root normal size &  & 7127 & 0.698 & $0.809 \pm 0.010$ & $0.898 \pm 0.007$ \\
root post procedural changes &  & 302 & 0.030 & $0.963 \pm 0.004$ & $0.395 \pm 0.028$ \\
root post surgical changes &  & 281 & 0.028 & $0.941 \pm 0.005$ & $0.257 \pm 0.035$ \\
\multicolumn{6}{l}{\textit{Interatrial Septum}} \\
ASD &  & 706 & 0.069 & $0.737 \pm 0.027$ & $0.193 \pm 0.036$ \\
lipomatous hypertrophy &  & 426 & 0.042 & $0.729 \pm 0.031$ & $0.103 \pm 0.024$ \\
\multicolumn{6}{l}{\textit{IVC / SVC / Misc.}} \\
pleural effusion &  & 209 & 0.020 & $0.816 \pm 0.026$ & $0.117 \pm 0.026$ \\
pleural effusion left &  & 167 & 0.016 & $0.814 \pm 0.020$ & $0.089 \pm 0.029$ \\
pleural effusion right &  & 167 & 0.016 & $0.818 \pm 0.020$ & $0.103 \pm 0.039$ \\
\multicolumn{6}{l}{\textit{Global}} \\
LVAD &  & 424 & 0.041 & $0.990 \pm 0.002$ & $0.826 \pm 0.062$ \\
leaflet perforation &  & 1147 & 0.111 & $0.758 \pm 0.032$ & $0.289 \pm 0.026$ \\
vegetation &  & 72 & 0.007 & $0.747 \pm 0.060$ & $0.038 \pm 0.035$ \\
\end{longtable}

\myparagraph{Continuous findings.}
Table~\ref{tab:supp_continuous} reports EchoRG on the 59 evaluable continuous findings.
The median Pearson correlation is 0.693, and 10 measurements reach $r \geq 0.8$.

\begin{longtable}{llrccc}
\caption{Per-finding results of EchoRG on the 59 evaluable continuous findings of the in-house dataset (5-fold mean $\pm$ std). $n$: studies with the measurement. MAE in the unit of the finding.}\label{tab:supp_continuous}\\
\toprule \textbf{Finding (unit)} & \textbf{Base.} & \textbf{$n$} & \textbf{MAE $\downarrow$} & \textbf{$R^2$ $\uparrow$} & \textbf{$r$ $\uparrow$} \\ \midrule \endfirsthead
\toprule \textbf{Finding (unit)} & \textbf{Base.} & \textbf{$n$} & \textbf{MAE $\downarrow$} & \textbf{$R^2$ $\uparrow$} & \textbf{$r$ $\uparrow$} \\ \midrule \endhead
\bottomrule \endfoot
\multicolumn{6}{l}{\textit{Left Atrium}} \\
LA Systolic Diameter LX (cm) &  & 4374 & $0.46 \pm 0.03$ & $0.536 \pm 0.020$ & $0.748 \pm 0.014$ \\
LA Volume Index (mL/m$^2$) &  & 4958 & $7.85 \pm 0.37$ & $0.551 \pm 0.022$ & $0.758 \pm 0.014$ \\
\multicolumn{6}{l}{\textit{Left Ventricle}} \\
Estimated LV Ejection Fra (\%) &  & 7800 & $5.49 \pm 0.10$ & $0.820 \pm 0.015$ & $0.909 \pm 0.005$ \\
IVS Diastolic Thickness (cm) & P & 9168 & $0.16 \pm 0.01$ & $0.365 \pm 0.065$ & $0.615 \pm 0.049$ \\
LVA Lateral Velocity (cm/s) &  & 3304 & $1.97 \pm 0.12$ & $0.437 \pm 0.049$ & $0.675 \pm 0.030$ \\
LVA Septal Velocity (cm/s) &  & 3363 & $1.53 \pm 0.04$ & $0.481 \pm 0.026$ & $0.705 \pm 0.021$ \\
LV Diastolic Diameter PLA (cm) & P & 9141 & $0.45 \pm 0.02$ & $0.658 \pm 0.024$ & $0.828 \pm 0.009$ \\
LVE Lateral Velocity (cm/s) &  & 6095 & $2.05 \pm 0.05$ & $0.470 \pm 0.032$ & $0.693 \pm 0.021$ \\
LVE Septal Velocity (cm/s) &  & 6094 & $1.34 \pm 0.05$ & $0.510 \pm 0.031$ & $0.720 \pm 0.021$ \\
LV Ejection Fraction (\%) & E,P & 2798 & $5.75 \pm 0.11$ & $0.791 \pm 0.035$ & $0.897 \pm 0.014$ \\
LV Ejection Fraction MOD (\%) &  & 833 & $7.09 \pm 0.52$ & $0.660 \pm 0.038$ & $0.828 \pm 0.014$ \\
LVOT Cardiac Output (mL/min) &  & 1551 & $1313.79 \pm 42.34$ & $0.211 \pm 0.083$ & $0.506 \pm 0.055$ \\
LVOT Diameter (cm) & P & 3592 & $0.16 \pm 0.00$ & $0.291 \pm 0.040$ & $0.562 \pm 0.032$ \\
LVOT Mean Gradient (mmHg) &  & 5017 & $0.77 \pm 0.06$ & $0.353 \pm 0.103$ & $0.607 \pm 0.073$ \\
LVOT Mean Velocity (cm/s) &  & 5035 & $10.06 \pm 0.22$ & $0.473 \pm 0.042$ & $0.697 \pm 0.025$ \\
LVOT Peak Gradient (mmHg) &  & 5218 & $1.45 \pm 0.12$ & $0.324 \pm 0.104$ & $0.588 \pm 0.105$ \\
LVOT Peak Velocity (cm/s) &  & 5223 & $14.69 \pm 0.49$ & $0.481 \pm 0.021$ & $0.701 \pm 0.013$ \\
LVOT Stroke Volume (mL) &  & 2490 & $15.78 \pm 1.01$ & $0.368 \pm 0.046$ & $0.630 \pm 0.036$ \\
LVOT Velocity Time Integr (cm) &  & 6065 & $3.21 \pm 0.14$ & $0.564 \pm 0.033$ & $0.755 \pm 0.018$ \\
LVPW Diastolic Thickness (cm) & P & 9112 & $0.15 \pm 0.00$ & $0.262 \pm 0.041$ & $0.539 \pm 0.044$ \\
LV Relative Wall Thicknes (-) &  & 8849 & $0.09 \pm 0.00$ & $0.402 \pm 0.025$ & $0.653 \pm 0.024$ \\
LV Systolic Diameter PLAX (cm) & P & 8926 & $0.44 \pm 0.02$ & $0.757 \pm 0.015$ & $0.879 \pm 0.005$ \\
Mitral E To LVE Lateral (-) &  & 5565 & $2.85 \pm 0.08$ & $0.501 \pm 0.025$ & $0.725 \pm 0.013$ \\
Mitral E To LVE Septal (-) &  & 5579 & $3.49 \pm 0.06$ & $0.553 \pm 0.030$ & $0.752 \pm 0.019$ \\
\multicolumn{6}{l}{\textit{Aortic Valve}} \\
AI Deceleration Slope (cm/s$^2$) &  & 231 & $74.98 \pm 9.49$ & $-0.081 \pm 0.172$ & $0.280 \pm 0.097$ \\
AI Peak Gradient (mmHg) &  & 561 & $17.88 \pm 1.52$ & $0.044 \pm 0.074$ & $0.414 \pm 0.055$ \\
AI Peak Velocity (cm/s) &  & 568 & $60.96 \pm 3.76$ & $0.060 \pm 0.066$ & $0.416 \pm 0.040$ \\
AI Pressure Half Time (ms) &  & 533 & $176.58 \pm 11.32$ & $-0.027 \pm 0.206$ & $0.351 \pm 0.111$ \\
AV Area Cont Eq Pk (cm$^2$) &  & 3002 & $0.49 \pm 0.02$ & $0.551 \pm 0.031$ & $0.749 \pm 0.020$ \\
AV Area Cont Eq Vti (cm$^2$) &  & 3485 & $0.52 \pm 0.03$ & $0.532 \pm 0.021$ & $0.742 \pm 0.014$ \\
AV Mean Gradient (mmHg) &  & 5230 & $3.17 \pm 0.25$ & $0.777 \pm 0.029$ & $0.891 \pm 0.013$ \\
AV Mean Velocity (cm/s) &  & 4444 & $19.42 \pm 1.05$ & $0.798 \pm 0.018$ & $0.898 \pm 0.008$ \\
AV Peak Gradient (mmHg) &  & 5158 & $5.03 \pm 0.46$ & $0.785 \pm 0.034$ & $0.895 \pm 0.013$ \\
AV Peak Velocity (cm/s) & P & 3783 & $27.32 \pm 1.74$ & $0.825 \pm 0.022$ & $0.912 \pm 0.010$ \\
AV Velocity Time Integral (cm) &  & 5222 & $6.81 \pm 0.43$ & $0.814 \pm 0.017$ & $0.907 \pm 0.009$ \\
\multicolumn{6}{l}{\textit{Mitral Valve}} \\
MR Peak Gradient (mmHg) &  & 1450 & $22.92 \pm 2.45$ & $0.336 \pm 0.101$ & $0.639 \pm 0.039$ \\
MR Peak Velocity (cm/s) &  & 1438 & $64.48 \pm 5.98$ & $0.344 \pm 0.080$ & $0.646 \pm 0.025$ \\
MV Deceleration Time (ms) &  & 5095 & $47.07 \pm 1.30$ & $0.303 \pm 0.024$ & $0.563 \pm 0.020$ \\
Mitral A Point Velocity (cm/s) &  & 7200 & $13.91 \pm 0.67$ & $0.616 \pm 0.031$ & $0.791 \pm 0.016$ \\
Mitral E Point Velocity (cm/s) &  & 7226 & $14.70 \pm 0.36$ & $0.581 \pm 0.022$ & $0.773 \pm 0.013$ \\
Mitral E To A Ratio (-) &  & 7159 & $0.44 \pm 0.02$ & $0.357 \pm 0.181$ & $0.591 \pm 0.167$ \\
\multicolumn{6}{l}{\textit{Right Ventricle}} \\
TAPSE consolidated (cm) & P & 520 & $0.35 \pm 0.04$ & $0.417 \pm 0.131$ & $0.683 \pm 0.065$ \\
\multicolumn{6}{l}{\textit{Pulmonic Valve}} \\
PV Mean Gradient (mmHg) &  & 2803 & $0.92 \pm 0.06$ & $0.349 \pm 0.168$ & $0.649 \pm 0.100$ \\
PV Peak Gradient (mmHg) &  & 3510 & $1.81 \pm 0.20$ & $0.311 \pm 0.170$ & $0.660 \pm 0.085$ \\
PV Peak Velocity (cm/s) &  & 3328 & $16.24 \pm 1.04$ & $0.494 \pm 0.061$ & $0.727 \pm 0.037$ \\
PV Velocity Time Integral (cm) &  & 1537 & $3.80 \pm 0.37$ & $0.442 \pm 0.026$ & $0.698 \pm 0.041$ \\
RVOT Peak Gradient (mmHg) &  & 3660 & $0.58 \pm 0.03$ & $0.480 \pm 0.063$ & $0.709 \pm 0.029$ \\
RVOT Peak Velocity (cm/s) &  & 4174 & $10.00 \pm 0.41$ & $0.507 \pm 0.040$ & $0.725 \pm 0.018$ \\
RVOT Velocity Time Integr (cm) &  & 1353 & $2.65 \pm 0.17$ & $0.443 \pm 0.083$ & $0.694 \pm 0.039$ \\
\multicolumn{6}{l}{\textit{Tricuspid Valve}} \\
PASP consolidated (mmHg) & E,P & 6171 & $7.79 \pm 0.28$ & $0.442 \pm 0.082$ & $0.686 \pm 0.047$ \\
TR Peak Gradient (mmHg) & P & 6846 & $6.80 \pm 0.25$ & $0.433 \pm 0.085$ & $0.672 \pm 0.057$ \\
TR Peak Velocity (cm/s) &  & 6841 & $31.35 \pm 0.98$ & $0.451 \pm 0.077$ & $0.684 \pm 0.050$ \\
TV Peak Gradient (mmHg) &  & 3346 & $7.83 \pm 0.64$ & $0.345 \pm 0.112$ & $0.637 \pm 0.060$ \\
TV Peak Velocity (cm/s) &  & 594 & $54.60 \pm 3.90$ & $0.131 \pm 0.213$ & $0.547 \pm 0.095$ \\
\multicolumn{6}{l}{\textit{Aorta}} \\
Aorta At Sinuses Diameter (cm) &  & 308 & $0.28 \pm 0.02$ & $0.500 \pm 0.092$ & $0.725 \pm 0.053$ \\
Aortic Root Diameter (cm) & P & 7820 & $0.31 \pm 0.00$ & $0.445 \pm 0.022$ & $0.676 \pm 0.012$ \\
Ascending Aorta Diameter (cm) &  & 2755 & $0.31 \pm 0.01$ & $0.407 \pm 0.028$ & $0.648 \pm 0.017$ \\
\multicolumn{6}{l}{\textit{IVC / SVC / Misc.}} \\
RAP from text (mmHg) &  & 8470 & $2.40 \pm 0.11$ & $0.348 \pm 0.041$ & $0.605 \pm 0.027$ \\
Right Atrial Pressure (mmHg) &  & 978 & $3.23 \pm 0.15$ & $0.127 \pm 0.056$ & $0.482 \pm 0.030$ \\
\end{longtable}

\subsection{Label Extraction Reliability}
\label{supp:labels}
The rule-based labels count a finding that a report does not state as absent.
For most findings this matches clinical practice, since reports omit normal results, but not for all. For example, the LV wall thickness is unstated in 38.2\% of the in-house reports, so the rule-based prevalence of LV hypertrophy is 24.2\%, compared with 47.5\% in MIMIC-IV-Echo (Table~\ref{tab:supp_labels}).
We therefore also extracted the labels with an LLM, Qwen3.8-27B, which answers a checklist of the findings of each report section.
The LLM labels raise the prevalence of such findings and lower that of findings the rules over-count, most visibly segmental LV wall motion abnormality.
A model trained on them transfers better to MIMIC-IV-Echo on exactly these findings, by 0.031 AUROC for LV hypertrophy and 0.037 for RV dysfunction, while its mean AUROC over the 21 findings shared with PanEcho changes by only 0.002.
The in-house results cannot decide between the two label sets, since each model is best on the labels it was trained on.
For comparability with prior work, the main paper keeps the rule-based labels.

\IfFileExists{tables/supp_labels.tex}{\begin{table*}[t]
\centering\small
\caption{Rule-based \vs LLM-extracted training labels. The paper uses the rule-based labels throughout, and the LLM labels come from Qwen3.8-27B answering a checklist of findings for each report. (a) Prevalence in \% of each finding under the two label sets on the 10,351 in-house studies. Unstated is the share of reports that give no grade for the structure, which the rules count as absent, and MIMIC-IV-Echo gives the prevalence in its structured reports as a reference. The upper findings have a MIMIC-IV-Echo label, and the lower ones are the in-house findings on which the two label sets differ most. (b) MIMIC-IV-Echo AUROC of EchoRG trained on each label set, on the 21 findings shared with PanEcho, where $\Delta$AUROC is LLM minus rule-based labels. (c) In-house mean AUROC of each model scored against each label set. The better label set is in \textbf{bold}.}
\label{tab:supp_labels}
\begin{tabular*}{0.8\textwidth}{@{\extracolsep{\fill}}lcccc}
\toprule
\multicolumn{5}{l}{\textit{(a) Label prevalence (\%)}} \\
\textbf{Finding} & \textbf{Rule-based} & \textbf{Unstated} & \textbf{LLM} & \textbf{MIMIC-IV-Echo} \\
\midrule
LV hypertrophy & 24.2 & 38.2 & 34.4 & 47.5 \\
LV hypertrophy moderate+ & 5.0 & 38.2 & 7.9 & 5.0 \\
RV dysfunction & 6.6 & 47.6 & 26.5 & 15.8 \\
RV dilated & 29.7 & 5.0 & 30.0 & 19.9 \\
Ascending aorta dilated & 2.2 & -- & 5.5 & 17.5 \\
\midrule
LV wall motion abnormality & 68.7 & -- & 21.4 & -- \\
LV segmental wall motion abnormality & 61.0 & -- & 15.2 & -- \\
Descending aorta not well seen & 3.3 & -- & 45.5 & -- \\
Tricuspid regurgitation & 48.6 & -- & 87.6 & -- \\
Trace tricuspid regurgitation & 5.3 & -- & 43.5 & -- \\
Abdominal aorta not well seen & 4.7 & -- & 38.0 & -- \\
Aortic arch not well seen & 11.7 & -- & 43.6 & -- \\
Aortic valve calcified & 50.3 & -- & 20.8 & -- \\
\bottomrule
\end{tabular*}

\vspace{6pt}
\begin{tabular*}{0.8\textwidth}{@{\extracolsep{\fill}}lrccc}
\toprule
\multicolumn{5}{l}{\textit{(b) MIMIC-IV-Echo AUROC}} \\
\textbf{Finding} & \textbf{N+} & \textbf{Rule-based} & \textbf{LLM} & \textbf{$\Delta$AUROC} \\
\midrule
AS moderate+ & 400 & 0.973 & \textbf{0.974} & $+0.001$ \\
AS mild+ & 706 & 0.967 & \textbf{0.968} & $+0.001$ \\
Bicuspid AV & 41 & \textbf{0.936} & 0.933 & $-0.003$ \\
AR moderate+ & 154 & \textbf{0.955} & 0.952 & $-0.003$ \\
MR moderate+ & 853 & \textbf{0.905} & 0.903 & $-0.003$ \\
TR moderate+ & 971 & \textbf{0.932} & 0.931 & $-0.001$ \\
MS mild+ & 145 & 0.951 & \textbf{0.953} & $+0.002$ \\
Effusion small+ & 322 & \textbf{0.892} & 0.890 & $-0.002$ \\
Effusion moderate+ & 84 & 0.967 & \textbf{0.971} & $+0.004$ \\
LA dilated & 2822 & \textbf{0.849} & 0.843 & $-0.006$ \\
LA dilated moderate+ & 1381 & \textbf{0.872} & 0.871 & $-0.001$ \\
RA dilated & 2576 & \textbf{0.756} & 0.755 & $-0.001$ \\
RA dilated moderate+ & 807 & \textbf{0.862} & 0.859 & $-0.003$ \\
RV dilated & 1302 & \textbf{0.812} & 0.810 & $-0.002$ \\
RV dilated moderate+ & 304 & \textbf{0.897} & 0.894 & $-0.003$ \\
RV dysfunction & 1055 & 0.854 & \textbf{0.891} & $+0.037$ \\
LV hypertrophy & 3117 & 0.735 & \textbf{0.767} & $+0.031$ \\
LV hypertrophy moderate+ & 325 & \textbf{0.853} & 0.850 & $-0.003$ \\
Aortic root dilated & 412 & 0.843 & \textbf{0.846} & $+0.003$ \\
EF $<$ 50\% & 1342 & \textbf{0.953} & 0.951 & $-0.002$ \\
EF $<$ 40\% & 734 & \textbf{0.978} & 0.976 & $-0.001$ \\
\midrule
Mean (21 findings) &  & 0.893 & \textbf{0.895} & $+0.002$ \\
\bottomrule
\end{tabular*}

\vspace{6pt}
\begin{tabular*}{0.8\textwidth}{@{\extracolsep{\fill}}lcc}
\toprule
\multicolumn{3}{l}{\textit{(c) In-house AUROC, scored on}} \\
\textbf{Model trained on} & \textbf{Rule-based labels} & \textbf{LLM labels} \\
\midrule
EchoRG, rule-based labels & \textbf{0.843} & 0.835 \\
EchoRG, LLM-extracted labels & 0.831 & \textbf{0.847} \\
\bottomrule
\end{tabular*}
\end{table*}
}{}

\clearpage\suppressfloats[t]
\section{Report Generation}
\label{supple:llm_judge}

This section first defines the two report metrics of Sec.~\ref{sec:report}, RRF and FRC, and then uses them to compare EchoRG with the other report methods.
It then shows how closely each report agrees with its own predicted findings and attributes the remaining errors of EchoRG reports to finding prediction or to writing.
Finally, it tests the validity and robustness of RRF and closes with a qualitative example.
All report results use RRF with the Qwen3.8-27B judge unless stated otherwise. Table~\ref{tab:supp_report_judge_variants} repeats them with the other two judges and with two ablations of the metric.

\subsection{Report Evaluation Metrics}
\label{supp:claim_metric_def}
RRF compares the clinical content of a generated report with that of the reference report (ground-truth report), and FRC compares it with the findings that the model itself predicted.
Both metrics rest on the claims that an LLM judge extracts from the reports.

\myparagraph{Claims.}
The judge reads each report section and splits it into claims $c=(k,\pi,y)$, where $k$ is a finding of the taxonomy, $\pi$ is its polarity (present, absent or uncertain), and $y$ is an optional value.
Statements that match no finding are not scored.
Before scoring, equivalent statements are made identical. Findings that denote the same quantity
are merged, and a graded finding also implies its parent finding, so that a report stating moderate mitral regurgitation also claims mitral regurgitation.
These rules apply to the generated and the reference report alike.

\myparagraph{Precision.}
Each claim of the generated report is compared with the reference report.
It is \emph{supported} if the reference states the same finding with the same polarity and, for a measurement, a value within 10\%, or within 5 units for values in \% or mmHg.
It counts as an error if the reference states the finding with the opposite polarity or a different value, if the reference states another grade of the same lesion, or if the reference does not mention the finding.
Uncertain claims, and claims that deny a finding the reference does not mention, are not scored.
With $\hat{\cC}$ the scored claims of all generated reports and $w(c)$ the weight of claim $c$, precision is
\begin{equation}
P=\frac{\sum_{c\in\hat{\cC}} w(c)\,\mathbbm{1}[c\ \text{is supported}]}{\sum_{c\in\hat{\cC}} w(c)}.
\end{equation}

\myparagraph{Recall.}
Each reference claim that is not uncertain receives a credit $s(c)$ of 1 if the generated report states it in the same way, 0.5 if the generated report states the adjacent grade of the same lesion, and 0 otherwise.
With $\cC^*$ these claims over all reference reports,
\begin{equation}
R=\frac{\sum_{c\in\cC^*} w(c)\,s(c)}{\sum_{c\in\cC^*} w(c)},\qquad \mathrm{RRF}=\frac{2PR}{P+R}.
\end{equation}

\myparagraph{Weights.}
A senior cardiologist rated the clinical priority of every finding, which gives each finding a weight of 3, 2, 1 or 0, and findings without a rating get a weight of 1.
For a present claim of a graded finding, the weight is multiplied by the severity of the grade, 0.5 for trace, 1 for mild, 2 for moderate and 3 for severe, so that a missed or invented severe lesion costs more than a trace one.
Table~\ref{tab:supp_report_judge_variants} also reports two ablations of RRF. The first drops the severity factor and the half credit, and the second, coverage recall, credits a reference claim whenever the report mentions its finding, even with the wrong polarity or grade.

\myparagraph{Error rates.}
The tables also report two unweighted rates.
The unsupported rate is the share of scored generated claims whose finding the reference does not mention at any grade, and the omitted rate is the share of reference claims whose finding the generated report does not state.
The error decomposition (Table~\ref{tab:supp_error_decomp}) applies the same rules with the findings given to the writer in place of the reference report.

\myparagraph{FRC.}
FRC asks whether a report states the findings that its own model predicted, over a set of binary findings that all compared models predict.
For study $n$ and finding $k$, let $p_{n,k}$ be the prediction, present or absent, and let $r_{n,k}$ be the state of the finding in the report, which is present, absent or unstated.
For EchoRG, the prediction is the input of the writer, and for a model without a writer input, its output is binarized at the threshold whose predicted prevalence matches the label prevalence.
With $\cS$ the pairs $(n,k)$ that the report states and $\cQ$ the pairs predicted present, the precision and recall of FRC are
\begin{equation}
    P_{\mathrm{FRC}}=\frac{|\{(n,k)\in\cS: r_{n,k}=p_{n,k}\}|}{|\cS|},\qquad
R_{\mathrm{FRC}}=\frac{|\{(n,k)\in\cQ: r_{n,k}=\text{present}\}|}{|\cQ|},
\end{equation}
and FRC is their harmonic mean. FRC is unweighted, since one of its findings can group findings of different clinical priority.

\subsection{Comparison of Report Methods}
\label{supp:report_delta}
\myparagraph{Paired differences.}
Table~\ref{tab:supp_report_delta} gives, for each report baseline of Sec.~\ref{sec:exp_report}, its difference in RRF to EchoRG on the same studies, with a 95\% paired bootstrap interval under each of the three judges.
EchoRG scores above EchoPrime, both retrieval writers and both VLMs under every judge, and every one of these intervals excludes zero.
Its difference to the free-text decoder is at most 0.005 in either direction under all three judges.

\begin{table}[t]
\centering\small
\caption{Paired differences in RRF between EchoRG and each report baseline on the 1,950 in-house test studies of fold 0, under each judge. Each entry is the RRF of EchoRG minus that of the method with a 95\% paired bootstrap interval, so positive values favor EchoRG.}
\label{tab:supp_report_delta}
\setlength{\tabcolsep}{3pt}
\resizebox{\columnwidth}{!}{
\begin{tabular}{l|ccc}
\toprule
\textbf{Method} & \textbf{Qwen} & \textbf{Llama} & \textbf{MedGemma} \\
\midrule
EchoPrime & $+0.242$ {\scriptsize$[+0.237, +0.248]$} & $+0.239$ {\scriptsize$[+0.234, +0.245]$} & $+0.243$ {\scriptsize$[+0.238, +0.248]$} \\
GPT-6.1 & $+0.147$ {\scriptsize$[+0.144, +0.150]$} & $+0.164$ {\scriptsize$[+0.161, +0.168]$} & $+0.165$ {\scriptsize$[+0.162, +0.169]$} \\
Qwen3.8-27B & $+0.023$ {\scriptsize$[+0.020, +0.025]$} & $+0.022$ {\scriptsize$[+0.019, +0.024]$} & $+0.022$ {\scriptsize$[+0.020, +0.025]$} \\
Qwen3.5-9B (VLM) & $+0.252$ {\scriptsize$[+0.245, +0.258]$} & $+0.249$ {\scriptsize$[+0.243, +0.254]$} & $+0.244$ {\scriptsize$[+0.239, +0.250]$} \\
MedGemma-1.5-4B (VLM) & $+0.309$ {\scriptsize$[+0.302, +0.317]$} & $+0.313$ {\scriptsize$[+0.307, +0.320]$} & $+0.294$ {\scriptsize$[+0.288, +0.300]$} \\
Free-text decoder & $+0.001$ {\scriptsize$[-0.003, +0.005]$} & $-0.002$ {\scriptsize$[-0.006, +0.002]$} & $-0.005$ {\scriptsize$[-0.010, -0.001]$} \\
\bottomrule
\end{tabular}}
\end{table}

\myparagraph{Fine-tuned writer versus retrieved examples.}
\label{supp:writer_variants}
Table~\ref{supple:writer} ablates the writer of EchoRG.
Every row receives EchoRG's predicted findings for the 1,950 test studies of fold 0 and differs only in the writer.
The base Qwen3.5-9B is used without and with three retrieved in-context examples, and the fine-tuned writer is used with examples at inference, with examples at both training and inference, and without examples, which is the writer of EchoRG in the last row.
Fine-tuning raises RRF by 0.147 over the zero-shot base writer and by 0.089 over the base writer with retrieved examples, with similar gains under the Llama and MedGemma judges.
Without fine-tuning, a writer states every finding it is given. The zero-shot base writer lists the input findings and GPT-6.1 rewrites the same findings as prose, so the judge extracts nearly the same claims from both and their RRF is the same, 0.432.
The fine-tuned writer instead learns from the reference reports which findings a report states, and its share of unsupported claims drops from 0.585 to 0.258.
Among the fine-tuned writers, retrieved examples given at inference, or at both training and inference, change RRF by at most 0.002 under each of the three judges, with every paired interval including zero, so we keep the writer without examples, which needs no retrieval at inference.

\begin{table*}[t]
\centering\small
\caption{Ablation of the report writer of EchoRG on the 1,950 in-house test studies of Table~\ref{tab:report_main}. Every row writes from the findings predicted by EchoRG and differs only in the writer, which is Qwen3.5-9B used as is or fine-tuned with low-rank adaptation~\cite{hu2021lora}, with or without the three training reports with the most similar findings as in-context examples. The last row is the writer of EchoRG, which is fine-tuned and needs no retrieval at inference. The columns follow Table~\ref{tab:report_main}, where P and R are the claim precision and recall that RRF combines, and Unsupp. and Omitted are the shares of unsupported generated claims and omitted reference claims. Best in \textbf{bold}, second best \underline{underlined}.}
\label{supple:writer}
\setlength{\tabcolsep}{4pt}
\resizebox{\textwidth}{!}{
\begin{tabular}{l|ccc|cccc|ccc}
\toprule
 & & \multicolumn{2}{c|}{\textbf{Examples}} & \multicolumn{4}{c|}{\textbf{Qwen judge}} & \multicolumn{3}{c}{\textbf{RRF$\uparrow$}} \\
\textbf{Writer} & \textbf{Fine-tuned} & \textbf{train} & \textbf{inference} & \textbf{P$\uparrow$} & \textbf{R$\uparrow$} & \textbf{Unsupp.$\downarrow$} & \textbf{Omitted$\downarrow$} & \textbf{Qwen} & \textbf{Llama} & \textbf{MedGemma} \\
\midrule
Qwen3.5-9B & -- & -- & -- & 0.366 & 0.528 & 0.585 & 0.441 & 0.432 & 0.393 & 0.392 \\
Qwen3.5-9B & -- & -- & 3 & 0.453 & 0.534 & 0.459 & 0.421 & 0.490 & 0.481 & 0.465 \\
Qwen3.5-9B & \checkmark & -- & 3 & 0.561 & \textbf{0.595} & \underline{0.282} & \textbf{0.353} & \underline{0.577} & \underline{0.566} & \underline{0.554} \\
Qwen3.5-9B & \checkmark & 3 & 3 & \textbf{0.581} & 0.573 & \textbf{0.258} & 0.384 & \underline{0.577} & 0.565 & 0.553 \\
\midrule
\textbf{EchoRG} (Qwen3.5-9B) & \checkmark & -- & -- & \underline{0.580} & \underline{0.577} & \textbf{0.258} & \underline{0.380} & \textbf{0.579} & \textbf{0.567} & \textbf{0.555} \\
\bottomrule
\end{tabular}}
\end{table*}

\myparagraph{Reports from the findings of other models.}
\label{supp:baseline_findings}
A writer that states only its input findings can report only what its vision model outputs.
To measure what this costs, we give the findings of EchoPrime~\cite{vukadinovic2025echoprime} and PanEcho~\cite{holste2025panecho}, with 21 and 39 outputs, to two writers on a 200-study subset of fold 0, in the same input format and with the same thresholds as EchoRG (Table~\ref{tab:supp_baseline_findings}). The first is the EchoRG writer. The second is trained with the same recipe on the true labels restricted to that model's outputs, so it can learn to add what the model does not output.
The outputs of these models can state only 34\% and 47\% of the reference claims, weighted as in RRF.
With the EchoRG writer, their reports therefore omit most of the reference. Recall is 0.136 from EchoPrime's findings and 0.256 from PanEcho's, against 0.600 from EchoRG's, and RRF is lower by 0.381 and 0.263.
A writer trained for each model's outputs recovers much of this recall by writing claims that no input finding supports, but its RRF is still lower than EchoRG's by 0.111 and 0.115 under the Qwen judge, and lower under all three judges.
Even with the true labels restricted to each model's outputs, as from a perfect EchoPrime or PanEcho, the trained writer reaches only 0.645 and 0.693, far below the 0.912 that the EchoRG writer reaches from all reference findings.
Broad finding coverage thus contributes to report agreement and makes more report claims checkable against explicit predictions.

\begin{table*}[t]
\centering\small
\caption{Reports written from the findings of other echocardiography models on 200 in-house test studies. The writer is either the EchoRG writer or a writer trained with the same recipe for that model's outputs (own). Top: predicted findings. Bottom: true labels restricted to each model's outputs, as from a perfect model. In set is the share of the reference claims, weighted as in RRF, that a model's outputs can state. As in Table~\ref{tab:report_main}, P and R are the claim precision and recall that RRF combines, and Omitted is the share of omitted reference claims. R abn. is the recall on abnormal reference claims. Among predicted findings, those of EchoRG give the best reports, and even perfect EchoPrime or PanEcho findings fall far short of EchoRG findings from the reference. Best in \textbf{bold} and second best \underline{underlined} within each block.}
\label{tab:supp_baseline_findings}
\setlength{\tabcolsep}{4pt}
\begin{tabular}{lcc|c|cccc|ccc}
\toprule
 & & & & \multicolumn{4}{c|}{\textbf{Qwen judge}} & \multicolumn{3}{c}{\textbf{RRF$\uparrow$}} \\
\textbf{Findings from} & \textbf{Outputs} & \textbf{Writer} & \textbf{In set$\uparrow$} & \textbf{P$\uparrow$} & \textbf{R$\uparrow$} & \textbf{R abn.$\uparrow$} & \textbf{Omitted$\downarrow$} & \textbf{Qwen} & \textbf{Llama} & \textbf{MedGemma} \\
\midrule
\multicolumn{11}{l}{\textit{Input: predicted findings}} \\
EchoPrime~\cite{vukadinovic2025echoprime} & 21 & EchoRG's & 0.342 & \underline{0.570} & 0.136 & 0.058 & 0.816 & 0.220 & 0.304 & 0.304 \\
EchoPrime~\cite{vukadinovic2025echoprime} & 21 & own & 0.342 & 0.531 & 0.455 & 0.294 & \underline{0.477} & \underline{0.490} & \underline{0.483} & \underline{0.480} \\
PanEcho~\cite{holste2025panecho} & 39 & EchoRG's & \underline{0.465} & 0.495 & 0.256 & 0.163 & 0.698 & 0.338 & 0.399 & 0.409 \\
PanEcho~\cite{holste2025panecho} & 39 & own & \underline{0.465} & 0.503 & \underline{0.471} & \underline{0.377} & 0.490 & 0.486 & 0.478 & 0.479 \\
\textbf{EchoRG} & 604 & EchoRG's & \textbf{1.000} & \textbf{0.602} & \textbf{0.600} & \textbf{0.545} & \textbf{0.361} & \textbf{0.601} & \textbf{0.584} & \textbf{0.573} \\
\midrule
\multicolumn{11}{l}{\textit{Input: true findings, restricted to the model's outputs (ceiling)}} \\
EchoPrime~\cite{vukadinovic2025echoprime} & 21 & EchoRG's & 0.342 & 0.735 & 0.223 & 0.190 & 0.735 & 0.342 & 0.412 & 0.402 \\
EchoPrime~\cite{vukadinovic2025echoprime} & 21 & own & 0.342 & 0.664 & 0.627 & 0.549 & 0.341 & 0.645 & 0.625 & 0.621 \\
PanEcho~\cite{holste2025panecho} & 39 & EchoRG's & \underline{0.465} & \underline{0.798} & 0.402 & 0.324 & 0.578 & 0.535 & 0.543 & 0.548 \\
PanEcho~\cite{holste2025panecho} & 39 & own & \underline{0.465} & 0.713 & \underline{0.674} & \underline{0.611} & \underline{0.297} & \underline{0.693} & \underline{0.665} & \underline{0.658} \\
\textbf{EchoRG} & 604 & EchoRG's & \textbf{1.000} & \textbf{0.935} & \textbf{0.890} & \textbf{0.858} & \textbf{0.095} & \textbf{0.912} & \textbf{0.899} & \textbf{0.878} \\
\bottomrule
\end{tabular}
\end{table*}

\subsection{Findings--Report Consistency}
\label{supp:consistency}
Table~\ref{tab:report_consistency} gives the FRC of EchoPrime and EchoRG on the 1,950 test studies of fold 0 for two sets of binary findings that both models predict.
The two sets differ because many EchoPrime outputs are not findings of our taxonomy and must be built from our labels, such as ``moderate or larger'' grades and EF thresholds.
The first set keeps the 15 findings that match our label definitions exactly. These are the values of Sec.~\ref{sec:exp_report}, 0.477 for EchoPrime and 0.915 for EchoRG.
The second set is the 21 binary findings of Fig.~\ref{fig:shared_findings} that both models predict as present in at least one study, with the shared definitions of Table~\ref{tab:all_inhouse}. Here the gap is larger, 0.306 against 0.927.
Since EchoPrime has no writer input, its own outputs, binarized by prevalence matching, take the place of the writer input.
High FRC can coexist with incorrect predictions, because it measures whether a report agrees with its own model, not whether either is correct.
\begin{table}[t]
\caption{Findings--report consistency (FRC) on 1,950 in-house test studies of fold 0, which measures how well each model's report agrees with its own predicted findings. Top: the 15 findings that EchoPrime outputs under our label definitions, which give the values of Sec.~\ref{sec:exp_report}. Bottom: the 21 of the 22 binary findings of Fig.~\ref{fig:shared_findings} that both models predict as present in at least one study, so that recall is defined. P is the share of stated findings that match the prediction, R is the share of predicted-present findings that the report states, and FRC is their harmonic mean. EchoRG reports agree with their own findings far more closely than EchoPrime reports on both sets. Best in \textbf{bold} within each set.}
\label{tab:report_consistency}
\centering\small
\setlength{\tabcolsep}{3pt}
\resizebox{\columnwidth}{!}{
\begin{tabular}{lll|ccc|cc}
\toprule
 & & & \multicolumn{3}{c|}{\textbf{Qwen3.8-27B}} & \multicolumn{2}{c}{\textbf{FRC}} \\
\textbf{Model} & \textbf{Findings} & \textbf{Report} & \textbf{P$\uparrow$} & \textbf{R$\uparrow$} & \textbf{FRC$\uparrow$} & \textbf{Llama-3.3-70B} & \textbf{MedGemma-27B} \\
\midrule
\multicolumn{8}{l}{\textit{15 findings, definitions of our dataset}} \\
EchoPrime & $k$-NN labels (50 neighbors) & Retrieved sections & 0.736 & 0.353 & 0.477 & 0.502 & 0.480 \\
\textbf{EchoRG} & Predicted findings & Written from findings & \textbf{0.935} & \textbf{0.895} & \textbf{0.915} & \textbf{0.913} & \textbf{0.931} \\
\midrule
\multicolumn{8}{l}{\textit{21 findings of Fig.~\ref{fig:shared_findings}, shared definitions}} \\
EchoPrime & $k$-NN labels (50 neighbors) & Retrieved sections & 0.855 & 0.186 & 0.306 & 0.324 & 0.320 \\
\textbf{EchoRG} & Predicted findings & Written from findings & \textbf{0.983} & \textbf{0.877} & \textbf{0.927} & \textbf{0.962} & \textbf{0.944} \\
\bottomrule
\end{tabular}}
\end{table}

\subsection{Sources of Report Errors}
\label{supp:error_sources}

Because the writer input is explicit, each unsupported or omitted claim can be attributed to finding prediction or to writing (Table~\ref{tab:supp_error_decomp}).
On the 1,950 studies of fold 0, unsupported claims account for 25.8\% of scored generated claims, of which 19.9 percentage points agree with the predicted findings and only 5.9 are introduced by the writer. From the reference findings, writer-introduced unsupported claims account for 3.4\%.
Omitted claims account for 38.0\% of reference claims, of which 35.3 percentage points are absent from the predicted findings and only 2.7 were given to the writer but left out of its report.

\begin{table*}[t]
\centering\small
\caption{Sources of report errors on 1,950 in-house test studies of fold 0 under the Qwen judge. An unsupported or wrong-grade generated claim is attributed to finding prediction if it agrees with the writer's input and to writing otherwise, and an omitted reference claim is split by whether the writer received its finding. Shares are unweighted, match the rates of Table~\ref{tab:report_main} and add up to the totals.}
\label{tab:supp_error_decomp}
\setlength{\tabcolsep}{4pt}
\resizebox{\textwidth}{!}{
\begin{tabular}{l|ccc|ccc|ccc}
\toprule
 & \multicolumn{3}{c|}{\textbf{Unsupported by the reference}} & \multicolumn{3}{c|}{\textbf{Wrong grade}} & \multicolumn{3}{c}{\textbf{Reference claims omitted}} \\
\textbf{Writer input} & \textbf{total} & \textbf{in the input} & \textbf{added by writer} & \textbf{total} & \textbf{in the input} & \textbf{added by writer} & \textbf{total} & \textbf{given, dropped} & \textbf{never given} \\
\midrule
EchoRG (predicted findings) & 0.258 & 0.199 & 0.059 & 0.105 & 0.074 & 0.031 & 0.380 & 0.027 & 0.353 \\
Writer on true findings & 0.052 & 0.018 & 0.034 & 0.013 & 0.003 & 0.010 & 0.100 & 0.028 & 0.073 \\
\bottomrule
\end{tabular}}
\end{table*}

\subsection{Validity and Robustness of RRF}
\label{supp:rrf_validity}
Table~\ref{tab:supp_report_judge_variants} compares RRF across the three judges and with its two ablations, one without severity weighting and one with coverage-based recall, on the 1,950 studies of Table~\ref{tab:report_main}.
Under every judge and both ablations, EchoRG and the free-text decoder differ by at most 0.010, and EchoRG scores above every retrieval and VLM baseline by at least 0.021.
Table~\ref{supple:claim_metric} tests RRF with controlled edits of the reference reports, using the Qwen judge.
Negating one finding leaves BLEU-4 at 0.984 and ROUGE-L at 0.994, whereas RRF drops in 97\% of the eligible studies.
The Qwen3.8-27B judge recovers the parsed labels of the reference reports with a precision of 0.854 and a recall of 0.666, and the other two judges reach similar values.
The three judges rank 12 report runs in nearly the same order, with Kendall's $\tau$ between 0.94 and 0.97 (Table~\ref{supple:judge_agreement}), their per-study scores agree with an intraclass correlation of 0.961, and repeated runs of one judge differ in RRF by at most 0.006.
Together, these results show that the advantage of EchoRG over the retrieval and VLM baselines holds under every judge and scoring rule, and that it reflects clinical content, which RRF measures and BLEU-4 and ROUGE-L do not.

Since parsed labels and claims come from the same reports, Supp.~\ref{supp:human_study} adds a human check of the extracted claims.

\begin{table*}[t]
\centering\small
\caption{Report generation results of Table~\ref{tab:report_main} under the three judges and two ablations of RRF, on 1,950 in-house test studies of fold 0. Without severity uses clinical-priority weights only. Coverage recall credits a reference claim whenever the report states its finding, so correctness enters only through precision. Best in \textbf{bold} and second best \underline{underlined} per column, and the upper-bound row is not ranked.}
\label{tab:supp_report_judge_variants}
\setlength{\tabcolsep}{3pt}
\resizebox{\textwidth}{!}{
\begin{tabular}{l|ccc|ccc|ccc}
\toprule
 & \multicolumn{3}{c|}{\textbf{RRF}} & \multicolumn{3}{c|}{\textbf{Without severity}} & \multicolumn{3}{c}{\textbf{Coverage recall}} \\
\textbf{Method} & \textbf{Qwen} & \textbf{Llama} & \textbf{MedGemma} & \textbf{Qwen} & \textbf{Llama} & \textbf{MedGemma} & \textbf{Qwen} & \textbf{Llama} & \textbf{MedGemma} \\
\midrule
EchoPrime & 0.337 & 0.328 & 0.312 & 0.330 & 0.325 & 0.306 & 0.427 & 0.408 & 0.399 \\
GPT-6.1 & 0.432 & 0.402 & 0.390 & 0.422 & 0.399 & 0.384 & 0.462 & 0.437 & 0.425 \\
Qwen3.8-27B & 0.556 & 0.545 & 0.532 & 0.545 & 0.541 & 0.525 & 0.620 & 0.607 & 0.599 \\
Qwen3.5-9B (VLM) & 0.327 & 0.318 & 0.311 & 0.307 & 0.305 & 0.286 & 0.447 & 0.422 & 0.422 \\
MedGemma-1.5-4B (VLM) & 0.270 & 0.253 & 0.261 & 0.247 & 0.225 & 0.233 & 0.384 & 0.349 & 0.362 \\
Free-text decoder & \underline{0.578} & \textbf{0.568} & \textbf{0.560} & \underline{0.569} & \textbf{0.565} & \textbf{0.556} & \textbf{0.650} & \textbf{0.635} & \textbf{0.633} \\
\textbf{EchoRG} & \textbf{0.579} & \underline{0.567} & \underline{0.555} & \textbf{0.571} & \underline{0.562} & \underline{0.549} & \underline{0.647} & \underline{0.631} & \underline{0.623} \\
\midrule
EchoRG writer & 0.903 & 0.893 & 0.865 & 0.905 & 0.895 & 0.864 & 0.921 & 0.911 & 0.884 \\
\bottomrule
\end{tabular}}
\end{table*}

\begin{table}[t]
\centering\small
\caption{Agreement of RRF between the three judges and between repeated runs of the same judge. Different judges are compared on the report runs of Tables~\ref{tab:supp_report_judge_variants} and~\ref{supple:writer}, and repeated runs on a 200-study subset. $\tau$: Kendall rank correlation of the report runs ordered by RRF. ICC: intraclass correlation of per-study RRF. $\kappa$: Cohen's kappa of the claim category. Max $\Delta$: largest difference in RRF of one report run.}
\label{supple:judge_agreement}
\setlength{\tabcolsep}{4pt}
\resizebox{\columnwidth}{!}{
\begin{tabular}{lcccc}
\toprule
\textbf{Pair} & \textbf{$\tau$} & \textbf{ICC} & \textbf{$\kappa$} & \textbf{max $\Delta$} \\
\midrule
\multicolumn{5}{l}{\textit{Different judges (12 report runs, 1,950 studies)}} \\
Qwen vs Llama & 0.94 & 0.965 & 0.943 & 0.039 \\
Qwen vs MedGemma & 0.97 & 0.950 & 0.946 & 0.042 \\
Llama vs MedGemma & 0.97 & 0.969 & 0.945 & 0.028 \\
\midrule
\multicolumn{5}{l}{\textit{Repeated runs of the Qwen judge (11 report runs, 200-study subset)}} \\
Greedy, two seeds & 1.00 & 0.998 & 0.997 & 0.006 \\
Temperature 0.3 (9 pairs) & 0.96--1.00 & 0.988--0.993 & 0.983--0.990 & 0.014 \\
\bottomrule
\end{tabular}}
\end{table}

\begin{table}[t]
\centering\small
\caption{Validity of RRF under the Qwen judge. Top: each reference report is edited in a controlled way and scored against the original, where 1 means identical and detection is the share of studies whose RRF drops below 1. Bottom: claims extracted from 200 reference reports compared with the parsed labels of the same reports.}
\label{supple:claim_metric}
\setlength{\tabcolsep}{3pt}
\resizebox{\columnwidth}{!}{
\begin{tabular}{lccccc}
\toprule
\textbf{Edit} & \textbf{$n$} & \textbf{BLEU-4} & \textbf{ROUGE-L} & \textbf{RRF} & \textbf{Detection} \\
\midrule
Negate 1 finding & 148 & 0.984 & 0.994 & 0.973 & 97\% \\
Negate 2 findings & 74 & 0.969 & 0.988 & 0.955 & 99\% \\
Change 1 grade & 189 & 0.990 & 0.996 & 0.958 & 79\% \\
Change 1 value (outside tolerance) & 200 & 0.988 & 0.995 & 0.981 & 68\% \\
Change 1 value (within tolerance) & 200 & 0.989 & 0.995 & 0.998 & 8\% \\
Delete 1 finding & 188 & 0.965 & 0.984 & 0.970 & 92\% \\
Insert 1 finding & 200 & 0.962 & 0.982 & 0.971 & 84\% \\
Report of another patient & 200 & 0.385 & 0.499 & 0.351 & 100\% \\
\midrule
Judge & \multicolumn{2}{c}{Precision} & \multicolumn{3}{c}{Recall} \\
\midrule
Qwen3.8-27B & \multicolumn{2}{c}{0.854} & \multicolumn{3}{c}{0.666} \\
Llama-3.3-70B & \multicolumn{2}{c}{0.824} & \multicolumn{3}{c}{0.631} \\
MedGemma-27B & \multicolumn{2}{c}{0.775} & \multicolumn{3}{c}{0.641} \\
\bottomrule
\end{tabular}}
\end{table}

\subsection{Qualitative Example}
\label{supp:qualitative}

Table~\ref{tab:qualitative_final} shows the full reports of an in-house test study, comparing the generated reports of EchoPrime and EchoRG with the ground-truth report.
The EchoRG report is more accurate in content.
It states the findings of the reference in every section, including the trace mitral regurgitation and the minimal tricuspid regurgitation, and gives measurements close to the reference values, a TAPSE of 2.2\,cm against 2.26\,cm and the same pulmonary artery systolic pressure of 22\,mmHg.
EchoPrime instead reports thickened mitral leaflets, which the reference does not mention.
The EchoRG report also matches the reference in style.
Because the writer is fine-tuned on the reports of the training folds, it follows the section structure, the sentence patterns and the units of the clinical reports, so most of its sentences read like those of the reference.
EchoPrime retrieves sentences from the reports of other studies, which mixes different styles, states the pulmonic regurgitation twice in two wordings, and gives values in a form that the reference reports do not use, such as an ejection fraction of 64.0\,\% and a total wall motion score.
This example illustrates in one study how an EchoRG report states what the reference states, in the structure and wording of the clinical reports.

\begin{table*}[t]
\centering\small
\caption{The full reports of one in-house test study, written by EchoPrime and EchoRG, with the reference report (ground-truth report). EchoRG states the findings of every section in the structure and wording of the reference. Key findings are colored by correctness. \textcolor{ForestGreen}{Green} marks a sentence that agrees with the reference, \textcolor{BrickRed}{red} marks a sentence that the reference does not support, and \textcolor{RoyalBlue}{blue} marks the reference sentence they are compared with. A key finding without color in a report column is omitted by that report.
}
\label{tab:qualitative_final}
\setlength{\tabcolsep}{4pt}
\begin{tabular}{p{2.0cm}p{4.5cm}p{4.5cm}p{4.5cm}}
\toprule
\textbf{Section} & \textbf{EchoPrime report} & \textbf{EchoRG report} & \textbf{Reference report} \\
\midrule
\raggedright Left Atrium & \raggedright The left atrium is normal in size. & \raggedright The left atrium is normal in size. & \raggedright The left atrium is normal in size. The LA Volume Index is 25.2 cm³/m². \tabularnewline
\midrule
\raggedright Left Ventricle & \raggedright Normal left ventricular wall thickness. Normal left ventricular systolic function. LV Ejection Fraction is 64.0 \%. Left ventricular diastolic parameters were normal. Total wall motion score is 1.0. There are no regional wall motion abnormalities & \raggedright The left ventricle is normal in size. Normal left ventricular wall thickness. There are no segmental wall motion abnormalities. Normal left ventricular ejection fraction estimated at 55-60\%. There is normal diastolic function. & \raggedright The left ventricle is normal in size. Top normal LV wall thickness. Normal left ventricular ejection fraction estimated at 65\%. There are no segmental wall motion abnormalities. There is normal diastolic function. \tabularnewline
\midrule
\raggedright Aortic Valve & \raggedright Normal appearance and function of the aortic valve. & \raggedright \textcolor{ForestGreen}{The aortic valve is normal and trileaflet. No aortic stenosis or regurgitation is seen.} & \raggedright \textcolor{RoyalBlue}{The aortic valve is normal and trileaflet. No aortic stenosis or regurgitation is seen.} \tabularnewline
\midrule
\raggedright Mitral Valve & \raggedright \textcolor{BrickRed}{Anterior and posterior mitral valve leaflets appear thickened.} \textcolor{ForestGreen}{There is trivial mitral regurgitation.} & \raggedright \textcolor{ForestGreen}{The mitral valve is normal. There is trace mitral regurgitation.} & \raggedright \textcolor{RoyalBlue}{The mitral valve is normal. There is trace mitral regurgitation.} \tabularnewline
\midrule
\raggedright Right Atrium & \raggedright The right atrium is normal in size. & \raggedright The right atrium is normal in size. & \raggedright The right atrium is normal in size. \tabularnewline
\midrule
\raggedright Right Ventricle & \raggedright Normal right ventricular size. Normal right ventricular systolic function. & \raggedright The RV is normal in size and systolic function. \textcolor{ForestGreen}{Tricuspid Annular Plane Systolic Excursion (TAPSE)$=$2.2 cm (normal).} & \raggedright The RV is normal in size and systolic function. \textcolor{RoyalBlue}{Tricuspid Annular Plane Systolic Excursion (TAPSE)$=$2.26 cm (normal).} \tabularnewline
\midrule
\raggedright Pulmonic Valve & \raggedright Normal pulmonic valve function with trace physiologic regurgitation. There is trivial pulmonic regurgitation. & \raggedright The pulmonic valve is normal. There is physiologic pulmonic valve regurgitation. & \raggedright The pulmonic valve is normal. There is physiologic pulmonic valve regurgitation. The pulmonary artery is normal in size. \tabularnewline
\midrule
\raggedright Tricuspid Valve & \raggedright Normal right ventricular systolic pressure. Est RV/RA pressure gradient is 22.0 mmHg. There is trivial tricuspid regurgitation. & \raggedright The tricuspid valve is normal. There is minimal tricuspid regurgitation (normal variant). \textcolor{ForestGreen}{The PA Systolic pressure is 22 mmHg (RA Pressure 3 mmHg).} PASP is normal. & \raggedright The tricuspid valve is normal. There is minimal tricuspid regurgitation (normal variant). \textcolor{RoyalBlue}{The PA systolic pressure is 22 mmHg (estimated RAP 3 mm Hg).} PASP is normal. \tabularnewline
\midrule
\raggedright Pericardium & \raggedright Normal pericardium with no pericardial effusion. & \raggedright The pericardium is normal. & \raggedright The pericardium is not well seen, but is probably normal. \tabularnewline
\midrule
\raggedright Aorta & \raggedright The aortic root is normal in size. & \raggedright The aortic root is normal in size. The proximal segment of the ascending aorta is normal in size. The aortic arch is normal in size. The abdominal aorta is normal in size. & \raggedright The aortic root is normal in size. The proximal segment of the ascending aorta is normal in size. The aortic arch is not well seen. The abdominal aorta is normal in size. \tabularnewline
\midrule
\raggedright Interatrial Septum & \raggedright No shunt by color Doppler. & \raggedright Normal interatrial septum. & \raggedright Normal interatrial septum. No PFO or ASD seen by color Doppler. \tabularnewline
\midrule
\raggedright IVC / SVC / Miscellaneous & \raggedright \textcolor{ForestGreen}{The inferior vena cava is of normal size. The inferior vena cava shows a normal respiratory collapse consistent with normal right atrial pressure (3 mmHg).} & \raggedright \textcolor{ForestGreen}{The IVC is normal in size and collapses $>$ 50\% with sniff (estimated RA pressure 3 mm Hg, range 0-5 mmHg).} & \raggedright \textcolor{RoyalBlue}{The IVC is normal in size and collapses $>$ 50\% with sniff (estimated RA pressure 3 mm Hg, range 0-5 mmHg).} \tabularnewline
\bottomrule
\end{tabular}
\end{table*}

\clearpage\suppressfloats[t]
\section{Ablations}
\label{supple:ablation}

We test each design choice of EchoRG by changing it alone, namely the anatomical structure tokens, the clinician view--anatomy prior, the still images and the encoders.
The structure tokens, the prior and the still images each improve finding prediction, and the gains exceed the variation over training seeds.
All rows use the same five folds, the same cleaned labels and the same 170 binary and 59 continuous evaluable findings.
Metrics are computed on the pooled out-of-fold predictions and averaged over findings, and $\Delta$ is the difference to the final model with a 95\% paired bootstrap interval over studies.

\subsection{Study Aggregation}
\label{supp:ablation_model}
Table~\ref{tab:supp_ablation} extends Table~\ref{tab:ablation} and changes one component of the study model at a time.
Structure queries are the most effective way to aggregate the files of a study.
With videos only, they reach a mean AUROC of 0.8320, compared with 0.8255 for a single CLS token and 0.8220 and 0.8228 for view-weighted pooling with fixed or learned weights as in EchoPrime.
The view--anatomy prior adds to this gain, since the same queries without the prior reach 0.8284.
Still images give the largest single gain, raising the mean AUROC from 0.8314 to 0.8430 and the mean $r$ from 0.608 to 0.672, and with still images the structure queries remain above the CLS token, at 0.8430 against 0.8356.
The remaining choices matter little.
A hard instead of a soft prior, argmax instead of soft views, and merging the 23 structures into the 12 report sections all stay within 0.0011 AUROC of the soft-prior model with videos.
Positional encoding is tested separately in Supp.~\ref{supp:pos_encoding}.

\begin{table*}[t]
\centering\small
\caption{Ablation of the study model on the in-house dataset (10,351 studies, five folds), averaged over the 170 binary and 59 continuous findings. $\Delta$ is the difference to the final model in the last row with a 95\% paired bootstrap interval. MIL: view-weighted pooling as in EchoPrime. Inputs: V for videos and S for still images. Pos.: positional encoding over files. Best in \textbf{bold}, second best \underline{underlined}.}
\label{tab:supp_ablation}
\setlength{\tabcolsep}{3pt}
\resizebox{\textwidth}{!}{
\begin{tabular}{lllll|cccc|c}
\toprule
\textbf{Aggregation} & \textbf{Prior} & \textbf{Views} & \textbf{Inputs} & \textbf{Pos.} & \textbf{AUROC$\uparrow$} & \textbf{AP$\uparrow$} & \textbf{$r\uparrow$} & \textbf{nMAE$\downarrow$} & \textbf{$\Delta$AUROC} \\
\midrule
CLS & -- & soft & V & yes & 0.8255 & 0.348 & 0.595 & 0.555 & $-0.0175$ {\scriptsize[-0.0190, -0.0161]} \\
MIL & fixed expert & soft & V & -- & 0.8220 & 0.348 & 0.578 & 0.560 & $-0.0210$ {\scriptsize[-0.0227, -0.0196]} \\
MIL & learned & soft & V & -- & 0.8228 & 0.349 & 0.591 & 0.553 & $-0.0202$ {\scriptsize[-0.0218, -0.0186]} \\
\midrule
queries & none & soft & V & yes & 0.8284 & 0.355 & 0.599 & 0.557 & $-0.0146$ {\scriptsize[-0.0162, -0.0133]} \\
queries & hard mask & hard & V & yes & 0.8319 & 0.358 & 0.599 & 0.559 & $-0.0111$ {\scriptsize[-0.0125, -0.0098]} \\
queries & soft & hard & V & yes & 0.8311 & 0.358 & 0.601 & 0.557 & $-0.0119$ {\scriptsize[-0.0134, -0.0106]} \\
queries (12 sect.) & soft & soft & V & yes & 0.8309 & 0.358 & 0.608 & 0.553 & $-0.0121$ {\scriptsize[-0.0132, -0.0109]} \\
\midrule
queries & soft & soft & V & yes & 0.8320 & 0.360 & 0.603 & 0.556 & $-0.0109$ {\scriptsize[-0.0125, -0.0097]} \\
queries & soft & soft & V & no & 0.8314 & 0.359 & 0.608 & 0.555 & $-0.0116$ {\scriptsize[-0.0131, -0.0102]} \\
\midrule
CLS & -- & soft & V+S & yes & 0.8356 & \underline{0.365} & 0.660 & 0.530 & $-0.0074$ {\scriptsize[-0.0085, -0.0063]} \\
queries & soft & soft & V+S & yes & \underline{0.8422} & \textbf{0.375} & \textbf{0.674} & \textbf{0.515} & $-0.0008$ {\scriptsize[-0.0017, +0.0003]} \\
\textbf{queries (EchoRG)} & soft & soft & V+S & no & \textbf{0.8430} & \textbf{0.375} & \underline{0.672} & \underline{0.518} & -- \\
\bottomrule
\end{tabular}}
\end{table*}

\subsection{View--Anatomy Prior}
\label{supp:learned_prior}
The benefit of the prior comes from the clinical knowledge in the clinician map.
Table~\ref{tab:supp_prior_ablation} keeps the final model and changes only the prior.
Keeping the clinician map fixed gives the same accuracy as learning it, with AUROC 0.8428 against 0.8430.
Learning the prior from a uniform start or from a shuffled clinician map lowers the AUROC by 0.0047 and 0.0057, well beyond the standard deviation over seeds of at most 0.0009 (Table~\ref{tab:supp_seeds}).
Training moves a shuffled map toward the clinician map (Supp.~\ref{supp:traceability}) but does not recover the accuracy, since keeping the shuffled map fixed gives the same AUROC as learning from it.

\begin{table}[t]
\centering\small
\caption{View--anatomy prior. EchoRG initializes the prior from the clinician map and learns it. The alternatives keep the clinician map fixed, learn the prior from a uniform start or from a shuffled map, or keep the shuffled map fixed. Results average five in-house folds over the 170 binary and 59 continuous findings, and $\Delta$AUROC is the difference to EchoRG with a 95\% paired bootstrap interval. Best in \textbf{bold}, second best \underline{underlined}.}
\label{tab:supp_prior_ablation}
\setlength{\tabcolsep}{3pt}
\resizebox{\columnwidth}{!}{
\begin{tabular}{ll|cccc|c}
\toprule
\textbf{Prior initialization} & \textbf{Prior} & \textbf{AUROC$\uparrow$} & \textbf{AP$\uparrow$} & \textbf{$r\uparrow$} & \textbf{nMAE$\downarrow$} & \textbf{$\Delta$AUROC} \\
\midrule
\textbf{Clinician map} & learned & \textbf{0.8430} & \textbf{0.375} & \textbf{0.672} & \textbf{0.518} & -- \\
Clinician map & fixed & \underline{0.8428} & \textbf{0.375} & \underline{0.671} & \textbf{0.518} & $-0.0002$ {\scriptsize[-0.0002, -0.0001]} \\
Uniform & learned & 0.8383 & \underline{0.368} & 0.664 & 0.526 & $-0.0047$ {\scriptsize[-0.0057, -0.0037]} \\
Shuffled clinician map & learned & 0.8373 & 0.366 & 0.666 & \underline{0.523} & $-0.0057$ {\scriptsize[-0.0064, -0.0047]} \\
Shuffled clinician map & fixed & 0.8372 & 0.366 & 0.666 & \underline{0.523} & $-0.0058$ {\scriptsize[-0.0066, -0.0049]} \\
\bottomrule
\end{tabular}}
\end{table}

Training refines the clinician map only slightly (Table~\ref{supple:learned_prior}).
Over the 1,104 entries between anatomical structures and views, $\sigma(\theta)$ changes by 0.0035 on average and by at most 0.084.
The largest changes all lower entries that the clinician map marks as showing the structure, for example the right ventricle in the apical three-chamber view, which drops from 0.95 to 0.866.

\begin{table}[t]
\centering\small
\caption{The learned view--anatomy prior stays close to the clinician map it is initialized from. Over the 1,104 entries between anatomical structures and views, $\sigma(\theta)$ changes by 0.0035 on average and by at most 0.084. The table lists the entries that change most, all of which decrease.}
\label{supple:learned_prior}
\setlength{\tabcolsep}{3pt}
\resizebox{\columnwidth}{!}{
\begin{tabular}{llccc}
\toprule
\textbf{Structure} & \textbf{View} & \textbf{Initial} & \textbf{Learned} & \textbf{Change} \\
\midrule
Right Ventricle & Apical 3-chamber view & 0.95 & 0.866 & $-0.084$ \\
Left Ventricle & Parasternal Short - Aortic Valve level & 0.95 & 0.872 & $-0.078$ \\
Mitral Valve & Parasternal Short - Aortic Valve level & 0.95 & 0.890 & $-0.060$ \\
Pericardium & Apical 3-chamber view & 0.95 & 0.896 & $-0.054$ \\
Right Ventricle & Parasternal Long - Shallow & 0.95 & 0.901 & $-0.049$ \\
Right Ventricle & Parasternal Long - Deep & 0.95 & 0.902 & $-0.048$ \\
Pericardium & Apical 2-chamber view & 0.95 & 0.902 & $-0.048$ \\
Right Atrium & Apical 5-chamber view & 0.95 & 0.902 & $-0.048$ \\
\bottomrule
\end{tabular}}
\end{table}

\subsection{Training Seed Variation and Generic-Token Controls}
\label{supp:seeds}
The gains of the structure tokens, the prior and the still images are not artifacts of one training run.
Table~\ref{tab:supp_seeds} retrains the main configurations with four seeds and the token controls with two.
The standard deviation over seeds is at most 0.0009 AUROC, whereas removing the still images, replacing the structure tokens with a CLS token or starting the prior from a uniform map lowers the mean AUROC from 0.8430 to 0.8308, 0.8355 and 0.8386.
The gain of the structure tokens also comes from their anatomical assignment rather than from the number of tokens.
The last block of the table removes the prior and changes only which tokens each finding reads.
When findings read the token of their own structure, the AUROC is 0.8372, but when they are assigned to tokens at random or read all tokens, it drops to 0.8332 and 0.8336, below the 0.8355 of a single CLS token.

\begin{table}[t]
\centering\small
\caption{Training seeds. Each configuration is retrained with several seeds over the same five in-house folds. AUROC is the mean over 170 binary findings and $r$ the mean over 59 continuous findings, given as mean $\pm$ standard deviation over seeds. The last block removes the view--anatomy prior and lets each finding read the token of its own structure, a randomly assigned token, or the mean of all tokens. Every gain of EchoRG exceeds the spread over seeds, and structure tokens without their anatomical assignment fall below a single CLS token in AUROC. Best in \textbf{bold}, second best \underline{underlined} within each block.}
\label{tab:supp_seeds}
\setlength{\tabcolsep}{4pt}
\resizebox{\columnwidth}{!}{
\begin{tabular}{lccc}
\toprule
\textbf{Configuration} & \textbf{Seeds} & \textbf{AUROC$\uparrow$} & \textbf{$r\uparrow$} \\
\midrule
\textbf{EchoRG} & 4 & $\mathbf{0.8430}$ {\scriptsize$\pm$0.0003} & $\mathbf{0.672}$ {\scriptsize$\pm$0.001} \\
Uniform prior & 4 & $\underline{0.8386}$ {\scriptsize$\pm$0.0004} & $\underline{0.665}$ {\scriptsize$\pm$0.003} \\
CLS token & 4 & $0.8355$ {\scriptsize$\pm$0.0008} & $0.657$ {\scriptsize$\pm$0.002} \\
No still images & 4 & $0.8308$ {\scriptsize$\pm$0.0009} & $0.606$ {\scriptsize$\pm$0.002} \\
CLS token, no still images & 4 & $0.8252$ {\scriptsize$\pm$0.0006} & $0.596$ {\scriptsize$\pm$0.003} \\
\midrule
\multicolumn{4}{l}{\textit{Structure tokens without the prior}} \\
Own structure's token & 2 & $\mathbf{0.8372}$ {\scriptsize$\pm$0.0003} & $\mathbf{0.664}$ {\scriptsize$\pm$0.001} \\
Mean of all tokens & 2 & $\underline{0.8336}$ {\scriptsize$\pm$0.0009} & $\underline{0.661}$ {\scriptsize$\pm$0.001} \\
Random token & 2 & $0.8332$ {\scriptsize$\pm$0.0004} & $0.660$ {\scriptsize$\pm$0.001} \\
\bottomrule
\end{tabular}}
\end{table}

\subsection{Encoders and Modalities}
\label{supp:encoders}
The design of EchoRG helps with every encoder, and EchoPrime videos with our ConvNeXt still images form the strongest combination.
Table~\ref{tab:supp_encoder} replaces the frozen encoders of videos and still images, on the 10,285 studies for which every encoder has features.
With videos only, EchoPrime reaches a mean AUROC of 0.8314, compared with 0.8070 for our ConvNeXt, 0.7858 for EchoFM and 0.7842 for EchoJEPA-L.
Still images improve every video encoder, and structure queries score above the CLS token with every encoder.
Using a single encoder for all files is about 0.013 AUROC below EchoPrime videos combined with ConvNeXt still images.

\begin{table*}[t]
\centering\small
\caption{Frozen encoders for videos and still images (10,285 studies with features from every encoder, five folds. Same metrics as Table~\ref{tab:supp_ablation}). All rows use the soft view prior. $^\dagger$: with positional encoding. Best in \textbf{bold}, second best \underline{underlined}.}
\label{tab:supp_encoder}
\setlength{\tabcolsep}{4pt}
\resizebox{\textwidth}{!}{
\begin{tabular}{lll|cccc|c}
\toprule
\textbf{Video encoder} & \textbf{Still encoder} & \textbf{Aggregation} & \textbf{AUROC$\uparrow$} & \textbf{AP$\uparrow$} & \textbf{$r\uparrow$} & \textbf{nMAE$\downarrow$} & \textbf{$\Delta$AUROC} \\
\midrule
\textbf{EchoRG}: EchoPrime & ConvNeXt (ours) & queries & \textbf{0.8432} & \textbf{0.376} & 0.673 & 0.517 & -- \\
EchoPrime & ConvNeXt (ours) & queries$^\dagger$ & \underline{0.8424} & \underline{0.375} & \underline{0.675} & \underline{0.514} & $-0.0008$ {\scriptsize[-0.0016, +0.0004]} \\
EchoPrime & ConvNeXt (ours) & queries$^\dagger$, feat. norm. & 0.8412 & 0.373 & 0.664 & 0.524 & $-0.0020$ {\scriptsize[-0.0031, -0.0011]} \\
EchoJEPA-L & EchoJEPA-L & queries$^\dagger$ & 0.8297 & 0.352 & \textbf{0.691} & \textbf{0.505} & $-0.0135$ {\scriptsize[-0.0151, -0.0121]} \\
EchoJEPA-L & ConvNeXt (ours) & queries$^\dagger$ & 0.8231 & 0.337 & 0.649 & 0.542 & $-0.0201$ {\scriptsize[-0.0220, -0.0187]} \\
EchoFM & ConvNeXt (ours) & queries$^\dagger$ & 0.8209 & 0.338 & 0.644 & 0.540 & $-0.0222$ {\scriptsize[-0.0239, -0.0208]} \\
ConvNeXt (ours) & ConvNeXt (ours) & queries$^\dagger$ & 0.8303 & 0.351 & 0.647 & 0.545 & $-0.0129$ {\scriptsize[-0.0144, -0.0111]} \\
EchoPrime & ConvNeXt (ours) & CLS$^\dagger$ & 0.8358 & 0.365 & 0.661 & 0.529 & $-0.0074$ {\scriptsize[-0.0087, -0.0062]} \\
\midrule
EchoPrime & -- & queries & 0.8314 & 0.359 & 0.608 & 0.555 & $-0.0118$ {\scriptsize[-0.0132, -0.0106]} \\
EchoPrime & -- & queries$^\dagger$ & 0.8320 & 0.359 & 0.603 & 0.556 & $-0.0112$ {\scriptsize[-0.0125, -0.0100]} \\
EchoJEPA-L & -- & queries$^\dagger$ & 0.7842 & 0.279 & 0.506 & 0.620 & $-0.0589$ {\scriptsize[-0.0611, -0.0569]} \\
EchoFM & -- & queries$^\dagger$ & 0.7858 & 0.288 & 0.530 & 0.609 & $-0.0574$ {\scriptsize[-0.0596, -0.0552]} \\
ConvNeXt (ours) & -- & queries$^\dagger$ & 0.8070 & 0.319 & 0.522 & 0.615 & $-0.0361$ {\scriptsize[-0.0380, -0.0343]} \\
EchoPrime & -- & CLS$^\dagger$ & 0.8255 & 0.349 & 0.595 & 0.555 & $-0.0177$ {\scriptsize[-0.0190, -0.0165]} \\
EchoJEPA-L & -- & CLS$^\dagger$ & 0.7783 & 0.276 & 0.500 & 0.625 & $-0.0649$ {\scriptsize[-0.0672, -0.0625]} \\
EchoFM & -- & CLS$^\dagger$ & 0.7832 & 0.285 & 0.518 & 0.615 & $-0.0600$ {\scriptsize[-0.0626, -0.0580]} \\
\bottomrule
\end{tabular}}
\end{table*}

\subsection{Positional Encoding}
\label{supp:pos_encoding}
EchoRG adds no positional encoding over the files, because the order of the files mainly follows the sequence of views in the imaging protocol, which the view embedding of each file already carries, and protocols differ between institutions (Sec.~\ref{sec:structure}).
To test this choice, we interleave videos and still images in file order and encode the order in three ways (Table~\ref{supple:pos_encoding}).
None of them improves finding prediction.
The mean AUROC on the in-house dataset is 0.8430 without positional encoding, compared with 0.8429 for a relative bias, 0.8415 for a learned absolute embedding and 0.8409 for a sinusoidal embedding.
On MIMIC-IV-Echo, EchoRG reaches 0.892, against 0.888 to 0.891 with positional encoding.
EchoRG therefore does not depend on the order in which the files of a study were acquired.

\begin{table*}[t]
\centering\small
\caption{Positional encoding over the files of a study, which EchoRG does not use. Videos and still images are interleaved in file order, and the order is encoded with a relative bias, a learned absolute embedding or a sinusoidal embedding. In-house results average five folds over the 170 binary and 59 continuous findings, and $\Delta$AUROC is the difference to EchoRG with a 95\% paired bootstrap interval. MIMIC-IV-Echo results average the 26 findings with at least 20 positive studies. Shuffled permutes the file order of each test study, and $|\Delta p|$ is the resulting mean change of the predicted probabilities, compared with 0.025 between models trained on different folds. Best in \textbf{bold}, second best \underline{underlined}.}
\label{supple:pos_encoding}
\setlength{\tabcolsep}{4pt}
\resizebox{\textwidth}{!}{
\begin{tabular}{l|ccccc|ccc}
\toprule
 & \multicolumn{5}{c|}{\textbf{In-house}} & \multicolumn{3}{c}{\textbf{MIMIC-IV-Echo}} \\
\textbf{Positional encoding} & \textbf{AUROC$\uparrow$} & \textbf{AP$\uparrow$} & \textbf{$r\uparrow$} & \textbf{nMAE$\downarrow$} & \textbf{$\Delta$AUROC} & \textbf{AUROC$\uparrow$} & \textbf{shuffled} & \textbf{$|\Delta p|$} \\
\midrule
\textbf{None (EchoRG)} & \textbf{0.8430} & \underline{0.375} & \textbf{0.672} & \textbf{0.518} & -- & \textbf{0.892} & -- & -- \\
Relative & \underline{0.8429} & \textbf{0.376} & \textbf{0.672} & \underline{0.520} & $-0.0001$ {\scriptsize[-0.0011, +0.0009]} & 0.888 & \underline{0.888} & 0.0010 \\
Learned absolute & 0.8415 & 0.374 & \underline{0.669} & 0.522 & $-0.0015$ {\scriptsize[-0.0025, -0.0004]} & 0.889 & \textbf{0.889} & 0.0063 \\
Sinusoidal & 0.8409 & 0.372 & 0.660 & 0.526 & $-0.0021$ {\scriptsize[-0.0030, -0.0011]} & \underline{0.891} & \underline{0.888} & 0.0163 \\
\bottomrule
\end{tabular}}
\end{table*}

\clearpage\suppressfloats[t]
\section{Interpretability of EchoRG}
\label{supp:traceability}
Every statement in an EchoRG report that comes from an input finding can be followed back to the files of the study, a path that retrieval and end-to-end generation do not provide.
A report sentence yields an extracted claim, and the claim names a finding that was either given to the writer or added by it.
The finding is read from the structure tokens that the clinician map links to it, and each structure token attends over the files of the study.
We follow this path on the in-house test studies of fold 0.
We first show where the structure tokens read across all studies, then what information they carry, and finally how a single wrong statement is traced to its source.

\begin{figure*}[t]
\centering
\includegraphics[width=0.9\textwidth]{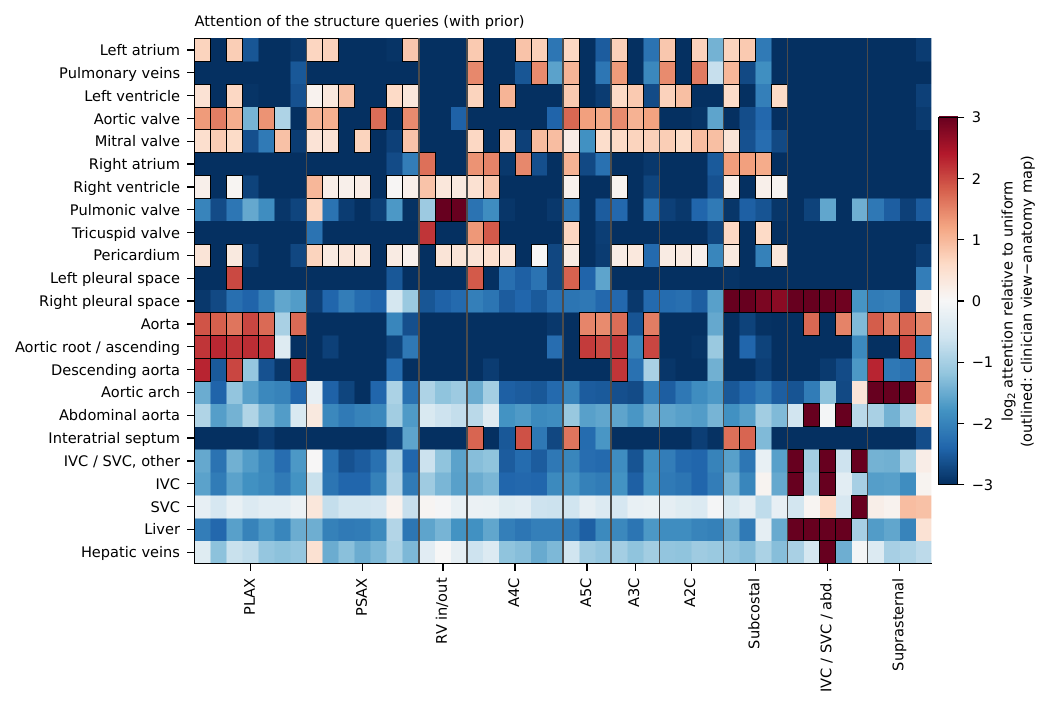}
\caption{Attention of each structure query of EchoRG per view class on in-house test studies of fold 0, relative to uniform attention on a $\log_2$ scale. Outlined cells are the views that the clinician map links to the structure, which receive 0.872 of the attention against 0.310 for uniform attention.}
\label{fig:supp_trace}
\end{figure*}

\myparagraph{Where the structure tokens read.}
Each structure token reads mainly from the views that show its structure, as a cardiologist would.
Fig.~\ref{fig:supp_trace} shows the attention of each structure query of the final model, including the view--anatomy prior, summed over the files of each view class and averaged over 1,947 test studies.
On average, 0.872 of the attention falls on files of the view families that the clinician map links to the structure, against 0.310 for uniform attention, and the linked view families receive more attention than the others for every one of the 23 structures.
The same pattern holds on MIMIC-IV-Echo, on which the model was not trained, where the share is 0.883 against 0.346 for uniform attention over all 7,134 encoded studies.
The attention does not collapse onto one file, since a structure spreads its attention over a median of 27 effective files out of the 86 files of a median study.
This pattern is not only imposed by the initialization of the prior from the clinician map.
When the prior is instead initialized uniformly, training still makes it favor the linked view families for most structures, and when it is initialized from a shuffled map, training moves it toward the clinician map.

\myparagraph{What the structure tokens carry.}
A structure token also carries information about its structure beyond the findings it is trained on.
To test this, we retrained the fold-0 model without 13 binary findings, chosen by a fixed rule before training, and fitted a logistic probe for each of them on the frozen tokens of the test studies.
The token of the finding's own structure predicts the untrained finding with a mean AUROC of 0.875 over two seeds, against 0.852 for the mean of the other 22 structure tokens and 0.746 for the output of the most correlated trained finding.
It beats the mean of the other tokens in 25 of the 26 pairs of finding and seed, and it ranks first among the 23 structure tokens in 16 of them.
Neighboring structures share part of this information, since the best other token, often that of a neighboring structure, reaches 0.869.

\myparagraph{From a wrong statement to its source.}
Because every statement passes through an explicit finding, a wrong statement can be traced to the stage that caused it.
In a test study selected by a fixed rule, the report states mild mitral regurgitation, whereas the reference states no significant regurgitation.
The writer received mitral regurgitation as present with a predicted probability of 0.69, so the error comes from finding prediction, and the writer stated its input faithfully.
In a second test study, the writer received LV thrombus correctly as present but wrote ``There is no LV thrombus'', so the error comes from writing.
An end-to-end report generator offers no such separation, since it has no intermediate findings to check.
EchoRG therefore shows which stage of the pipeline to improve when a report is wrong.

\clearpage\suppressfloats[t]
\section{Human Study}
\label{supp:human_study}
We evaluate generated reports with RRF, which relies on an LLM judge to read each report (Supp.~\ref{supp:claim_metric_def}).
An automatic score is useful only if it agrees with how people read the same reports, so this section asks whether human raters agree with the judges.
We evaluate the LLM judge with two human raters: Rater 1, a researcher (PhD) in AI for echocardiography; Rater 2, a physician (MD) and postdoctoral researcher in cardiology.
They check exactly what the judge reads and writes, the claims it extracts from each report section, so that judges and humans can be compared claim by claim and RRF can be recomputed from the human-checked claims.

\myparagraph{Design.}
Both raters checked the same 10 studies separately, which are drawn at random from the 1,950 test studies of fold 0.
Each study pairs the reference report with the generated report of one of six systems (EchoRG, EchoPrime, GPT-6.1 with retrieved reports, the free-text decoder and the two VLMs), assigned in rotation and hidden from the rater.
For every section of both reports, the rater sees the section text that the judge received and every claim that the Qwen3.8-27B judge extracted from it, with its finding from the taxonomy, its polarity (present, absent or uncertain) and its value.
The rater marks each claim as correct, wrong finding, wrong polarity, not a finding, or split or merge error, checks its value, gives the correction, and adds claims that the judge missed.
Raters do not assign the scoring categories (supported, contradiction, wrong grade, \etc), because these follow from the claims through the scoring code.
We compare the claims of each judge with the claims checked by the raters, and we compare the RRF of each judge with RRF recomputed from the checked claims.

\myparagraph{Results.}
The two raters checked the 670 claims that the main judge, Qwen3.8-27B, extracted from the 20 reports of these studies, and both agreed with almost all of them.
Taking each rater's reading as the reference, the judge mapped 515 and 514 of 523 claims to the correct finding, which is 98.5\% for Rater 1 and 98.3\% for Rater 2.
Of the 147 statements that the judge did not map to any finding, the raters assigned only 5 and 1 to a finding, and Rater 2 found one statement that the judge had missed.
The two raters also agree closely with each other, since the claims they checked match with a precision of 0.983 and a recall of 0.986.
These few corrections barely change the score.
RRF recomputed from the human-checked claims differs from the primary judge's RRF by only 0.003 and 0.002 on average for the two raters, respectively, with high report-level rank correlations (Spearman 0.976 and 0.988; Table~\ref{tab:supp_human_study}).
The two other judges, Llama-3.3-70B and MedGemma-27B, agree less with the checked claims, mostly because they split and name the same statements differently, and the comparison favors Qwen3.8-27B because the raters checked its claims.

This check has limits. The raters reviewed the claims of the Qwen judge instead of extracting claims independently, which favors agreement with that judge. It covers 10 studies (20 reports, 670 claims) and tests claim extraction, not the scoring rules of RRF or the clinical correctness of the reports.

\begin{table}[t]
\centering\small
\caption{Agreement between the judges and the two raters on the 10 studies of the human study. Rater 1 is a researcher (PhD) in AI for echocardiography and Rater 2 is a physician (MD) in cardiology. Precision and recall compare the claims of each judge with the claims checked by a rater, and the last row compares the two raters. The RRF columns compare the RRF of each judge with RRF recomputed from the checked claims, which for the main judge Qwen3.8-27B differ by only 0.003 and 0.002 on average. }
\label{tab:supp_human_study}
\setlength{\tabcolsep}{3pt}
\resizebox{\columnwidth}{!}{
\begin{tabular}{ll|cc|cc}
\toprule
 & & \multicolumn{2}{c|}{\textbf{Claim extraction}} & \multicolumn{2}{c}{\textbf{RRF}} \\
\textbf{Rater} & \textbf{Judge} & \textbf{Precision} & \textbf{Recall} & \textbf{Spearman} & \textbf{Mean $|\Delta|$} \\
\midrule
Rater 1 & Qwen3.8-27B & 0.990 & 0.988 & 0.976 & 0.003 \\
Rater 1 & MedGemma-27B & 0.842 & 0.911 & 0.927 & 0.052 \\
Rater 1 & Llama-3.3-70B & 0.812 & 0.843 & 0.915 & 0.051 \\
\midrule
Rater 2 & Qwen3.8-27B & 0.994 & 0.996 & 0.988 & 0.002 \\
Rater 2 & MedGemma-27B & 0.848 & 0.920 & 0.927 & 0.052 \\
Rater 2 & Llama-3.3-70B & 0.817 & 0.852 & 0.939 & 0.051 \\
\midrule
Rater 2 & Rater 1 & 0.983 & 0.986 & 0.964 & 0.005 \\
\bottomrule
\end{tabular}}
\end{table}

\end{document}